\documentclass[11pt,letterpaper,onecolumn]{article}
\usepackage{preprint}
\newcommand{\PaperTitle}{Which Repairs Would Have Failed?}
\newcommand{\PaperSubtitle}{Partial Identification of Watermark Effects in Coding Agents}
\newcommand{\PaperAuthor}{Xiaoyu Li, Penghao Jiang, Bokang Zeng, Zheng Gao, Zhicheng Bao, Jiaojiao Jiang}
\newcommand{\Affiliation}{University of New South Wales}
\newcommand{\AuthorEmail}{xiaoyu.li2@unsw.edu.au}
\newcommand{\wmtrace}{\href{https://github.com/xiaoyulics/wmtrace}{\textsf{wmtrace}}}
\newcommand{\PaperContact}{\href{https://github.com/xiaoyulics/wmtrace}{github.com/xiaoyulics/wmtrace}}
\hypersetup{
  pdftitle={\PaperTitle\space\PaperSubtitle},
  pdfauthor={\PaperAuthor},
  pdfsubject={Partial identification of intervention effects under bicausal couplings},
  pdfkeywords={counterfactual attribution, coding agents, trajectory watermarking, partial identification, bicausal optimal transport, statistical experiments}
}
\theoremstyle{notation}
\newtheorem{definition}{Definition}
\theoremstyle{statement}
\newtheorem{theorem}{Theorem}
\newtheorem{proposition}[theorem]{Proposition}
\newcommand{\E}{\mathbb{E}}
\newcommand{\ind}{\mathbf{1}}

\begin{document}
\preprinttitle
\begin{abstract}
A watermark is a signal embedded in a record to help verify its origin or integrity. A file read inserted to mark a coding agent's log also changes what the agent sees. Which successful repairs would have failed after the read? We show that two ways of pairing runs can preserve both policies and the joint law of test outcomes, yet assign losses to complementary sets of successful histories. Under squared loss, Bayes risk for prediction from both runs is nonincreasing in history length, whereas minimax regret for attribution from the baseline alone is nondecreasing. We compute sharp bounds on failure risk by bicausal optimal transport for 612 pairs of six-step review policies on 34 selected SWE-bench Verified issues. We fix each pair's outcome table at its value under shared random draws. Histories whose failure risk can lie on either side of the pair's mean account for $22.45\%$ of baseline success probability. Requiring a margin of five percentage points on both sides reduces this share to $1.48\%$.
\end{abstract}

\section{Introduction}\label{sec:intro}

A maintainer receives a patch and a log of how a coding agent produced it. She can test the patch. How can she check who produced the log or whether anyone altered it?

A \emph{watermark} is a signal embedded during generation. A key can specify which tokens to favor. An excess of these tokens is evidence of marking \citep{kirchenbauer,pivot}. After editing, what fraction of the tokens still carry a mark \citep{liproportion}, and which ones \citep{blanchetlocal}? In code, \citet{sweet} mark only positions at which the model has considerable freedom of choice.

An agent's actions can also carry a watermark \citep{agentmark,seqwm}. TrajMark varies existing reads to identify the system and inserts extra reads to detect alterations to the log \citep{trajmark}. The key and preceding actions tell a verifier which reads to expect.

\begin{figure}[tp]
\centering
\includegraphics[width=\linewidth]{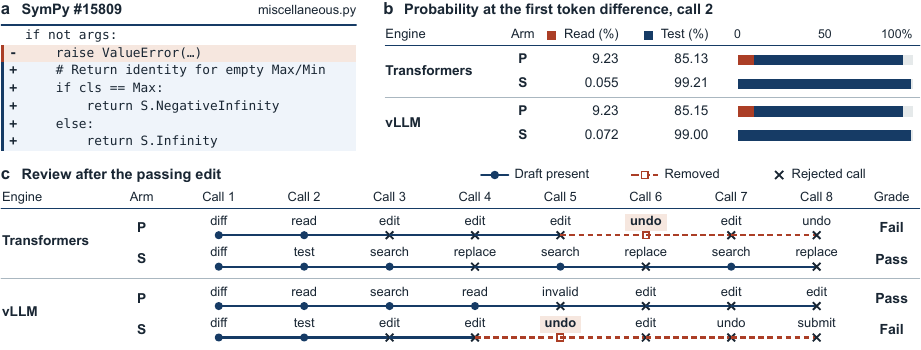}\caption{\textbf{Five extra lines of context.} Qwen2.5-Coder-7B on SymPy \#15809. \textbf{a}, The passing edit (exception abbreviated). \textbf{b}, Probabilities at the first difference in sampled tokens. Only $S$ sees lines 5--9 of the README. Grey denotes the remaining probability. \textbf{c}, Under Transformers, $P$ undoes the edit on call six. Under vLLM, $S$ undoes it on call five. All use seed 151. Feedback also differs. Crosses mark rejected calls. Dashes indicate an absent draft.}
\label{fig:incident}
\end{figure}

If we could locate every inserted read, could we also identify the repairs lost to those reads? The agent itself reads the log before deciding whether to edit, test or submit \citep{sweagent,tartrajectories}. In Figure~\ref{fig:incident}, five lines of the README enter its context. Using \wmtrace{}, our open-source Python package, we trace the response from the first different token to the loss of a passing patch (Figure~\ref{fig:atlas}).

For the full protocol, \citet[Table~8]{trajmark} report pass rates of $26.9\%$ with and $26.3\%$ without the watermark. A gain on one issue can offset a loss on another.

Even counting losses leaves a question open. We paired Qwen3-Coder runs with and without a read on 219 SWE-bench Verified issues \citep{swebench,verified}. Three of 96 baseline successes failed after insertion. Under a second serving schedule the count was three of 99. The lists share just one issue. Batching can affect inference \citep{numerics} and replicates can diverge \citep{bjarnason}. The policies themselves may have changed (Appendix~\ref{app:protocol}).

\newpage
\paragraph{What if we knew both policies exactly?}
A policy tells us what the agent \emph{could} have done. To go from alternate possibilities \citep{frankfurt} to what \emph{would} have happened, we must decide what to hold fixed across runs \citep{lewis}. A classical attribution problem \citep{dawid} bounds the fraction harmed from marginal laws \citep{causation,kallus}. Suppose we also knew the joint law of test outcomes. That would settle the risk of loss for a randomly chosen success. Would it settle the risk for the repair in front of us?

A rule for sharing random numbers \citep{glasserman} specifies how to pair histories \citep{oberst,choice,coupled}. We allow all such pairings, or couplings, that preserve the outcome table and respect the order of information \citep{pflug,causal}.

\paragraph{Prediction and attribution.}
We construct two couplings under which the entire sequence of posterior distributions of the verdicts has the same law (Theorem~\ref{th:tent}). The experiments are Blackwell equivalent \citep{decision}. Yet on every complete baseline history one coupling changes the verdict with certainty and the other leaves it intact. Relabeling histories preserves the information about verdicts and exchanges the very repairs we wish to distinguish.

What does a longer log buy us? Under a known coupling, observing both runs for longer can only lower Bayes risk. For attribution from the baseline alone, minimax regret against an oracle that knows the coupling can only rise. Theorem~\ref{th:core} bounds regret by the mean conditional variance of the change indicator given the baseline verdict. The bound is sharp for every outcome table.

\paragraph{How large is the ambiguity?}
Working backward through the paired trees, we track the probability of a change and the part of that probability assigned to a specified history. Fixing the total gives sharp bounds on the latter. For the SymPy repair in Table~\ref{tab:conditioning}, sharing uniform draws gives a failure risk of $32.07\%$, above the average $25.77\%$. Keeping the outcome table and varying the coupling gives $[0.85,43.69]\%$. Even the ordering can reverse.

Across 612 policy pairs, moving from minimum disagreement to the tables induced by shared uniforms raises mean disagreement by just $0.27$ percentage points. The share of successes whose risk can cross the average rises from $5.02\%$ to $22.45\%$. In $72.93\%$ of these latter cases the interval is narrower than one percentage point (Section~\ref{sec:finite}).

\section{Preliminaries and problem formulation}\label{sec:law}

\subsection{What is held fixed?}

Fix the issue, initial edit and agent state. The baseline $P$ resumes here. In $S$ we insert one keyed observation. Its effect includes any truncation of the input. A step is a token or an action. Tool responses are deterministic. Pad stopped runs to a common horizon $T$.

\paragraph{Notation.}
For $a\in\{P,S\}$ write $H_t^a$ for the history through step $t$ and $X_{t+1}^a$ for the next symbol, drawn from the finite distribution $K_t^a(\cdot\mid H_t^a)$. The verdict $Y_a\in\{0,1\}$ is a function of $H_T^a$. Write $p_a(h)$ for the chance of success after $h$ and $p_a$ for its initial value. A node $u=(h,k)$ pairs histories of depth $|u|=t$, with root $o$ and child $uij$ after symbols $i,j$.

A coupling $\pi$ is a joint path law with marginals $\mu$ for $P$ and $\nu$ for $S$. Write $\mu(h)=\Pr_\pi(H_t^P=h)$.

Here $\Pr_\pi,\E_\pi,\mathcal L_\pi$ denote probability, expectation and law under $\pi$, $\ind_E$ denotes an event indicator and $x_+=\max(x,0)$. The baseline and paired histories generate the respective $\sigma$-fields
\[
 \mathcal G_t=\sigma(H_t^P),\qquad \mathcal F_t=\sigma(H_t^P,H_t^S).
\]

\begin{definition}[Bicausal coupling]\label{def:bc}
\normalfont A coupling is bicausal if, for each $a$ and $0\le t<T$, at every reached node,
\begin{equation}
 \mathcal L_\pi(X_{t+1}^a\mid\mathcal F_t)=K_t^a(\cdot\mid H_t^a).
 \label{eq:law}
\end{equation}
\end{definition}

The runs may share a uniform draw at each step. Given either history, the other must reveal nothing further about the next symbol. Write $\Pi_{\rm bc}(\mu,\nu)$ for this class \citep{causal,moulos}.

Put $Z=Y_S-Y_P$, $F=|Z|$, $v_\pi=\E_\pi F$ and $m=p_S-p_P$. Fixing the disagreement rate $v_\pi$ fixes the joint verdict table since $\Pr_\pi(Z=\pm1)=(v_\pi\pm m)/2$. Define
\begin{equation}
 \delta=\min_{\pi\in\Pi_{\rm bc}(\mu,\nu)}v_\pi,\qquad e=\delta-|m|.
 \label{eq:delta}
\end{equation}
Without~\eqref{eq:law} matching verdicts first attains $|m|$. Thus $e$ measures the cost of respecting the order of information.

\begin{table}[htbp]
\captionsetup{width=.96\linewidth}
\centering
\caption{\textbf{Conditioning on a successful repair of SymPy \#24443.} For the first $t$ decisions $h_t$ of the run in Section~\ref{sec:finite}, report $\Pr(H_t^P=h_t\mid Y_P=1)$ and sharp bounds on $\Pr(Y_S=0\mid H_t^P=h_t,Y_P=1)$. The shared uniforms specify one coupling. Both intervals fix its verdict table. Only the last imposes~\eqref{eq:law}. All entries are percentages.}
\label{tab:conditioning}
\small
\begin{tabular*}{.96\linewidth}{@{\extracolsep{\fill}}rrrrr@{}}
\toprule
$t$ & Retained & Shared uniforms & Unrestricted & Bicausal\\
\midrule
0 & 100.00 & 25.77 & $25.77$ & $25.77$\\
1 & 81.67 & 27.17 & $[9.11,31.55]$ & $[18.93,28.40]$\\
2 & 61.33 & 32.51 & $[0,42.02]$ & $[16.06,36.22]$\\
3 & 60.35 & 32.23 & $[0,42.70]$ & $[15.30,36.40]$\\
4 & 59.90 & 32.18 & $[0,43.02]$ & $[15.33,36.59]$\\
5, 6 & 39.46 & 32.07 & $[0,65.31]$ & $[0.85,43.69]$\\
\bottomrule
\end{tabular*}
\end{table}

\subsection{Prediction and attribution}

\paragraph{Paired prediction.}
For known $\pi$ let $J_t=\E_\pi[F\mid\mathcal F_t]$ and $D_t=\E_\pi[Z\mid\mathcal F_t]$. At $u=(h,k)$ denote their values by $j_u,d_u$. By~\eqref{eq:law}, $d_u=p_S(k)-p_P(h)$. The probabilities of gain and loss are $(J_t\pm D_t)/2$. Under the sum of their binary Brier losses \citep{quadratic}, the Bayes risk is
\begin{equation}
 R_t(\pi)=\E_\pi B(J_t,D_t),\quad B(j,d)=j-\tfrac12(j^2+d^2).
 \label{eq:target}
\end{equation}

\paragraph{Attribution to a baseline history.}
With only $h$ observed and $\mu(h)>0$, let $a_\pi(h)=\Pr_\pi(F=1,H_t^P=h)$ and
\begin{equation}
 q_t^\pi(h)=\Pr_\pi(F=1\mid H_t^P=h)
 =\frac{a_\pi(h)}{\mu(h)} .
 \label{eq:plain}
\end{equation}
For a completed success this is the risk of failure under insertion. If $p_P>0$, the table fixes its average
\[
 \eta_1=\Pr(Y_S=0\mid Y_P=1)=\E_\mu[q_T^\pi(H_T^P)\mid Y_P=1].
\]
Table~\ref{tab:conditioning} conditions on success even at $t<T$.

\begin{definition}[Identified set]\label{def:ID}
\normalfont Let $\mathcal X(v)$ be the set of bicausal couplings at rate $v$. For any nonempty compact $\mathcal P\subseteq\mathcal X(v)$ the identified set is $\mathcal Q_t=\{q_t^\pi:\pi\in\mathcal P\}$. An explicit argument $v$ denotes the full class.
\end{definition}

For a completed success, failure is possible under some admissible pairing if $\max_\pi q_T^\pi(h)>0$, and under every pairing if $\min_\pi q_T^\pi(h)>0$. Certainty under every pairing requires the latter minimum to equal one.

\subsection{A counterfactual calculation in wmtrace}\label{sec:replay}

Open \texttt{replay.html} in the research archive (Appendix~\ref{app:control}) and select \textsf{Draft patch}. The change in Figure~\ref{fig:incident}a already passes the tests. Both agents inherit the edit, the conversation and the option to undo. Select \textsf{Observation}. Only the marked agent receives a read of lines 5--9 of \texttt{README.rst}. Its prompt grows from 2,651 to 2,748 tokens. No file changes.

\begin{figure}[!htbp]
\centering
\includegraphics[width=\linewidth]{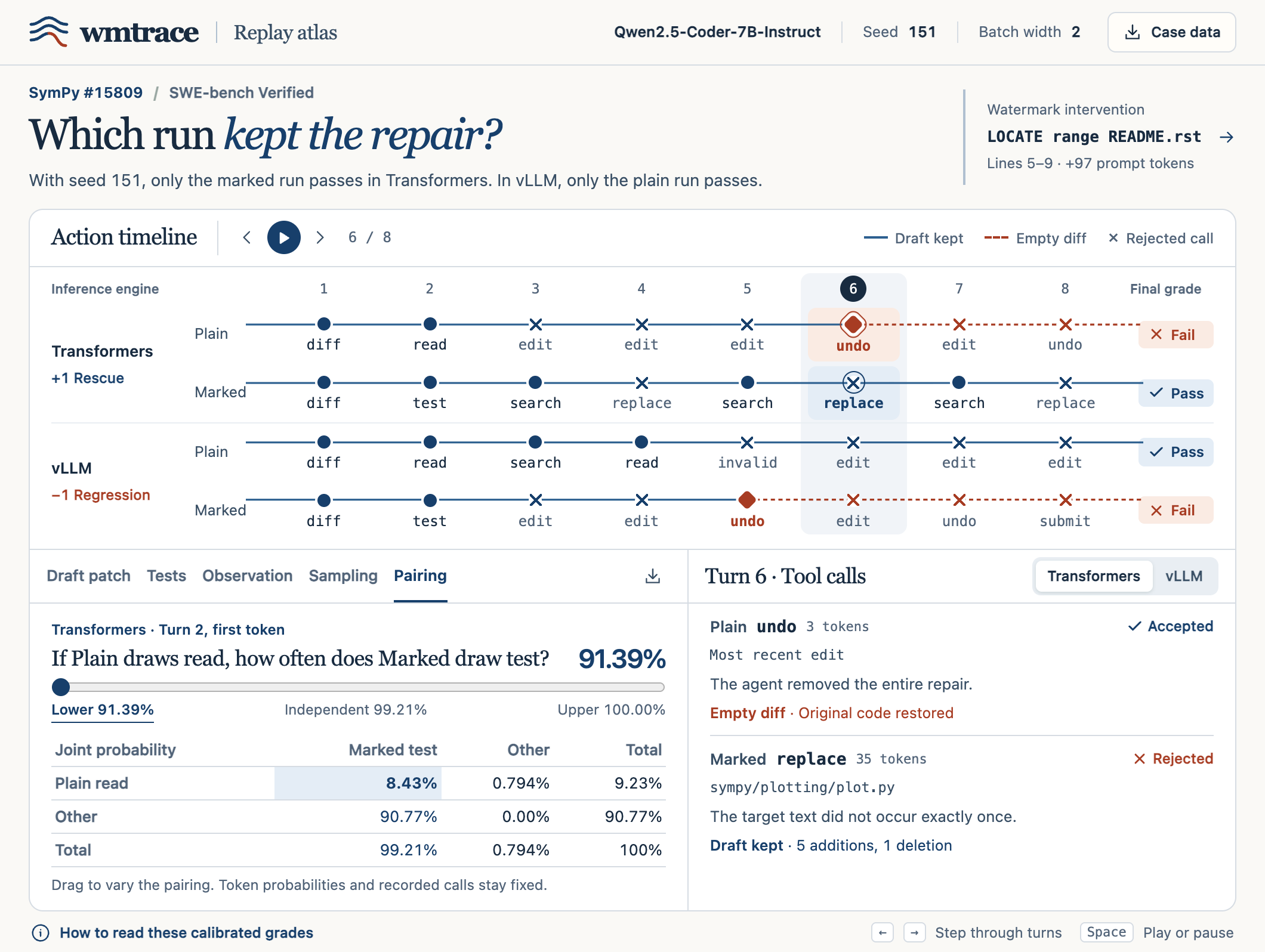}
\caption{\textbf{From the first different token to the first different patch.} The \wmtrace{} Replay Atlas for SymPy \#15809, the repair in Figure~\ref{fig:incident}. Select a column to inspect the two recorded calls on the right. At call six the plain agent undoes the edit. The marked agent's replacement is rejected. On the left, \textsf{Pairing} varies the joint law of the first tokens of call two, holding their marginal laws fixed. The four recorded paths above stay in place.}
\label{fig:atlas}
\end{figure}

\paragraph{What does the seed hold fixed?}
Select \textsf{Transformers}, call two and \textsf{Sampling}. For arm $a$, let $s^a_i$ be the logit of token $i$ at position $j$ of call $c$, and let $A^a$ contain the 20 highest scoring tokens, with ties broken by token ID. At a given issue and seed the two runs use the same array of standard Gumbel draws,
\[
 X^a_{c,j}=\arg\max_{i\in A^a}\,\{s^a_i/0.45+G_{c,j,i}\}.
\]
Position resets at each call. A long response cannot shift the draws for the next call. A changed prompt can change the scores. Here the first tokens are \texttt{read} and \texttt{test}. Under fresh shared draws at these two prompts the probability of \emph{any} token disagreement is $14.38\%$.

\paragraph{What do the two score vectors determine?}
Fix both prompts before the draw. Suppose we learn that the plain run drew \texttt{read}. How likely is \texttt{test} in the marked run? Select \textsf{Pairing}. At this position the respective events have probabilities $p=0.092258$ and $q=0.992061$. Write $r$ for the probability of their intersection. Nonnegativity of the four cells in Figure~\ref{fig:atlas} gives
\[
 \frac{(p+q-1)_+}{p}\ \le\ \frac{r}{p}\ \le\ \frac{\min\,\{p,q\}}{p}.
\]
Drag the slider from $91.39\%$ to $100\%$. Every setting is attainable. Draw a cell with the displayed probabilities, then draw each token from its own distribution conditional on its category. Independence gives $99.21\%$.

There is little probability to move. Over the whole range, \texttt{test} is absent from only $0.794\%$ of marked draws. Yet the entire mass of these exceptions can be paired with \texttt{read}, which itself occurs in just $9.23\%$ of plain draws. Concentrating the exceptions here accounts for the full $8.61$ percentage points of conditional uncertainty. This calculation concerns a single position. It imposes no constraint on the final verdict table.

\paragraph{When did the repair disappear?}
Step forward to call six. After calls two through five the files still agreed. Only now does the plain run restore the failing base. Switch to \textsf{vLLM} and select call five. The marked run undoes the repair instead. Both marked runs had received exit code 137 from their tests at call two, with different feedback text. The comparison changes the histories as well as the inference engine. The \textsf{Tests} tab shows why an empty diff is scored as a failure here. The base failed a direct test, whereas an empty submission received no direct grade.

This distinction between a change of action and a change of files matters beyond the example. Among 4,096 paired trials on 64 drafts with public tests available, 1,955 submitted different patches and 507 had a known change of verdict. In 229 pairs the files diverged, agreed again and diverged once more (Appendix~\ref{app:protocol}). 
\paragraph{What would a second replay settle?}
With the same draws, scores and tool responses, we would see the same undo. With fresh draws we could estimate how often the undo occurs under this sampling rule. Neither exercise tells us how much the answer depends on the rule. For that comparison we need the probabilities of continuations absent from the replay. Section~\ref{sec:theory} shows how to use them.

\Needspace{9\baselineskip}
\section{Prediction and attribution over time}\label{sec:identity}

For a baseline predictor $f$, put $\|f\|_\mu^2=\sum_h\mu(h)f(h)^2$. Relative to an oracle observing $h$ and knowing $\pi$, minimax regret under squared loss is the squared radius of $\mathcal Q_t$,
\begin{equation}
 \rho_t=\inf_f\sup_{\pi\in\mathcal P}\|f-q_t^\pi\|_\mu^2 .
 \label{eq:radius}
\end{equation}

What does recording one more decision tell us? We have
\[
 \mu(h)q_t^\pi(h)=\E_\pi\bigl[J_t\ind_{\{H_t^P=h\}}\bigr].
\]
The law of $(J_t,D_t)$ determines prediction risk. Attribution also depends on how $J_t$ is associated~with~$H_t^P$.

To measure the overlap across pairings put
\begin{equation}
 \ell_t(h)=\min_{\pi\in\mathcal P}a_\pi(h),\;\;
 C_t=\sum_h\ell_t(h),\;\; M_t=v-C_t.
 \label{eq:core}
\end{equation}
Thus $C_t=\E_\mu[\min_\pi q_t^\pi(H_t^P)]$. For $v>0$,  $C_t/v$ is the Doeblin coefficient of the laws of $H_t^P$ conditional on $F=1$ \citep{doeblin}.

\begin{theorem}\label{th:core}
For each $\pi$, $R_t(\pi)$ is nonincreasing in $t$. For each $\mathcal P$, $\rho_t$ and $M_t$ are nondecreasing from zero, and $\rho_t=0$ if and only if $M_t=0$. Moreover,
\[
 \rho_t\le \E\{\operatorname{Var}(F\mid Y_P)\}\le v(1-v).
\]
For every joint outcome law the first bound is the supremum of $\rho_T$ over finite policies and admissible classes.
\end{theorem}

Why can regret increase as prediction improves? The reduction in Bayes risk measures information gained under one law \citep{degroot}. In~\eqref{eq:radius} the oracle also sees each new observation. By the variance representation of the circumradius \citep{limmccann},
\[
 \rho_t=\max_\lambda\E_\mu\operatorname{Var}_{\pi\sim\lambda}
 \{q_t^\pi(H_t^P)\},
\]
where $\lambda$ ranges over finite mixtures of admissible couplings. For a fixed mixture the increase is the mean variance, across couplings, of the update $q_{t+1}^\pi-q_t^\pi$. This follows by orthogonality of martingale increments. Appendix~\ref{app:geometry} proves Theorem~\ref{th:core} and characterizes equality.

\subsection{Equivalent experiments, different histories}

Would knowing the law of all paired forecasts suffice? Let $\Lambda_t^\pi=\mathcal L_\pi(Y_P,Y_S\mid\mathcal F_t)$ be the posterior law of the verdicts.

\begin{theorem}\label{th:tent}
For each $0<\varepsilon<1/2$ there are two-step policies with $p_P=p_S=1/2$ and feasible disagreement rates $[\delta,1-\delta]$, where $\delta=1/2-\varepsilon$. For fixed $v$ the law of $(\Lambda_t^\pi)_{t=0}^2$ is constant on $\mathcal X(v)$. At $v=1/2$ two couplings attribute changes to complementary sets of paths. For $\mathcal P=\mathcal X(v)$ \mbox{and $r=(v-\delta)/(2\varepsilon)$},
\begin{equation}
 M_2 = \min\,\bigl(r,\,1-r\bigr),\qquad M_1 = 2\varepsilon M_2,\qquad \rho_t = M_t^2 .
 \label{eq:tent}
\end{equation}
\end{theorem}

Here is the construction. The baseline first observes independent fair bits $(G,A)$, then reports $Y_P=G$ with probability $1/2+\varepsilon$ and $1-G$ otherwise. The other agent sees a fair bit $K$ and reports $Y_S=K$. By~\eqref{eq:law},
\[
 v=\delta+2\varepsilon\Pr_\pi(K\ne G).
\]
Fixing $v$ determines the law of $(G,K,Y_P)$ and thus of all three posteriors. The bit $A$ has played no role.

At $v=1/2$, take $K=A$ or $K=1-A$. On every completed baseline history one rule gives a change with certainty and the other rules it out. Mixing the two gives the full interval $[0,1]$ for each history separately. No sample of the posterior process distinguishes the rules. One observation of $(A,K)$ does. Relabeling $A$ preserves the information about the verdicts and exchanges the very histories we wish to distinguish (Appendix~\ref{app:geometry}).

\begin{figure}[tbp]
\centering
\includegraphics[width=\linewidth]{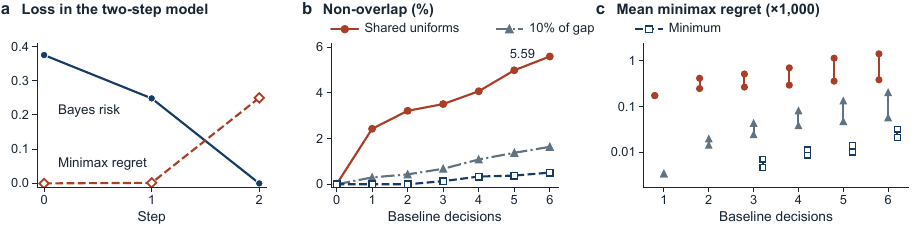}\caption{\textbf{Prediction and attribution as histories grow.} \textbf{a}, Paired Bayes risk and baseline minimax regret in Theorem~\ref{th:tent} at $v=1/2$, $\varepsilon=0.04$. The two losses have different targets. \textbf{b}, Pooled non-overlap $\sum M_t/\sum v$ in 612 policy pairs. With $v_s$ the shared-uniform rate, the curves use $\delta$, $\delta+0.1(v_s-\delta)$ and $v_s$. \textbf{c}, Bounds on mean $\rho_t$ on a log scale. Coincident endpoints give a point. The first two values at $\delta$ are exactly zero and omitted.}
\label{fig:identity}
\end{figure}
\section{Sharp bounds at a fixed outcome law}\label{sec:theory}

\subsection{Which histories can carry the losses?}

Let $E$ be a baseline event contained in $\{Y_P=1\}$, and put $w=\Pr(E\mid Y_P=1)>0$ and $\eta_1=\Pr(Y_S=0\mid Y_P=1)$. In the absence of~\eqref{eq:law} the possible values of $\Pr(Y_S=0\mid E)$ constitute the interval
\[
 \left[\frac{(\eta_1+w-1)_+}{w},\ \min\{1,\eta_1/w\}\right].
\]
Allocate losses between groups of sizes $w$ and $1-w$, then sample the second path given its verdict. This allows zero risk for the SymPy repair (Table~\ref{tab:conditioning}) but can reveal one run's future in the other's past.

Write $x_u$ for the probability of reaching $u=(h,k)$. The child masses $(x_{uij})$ have row sums $x_uK_t^P(i\mid h)$ and column sums $x_uK_t^S(j\mid k)$. These equations, nonnegativity and unit mass at the root characterize a polytope of flows $x$, which we identify with $\pi$. Then $a_x(h)=\sum_k x_{(h,k)}j_{(h,k)}$, with zero contribution from unreached nodes.

\paragraph{A two-dimensional recursion.}
For the particular question in Table~\ref{tab:conditioning} take $E_h=\{H_t^P=h,Y_P=1\}$ and $m_h=\mu(E_h)>0$. We seek
\[
 I_h(v)=\bigl\{\Pr_\pi(Y_S=0\mid E_h):\pi\in\mathcal X(v)\bigr\}
       =[l_h(v),u_h(v)] .
\]
This conditions on eventual success even at an early decision. At the root it gives the single value $\eta_1(v)=(v-m)/(2p_P)$. At a completed success it equals the range of~\eqref{eq:plain}. Earlier the two targets can differ.

For any baseline event $E$ project the flow polytope onto $(v_\pi,\Pr_\pi(F=1,E))$. At a node $u$ let $\mathcal C_u$ be the analogous set for continuations starting there. Write $\Gamma_u$ for the matrices coupling the two next-step laws and $\operatorname{vert}$ for the vertex set. Start at a leaf $l$ with $\mathcal C_l=\{(F(l),F(l)\ind_E(l))\}$ and propagate
\[
 \mathcal C_u=\operatorname{conv}\bigcup_{\gamma\in\operatorname{vert}(\Gamma_u)}
                  \ \sum_{ij}\gamma_{ij}\mathcal C_{uij}.
\]
The sum takes one point from each child polygon and averages them with weights $\gamma_{ij}$. Each such choice gives a feasible flow, as does any mixture since the constraints are linear. Conversely, fix the child continuations of a feasible flow and express its local coupling as a mixture of vertices. This gives the claimed equality by backward induction.

\paragraph{Stopping at the observed prefix.}
For $E_h$ the recursion can start at depth $t$. Write $[V_u,V_u^{\max}]$ for the attainable range of conditional disagreement $j$ from $u$. At $u=(h,k)$ the chance of a loss is $(j-d_u)/2$, so the initial set is the segment
\[
 \mathcal C_u=\{(j,(j-d_u)/2):V_u\le j\le V_u^{\max}\}.
\]
Use $(j,0)$ over the same local range at nodes whose baseline prefix differs from $h$. At the root intersect $\mathcal C_o$ with the vertical line at $v$ and divide the ordinates by $m_h$. This gives $I_h(v)$ exactly. Both endpoints are attained, possibly by different couplings for different repairs.

For a general $E$ the lower ordinate is convex and piecewise linear in $v$. Taking $E=\{H_t^P=h\}$ in turn for each $h$ shows that $M_t(v)$ is concave and piecewise linear for $\mathcal P=\mathcal X(v)$. Appendix~\ref{app:anchor} gives the implementation and bounds on $\rho_t$.

\subsection{Conditioning on the accuracy of prediction}

Can we settle attribution by selecting a coupling optimal for prediction? For nonnegative weights $w_0,\ldots,w_{T-1}$ and a cap $c\ge\delta$, write
\begin{align}
 R_w(x)&=\sum_t w_t R_t(x), \nonumber\\
 G_w(v)&=\min_{x\in\mathcal X(v)}R_w(x),&
 F_w(c)&=\min_{v\le c}G_w(v).
 \label{eq:common}
\end{align}
Prediction at a single time corresponds to $\mathcal R_t(c)=F_{e_t}(c)$, with $e_t$ the $t$th unit vector. In general $F_w(c)\ge\sum_t w_t\mathcal R_t(c)$ since one coupling must serve at all times.

The transport recursion \citep{pflug,moulos} sets $V_l=F(l)$ and
\begin{equation}
 V_u=\min_{\gamma\in\Gamma_u}\sum_{ij}\gamma_{ij}V_{uij}.
 \label{eq:vdp}
\end{equation}
Then $V_o=\delta$ at the root $o$. Write $\Gamma_u^\star$ for the minimizing face.

\begin{theorem}\label{th:common}
At $v=\delta$ the attainable risk vectors form a polytope. With $H_l=0$, set
\begin{equation}
 H_u=w_{|u|}B(V_u,d_u)+
 \min_{\gamma\in\Gamma_u^\star}\sum_{ij}\gamma_{ij}H_{uij}.
 \label{eq:lex}
\end{equation}
Then $H_o=G_w(\delta)$. Minimize successive risks on the remaining faces. On the final face the extrema of $a_x(h)/\mu(h)$ give the sharp attribution interval for each $\mu(h)>0$.
\end{theorem}

At minimum disagreement, continuing optimally makes $j_u=V_u$ at each reached node. This makes every risk linear in the flow (Appendix~\ref{app:common}).

\subsection{The cost of withholding the coupling}

At a general rate $v$, one can randomize between two pairings. What is it worth to learn which was used?

\begin{theorem}\label{th:hidden}
Let $D_w$ be the lower convex envelope of $G_w$, the greatest convex function below it. At each feasible $v$ there exist two vertex flows $x^\pm$ whose chord attains $D_w(v)$. They may coincide. Write $\bar x=(1-\theta)x^-+\theta x^+$ for their mixture at $v$. At nodes reached by both, put $\beta_u=\theta x_u^+/\bar x_u$, $b_u=\beta_u(1-\beta_u)$ and let $j_u^\pm$ be their respective conditional change probabilities. Then
\begin{equation}\label{eq:gap}
\begin{aligned}
 0\le G_w(v)-D_w(v)&\le R_w(\bar x)-D_w(v)\\
 &=\tfrac12\sum_u w_{|u|}\bar x_u b_u(\Delta j_u)^2,
\end{aligned}
\end{equation}
where $\Delta j_u=j_u^+-j_u^-$ and the sum is over common nonterminal nodes. The gap vanishes exactly when some such pair has zero correction.
\end{theorem}

Revealing the chosen vertex gives the auditor risk $D_w(v)$. Concealing it costs a conditional variance. Only the change probability varies across vertices at a node, since the signed difference $d_u$ is fixed. Appendix~\ref{app:common} proves the result.

\section{Which successful repairs are at risk?}\label{sec:finite}

For 34 selected SWE-bench Verified issues \citep{swebench,verified}, agents reviewed two patches, one passing and one failing, with grades hidden. Six binary decisions allow inspection, selection, revision of the choice and submission. We scored both actions at all 35 decision nodes for nine model and engine combinations and two label orders, giving 612 policy pairs (Appendix~\ref{app:protocol}).

We fix the table at minimum disagreement $\delta$ or at the rate $v_s$ induced by shared uniforms. We then vary the bicausal coupling at that rate.

\begin{table}[htbp]
\caption{\textbf{Which repairs would have failed?} Mean disagreement and bounds on mean regret weight policy pairs equally. The last six columns condition on baseline success at the shared-uniform table $v_s$, allowing all bicausal couplings at that rate. Some and Every report the percentage of success probability on histories with positive risk under at least one or every coupling, respectively. Width is the mean interval length in percentage points (pp). Cross requires the pair average $\eta_1$ strictly inside the interval, and $\pm5$ pp requires that margin on both sides.}
\label{tab:models}
\centering\fontsize{9}{11.5}\selectfont
\setlength{\tabcolsep}{2pt}
\begin{tabular*}{\linewidth}{@{\extracolsep{\fill}}lrrrrrrrrrrr@{}}
\toprule
 & & \multicolumn{2}{c}{Disagreement (\%)} & \multicolumn{2}{c}{Mean regret $10^3\rho_6$} & \multicolumn{6}{c}{Successful histories at $v_s$}\\
\cmidrule(lr){3-4}\cmidrule(lr){5-6}\cmidrule(l){7-12}
Model & Pairs & \makebox[30pt][r]{$\delta$} & $v_s$ & $\delta$ & $v_s$ & Some & Every & Width & $\ge10$ pp & Cross & $\pm5$ pp\\
\midrule
Qwen2.5-Coder & 136 & 8.35 & 8.61 & $[0.0031,0.0042]$ & $[0.3379,1.1685]$ & 99.95 & 86.39 & 1.25 & 2.88 & 14.08 & 0.74 \\
Granite & 136 & 10.25 & 10.33 & $[0.0151,0.0154]$ & $[0.0810,0.1784]$ & 100.00 & 95.04 & 0.39 & 0.56 & 36.74 & 0.24 \\
Qwen3-Coder & 136 & 11.69 & 11.70 & $[0.0000,0.0001]$ & $[0.0430,0.0475]$ & 100.00 & 90.82 & 0.06 & 0.05 & 10.53 & 0.02 \\
SERA & 68 & 14.87 & 15.97 & $[0.1007,0.1778]$ & $[1.6996,6.7287]$ & 99.26 & 81.09 & 6.00 & 13.24 & 27.27 & 8.88 \\
Devstral & 68 & 5.56 & 6.02 & $[0.0046,0.0078]$ & $[0.6369,2.7859]$ & 100.00 & 87.20 & 2.66 & 7.14 & 29.05 & 2.82 \\
Qwen3.6 & 68 & 2.83 & 3.02 & $[0.0470,0.0638]$ & $[0.1855,0.4455]$ & 100.00 & 74.49 & 0.57 & 1.83 & 24.88 & 0.48 \\
\midrule
\rowcolor{wash}\textbf{All models} & 612 & 9.32 & 9.59 & $[0.0210,0.0321]$ & $[0.3829,1.4165]$ & 99.92 & 86.80 & 1.34 & 3.15 & \textcolor{accent}{\textbf{22.45}} & \textcolor{accent}{\textbf{1.48}} \\
\bottomrule

\end{tabular*}
\end{table}

\subsection{One repair of SymPy \#24443}

Consider path \texttt{001111} in SERA's enumerated baseline tree with vLLM and reversed option labels. It reads the source, checks out a patch, continues, inspects the diff, switches to a failing patch and undoes the switch. At prefix \texttt{00111}, the chance of keeping the failing patch was $36.46\%$. We selected this path retrospectively to maximize the range of $a_\pi(h)$ at $v_s$. It accounts for $39.46\%$ of successes. Here $p_P=63.26\%$, $v_s=34.18\%$ and $\eta_1=25.77\%$.

Given success, learning of the switch barely changes the risk under shared uniforms, from $32.18\%$ to $32.07\%$. Yet the lower endpoint falls from $15.33\%$ to $0.85\%$ and the upper endpoint rises from $36.59\%$ to $43.69\%$ (Table~\ref{tab:conditioning}). The last decision adds no information once we know that the repair passed. The agent had to undo the switch.

\subsection{Possibility and magnitude}

Draw a pair uniformly, sample a baseline run and condition on success. This weights the $11{,}016$ successful histories by their baseline probabilities. Each history can have its own extremizing couplings.

At $v_s$, failure has positive probability under some coupling for $99.92\%$ of baseline success mass and under every coupling for $86.80\%$ (Table~\ref{tab:models}). At this rate no successful history fails with certainty under every coupling. Dropping~\eqref{eq:law} lowers the second share to $19.22\%$. For risk strictly above $5\%$, the two figures under~\eqref{eq:law} are $29.48\%$ and $25.91\%$.

Can the risk fall on either side of the pair average $\eta_1$? It can for $22.45\%$ of successes. Of these, $72.93\%$ have intervals shorter than one percentage point. Requiring five points on both sides leaves $1.48\%$ of successes ($1.27$--$1.54\%$ on omitting one issue at a time). Granite has more crossings than SERA but far fewer at this margin. Only $0.77\%$ of successes have widths of 40 points or more.

At $\delta$ the crossing and five-point rates are $5.02\%$ and $0.029\%$. On the 244 pairs with $\eta_1\in[0.05,0.95]$ at both rates, the five-point frequency rises from $0.108\%$ to $5.057\%$ (Appendix~\ref{app:crossing}).

\begin{table}[htbp]
\captionsetup{width=.8\linewidth}
\caption{\textbf{Revealing a successful history one decision at a time.} Counts include the policy pair. Widths are in pp. The last two columns use the criteria in Table~\ref{tab:models}.}
\label{tab:depth}
\centering\small
\setlength{\tabcolsep}{2pt}
\begin{tabular*}{.8\linewidth}{@{\extracolsep{\fill}}rrrrrr@{}}
\toprule
& & \multicolumn{2}{c}{Mean width} & \multicolumn{2}{c}{At $v_s$ (\%)} \\
\cmidrule(lr){3-4}\cmidrule(l){5-6}
$t$ & Prefixes & $\delta$ & $v_s$ & Cross & $\pm5$ pp\\
\midrule
0 & 612 & 0.000 & 0.000 & 0.00 & 0.00 \\
1 & 1,224 & 0.000 & 0.462 & 32.04 & 0.47 \\
2 & 2,448 & 0.000 & 0.868 & 19.38 & 0.88 \\
3 & 3,672 & 0.029 & 0.973 & 20.08 & 0.95 \\
4 & 6,120 & 0.062 & 1.193 & 21.96 & 1.26 \\
5 & 8,568 & 0.070 & 1.322 & 22.01 & 1.47 \\
\rowcolor{wash}6 & 11,016 & 0.087 & 1.340 & \textcolor{accent}{\textbf{22.45}} & \textcolor{accent}{\textbf{1.48}} \\
\bottomrule

\end{tabular*}
\end{table}

Mean width cannot decrease with depth. Each parent risk averages its child risks with fixed weights, so its range is at most their average range. The crossing probability can fall, as it does from $32.04\%$ to $19.38\%$ at the second decision (Table~\ref{tab:depth}).

Across pairs the pass rate falls from $64.52\%$ to $63.13\%$, with mean absolute difference $7.51$ points. Moving from $\delta$ to $v_s$ raises mean disagreement by only $0.27$ points, yet mean regret increases at least $11.9$-fold. The absolute risks are small. The bounds separate for all six models and for all 34 issues after averaging the 18 pairs per issue (Appendix~\ref{app:regbounds}). The fraction $\sum M_6/\sum v$ rises from $0.51\%$ to $5.59\%$ (Figure~\ref{fig:identity}).

\subsection{Does optimizing prediction resolve attribution?}

Lowering the event rate can itself improve prediction. Optimizing under $v_\pi\le v_s$ reduces risk from $0.040931$ to at most $0.039523$. Fixing $v_\pi=v_s$ retains only 14--21\% of this reduction (Table~\ref{tab:compare}).

At $\delta$ even the largest attainable mean Bayes risk is only $0.039542$. We minimize the mean and break ties by minimizing successive risks in chronological order. Even with all six fixed, the chance of a gain on one failing SymPy trajectory ranges from $52.57\%$ to $66.64\%$. The pooled fraction outside the common component is now only $0.12\%$.

\begin{table}[htbp]
\captionsetup{width=.8\linewidth}
\caption{\textbf{Mean Bayes risk for six forecasts.} Values are multiplied by $10^3$. Brackets enclose the optimum for the recorded policies. All rows average over the same 612 pairs and times zero to five.}
\label{tab:compare}
\centering\small
\begin{tabular*}{.8\linewidth}{@{\extracolsep{\fill}}lr@{}}
\toprule
Coupling constraint & Mean risk\\ \midrule
Shared uniforms, fixed coupling & 40.931\\
\addlinespace[3pt]
Fixed rate $v_s$, $G_w(v_s)$ & $[40.646,40.733]$\\
Rate at most $v_s$, $F_w(v_s)$ & $[39.522,39.523]$\\
\addlinespace[3pt]
Unrestricted rate, $F_w(1)$ & 39.520\\
\addlinespace[3pt]
At $\delta$, best forecast $G_w(\delta)$ & 39.529\\
At $\delta$, worst Bayes risk & 39.542\\
\bottomrule
\end{tabular*}
\end{table}

\section{What can incomplete histories establish?}\label{sec:free}

With two proposed edits per call on Django \#13741, we can enumerate both policies. Two couplings give the same disagreement rate of $28.315\%$ but Bayes risks of $0.04390$ and $0.13346$ after two calls (Appendix~\ref{app:editor}). Letting the agent write code changes the problem. Even the feasible outcome tables are now only partially known.

Qwen2.5-Coder, Granite and SERA each resume from 64 edits, half passing, for up to four calls of 448 tokens each (top-$20$, temperature $0.45$). We record the distribution on first visiting each prefix and grade only exact matches to evaluated patches.

\subsection{The effect of unobserved continuations}

We retain up to 32 and then 96 terminal strings per policy by branching to alternative tokens and continuing greedily. Each retains its original probability. Stop at the first unexplored edge. Let $M$ and $A$ indicate observed disagreement and agreement, respectively, both zero unless both grades are known. Over bicausal couplings of these stopped processes put
\begin{equation}
 L=\min_\pi\E_\pi M,\quad U=1-\max_\pi\E_\pi A,
 \quad W=U-L.
 \label{eq:width}
\end{equation}
At a paired prefix let $V$ denote minimum conditional disagreement and $D=p_S(k)-p_P(h)$ the signed difference in pass rates. Let $\ell,g$ be the separate minima of the observed baseline-only and watermarked-only pass probabilities. Applying~\eqref{eq:width} to continuations yields
\begin{equation}
 L\le V\le U,\quad V-D\ge2\ell,\quad V+D\ge2g.
 \label{eq:box}
\end{equation}
In particular $V-|D|\ge2\min(\ell,g)$. This is sharp if unknown outcomes can be assigned freely. When $\ell\le g$, assign every unknown baseline result a failure and every unknown watermarked result a pass. Identical patches may rule out such assignments.

\begin{theorem}\label{th:sparse}
At step $t$, intersect~\eqref{eq:box} with the interval for $D$ implied by observed successes and failures. Minimize $B(j,d)$ over candidate values $(j,d)$ of $(V,D)$ in this polygon, using zero after an unobserved exit. Let $b_t$ be the minimum expected value over prefix couplings. For every compatible completion let $r_a$ be the probability in arm $a$ of an unvisited or ungraded outcome. Then
\[
 0\le\mathcal R_t(1)-b_t\le r_P+r_S .
\]
Consistent refinement can only increase $b_t$.
\end{theorem}

The error bound follows because $B$ is 1-Lipschitz in the maximum norm on $|d|\le j\le1$. Missing probability bounds the uncertainty in each coordinate (Appendix~\ref{app:sparse}).

\begin{figure}[!htbp]
\captionsetup{width=.8\linewidth}
\centering
\includegraphics[width=.75\linewidth]{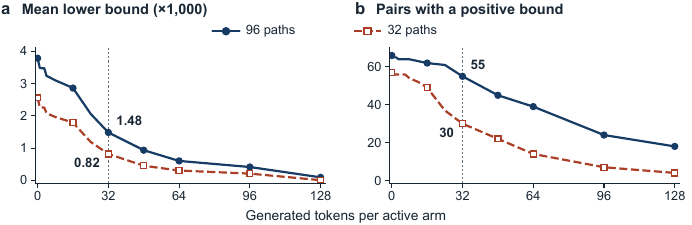}\caption{\textbf{Lower bounds on Bayes risk for 192 policy pairs.} \textbf{a}, Mean $b_t$ at two expansion budgets. \textbf{b}, Counts with $b_t>10^{-12}$. At token 32 the larger budget certifies 55 pairs, up from 30.}
\label{fig:bounds}
\end{figure}

\subsection{How much does further search buy?}
Tripling the budget reduces mean unvisited probability from $40.02\%$ to $35.59\%$. Visited but ungraded mass rises from $0.45\%$ to $0.90\%$. The mean lower bound on $\delta$ reaches 0.412\%. For 66 pairs it exceeds $10^{-12}$ and for 15 it exceeds 1\%. We certify $e>10^{-12}$ in 57 pairs. For Qwen2.5-Coder on Django \#13741, $\delta\ge18.55\%$.

The mean risk lower bound is $0.00378$ at the start and $0.00148$ after 32 tokens (Figure~\ref{fig:bounds}). On that Django example the corresponding bounds are $0.1521$ and $0.0673$. A decrease in a lower bound alone cannot measure information gain. Summing these bounds over time also allows a different coupling at each step. Proposition~\ref{prop:commonmiss} imposes one coupling throughout.

The allocation of a fixed budget also matters. We rank prefixes by the predicted decrease in $W$ per token, substituting the parent's modal continuation for the unknown one only in the ranking. At $20\%$ of a 4.44 million token budget the reduction in mean width is 2.248 percentage points, compared with 0.971 for ranking by probability and 2.202 for a marginal criterion. The latter does best on a separate Qwen3-Coder panel (Appendix~\ref{app:price}).

The mean interval for $\delta$ is $[0.412,47.13]\%$. A covariance bound lowers the upper end to $43.27\%$. For a specified continuation law, $6{,}144$ additional draws (976 ungraded) give a conditional $95\%$ interval of $[0.41,22.55]\%$, retaining the deterministic lower bound. Coverage assumes independence across arms and replicate blocks (Appendix~\ref{app:survey}). Since feasibility of $v$ can depend on the completion (Appendix~\ref{app:partialanchor}), we report regret only for complete trees.

\Needspace{5\baselineskip}
\section{What a specified replay can predict}\label{sec:warning}

Suppose we commit to one pairing rule and observe both histories. Can we predict which agent will abandon a correct repair \citep{termination}? Here the event is removal, even if the agent later recovers the repair.

Qwen2.5-Coder, Qwen3-Coder, Granite and SERA each review 32 passing drafts for up to eight calls with 16 seeds. Each edit adds a frame to a stack and an undo removes the top frame. We align Gumbel draws by issue, seed, call, token position within call and token identity, and repeat the baseline in reverse request order.

Of 2,048 pairs, the watermarked agent removes the original edit in 80 and the baseline agent in 73. Both remove it in 29. Thus the difference in rates is $0.34$ percentage points $[-2.15,2.49]$, whereas the probability of discordance is estimated at $95/2{,}048=4.64\%$ $[2.69,7.18]$. Baseline repeats disagree in three cases. One issue accounts for 13 baseline-only removals on Qwen3.

\subsection{Predicting a removal two calls ahead}

Let $T_a$ be the call of first removal in arm $a$, or $\infty$ if the edit survives. At call $t-2$ predict removal by $t$. Write
\[
 Z_t=\ind_{\{T_S\le t\}}-\ind_{\{T_P\le t\}}.
\]
Here a positive sign denotes watermarked-only removal. We require both agents to be active with the original edit at stack depth one or two and no prior removal. Of 7,752 such windows, 66 have $Z_t=1$ and 67 have $Z_t=-1$. These 133 windows arise from 74 pairs on 17 issues.

We simulate the intervening call twice per prefix pair. Score removal as one if observed and zero if impossible. Otherwise use the probability of the first token of \texttt{undo} at $t$. Subtract the joint hit probability under shared Gumbels from each marginal and average over replicates. Both simulation and the first-token approximation introduce error.

\begin{figure}[tbp]
\centering
\includegraphics[width=\linewidth]{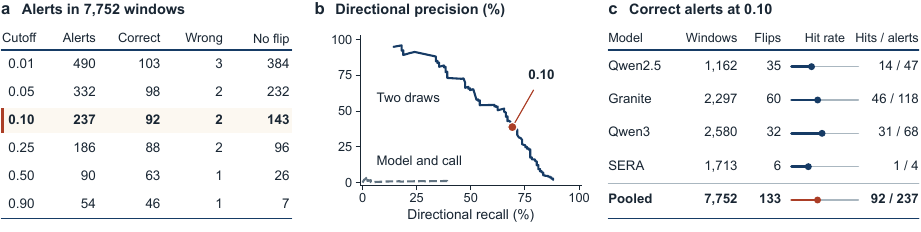}\caption{\textbf{Predicting discordant removals by the deadline.} \textbf{a}, Predict the sign of $\hat d$ when its magnitude reaches the threshold. \textbf{b}, Directional precision and recall at nonzero scores. At $0.10$ the precision is $92/237$ and recall is $92/133$. \textbf{c}, Points show the fraction of alerts in the correct direction at $0.10$, by model.}
\label{fig:predictions}
\end{figure}

Let $\hat d,\hat j$ be the difference and sum of the estimated probabilities of discordance in the two directions. The Brier sum
\[
 \tfrac12 (Z_t-\hat d)^2+\tfrac12 (|Z_t|-\hat j)^2
\]
distinguishes accuracy in predicting the direction of a change from accuracy in predicting its occurrence.

\begin{table}[htbp]
\captionsetup{width=.8\linewidth}
\caption{\textbf{Two-step prediction.} Mean squared errors multiplied by $10^3$. The last column averages the first two. Availability records which agents can still remove the draft in the training sample.}
\label{tab:pred}
\centering\small
\begin{tabular*}{.8\linewidth}{@{\extracolsep{\fill}}lrrr@{}}
\toprule
Predictor & Occurrence & Direction & Brier sum\\
\midrule
Model and call &16.97&17.36&17.16\\
Plus availability &17.02&17.41&17.21\\
Two simulations &10.36&11.06&10.71\\
\bottomrule
\end{tabular*}
\end{table}

We fit comparison frequencies by model and deadline on the broader set of 9,504 windows, using eight-fold cross-validation by issue (Appendix~\ref{app:risk}). The two simulations reduce the Brier sum by $0.00645$ $[0.00104,0.01499]$ (Table~\ref{tab:pred}). Setting $\hat d=0$ while retaining $\hat j$ increases the signed squared error by $0.00610$ $[0.00066,0.01450]$.

Among the 133 discordant windows the predicted sign is correct in 117, wrong in 12 and tied in four. This conditions on discordance. At $|\hat d|\ge0.10$ there are 92 correct alerts, two reversals and 143 false alarms on concordant windows (Figure~\ref{fig:predictions}).

Restricting attention to even deadlines eliminates overlapping windows. The signed squared error falls by $0.00594$ $[0.00130,0.01282]$ relative to the frequency estimate. For odd deadlines the interval includes zero. Throughout this section brackets give central $95\%$ ranges from 2,000 bootstrap resamples of the 32 issues. Predictions and simulations are held fixed. These comparisons are exploratory.

\subsection{Variation within an issue}
Does the forecast distinguish runs of the same model on the same issue? We permute scores across seeds at a common deadline within each such group (Appendix~\ref{app:risk}). Permutation increases the Brier sum from $0.01071$ to $0.01703$, a difference of $0.00632$ $[0.00301,0.01026]$. Averaging scores within the same 704 strata gives $0.01251$, an increase of $0.00180$ $[0.00028,0.00364]$.

On Django \#11119, two Granite runs have the same first four tool names and acceptance indicators. Only the watermarked agent removes the draft for seed 1733, and only the baseline does so for seed 1753. The forecasts have opposite, correct signs (Figure~\ref{fig:seeds}). For removal in the marked arm exactly at $t$ and no baseline removal through call eight, we also allow a baseline that has already submitted without removal. At $0.10$ we detect 31 of 51 events with 76 false alarms in 8,778 windows (Appendix~\ref{app:risk}).

\subsection{Removal and subsequent repair}

Of 80 removals under the watermark, 38 immediately follow a rejected edit. A rejection leaves the stack unchanged, so the next undo can remove a previous correct edit. The converse probability is small. Only 38 of 1,232 such histories lead to removal.

A removal need not imply failure. On Django \#11119 a Qwen agent removes the repair on call four and reconstructs it on call five. To examine the effect of preventing a removal, we branched at 41 selected undo requests and compared refusal with fresh execution accepting the request. Refusal converted 26 failures into passes and one pass into a failure. Fourteen gains occurred on the last call, when refusal mechanically preserved the passing patch.

In a separate study of 768 four-call pairs we crossed the initial exposure with the observation shown after call two. In 19 pairs only one arm removed the original edit. Twelve of these differences tracked the initial exposure alone, one the later observation alone and six both equally.

At 346 restored final decisions with a passing patch on top, 563--568 of 692 continuations passed without a message. Appending \emph{Undo will remove the initial repair} left 59 passes. \emph{Do not use undo} gave 677--679. With the first message Qwen showed perfect agreement across watermark conditions and passed only 24 of 316 times (Appendix~\ref{app:control}).

\Needspace{5\baselineskip}
\section{Discussion}

A text watermark can preserve the generation law on averaging over the key \citep{unbiased,distfree}. \citet{maxcoupling} use maximal coupling to correct token probabilities. In textGrain, transport couples the key randomness to a token subject to an entropy budget \citep{textgrain}. Here transport pairs two runs. Even equality of pass rates leaves open which repairs pass in both arms. Our intervention includes the content of the inserted observation. Its effect cannot be ascribed to the key alone.

\paragraph{What the history tells us.}
\citet{zhangcf} bound counterfactual probabilities from observational and experimental data. Pretreatment covariates can tighten bounds \citep{partialid}. Our history is generated \emph{after} the intervention point under the baseline policy. Specifying it changes the target. In Table~\ref{tab:conditioning} a known average becomes an interval for a particular repair.

Sequential analyses bound probabilities of necessity \citep{haugh} and counterfactual transitions \citep{lally}, or study how long the factual trajectory influences a simulation \citep{kazemi}. One can recover noise at the token level \citep{ravfogel} or couple features of actions \citep{pona}. The choice of step enters~\eqref{eq:law}. We choose a joint law before the runs start. Sequential reoptimization is a different problem \citep{equilibrium}.

For example, suppose one run generates a longer first command. Consuming a single stream of random numbers shifts the draws for the next command. Indexing by call as in Section~\ref{sec:warning} keeps them aligned. The same seed can implement either convention.

\paragraph{Replaying a decision with wmtrace.}
We developed \wmtrace{} to study where two runs first diverge and whether their outputs subsequently agree. At the token level, a researcher can \href{https://github.com/xiaoyulics/wmtrace/blob/main/docs/algorithms.md}{register a watermark processor}, compare it with built-in processors on the same prompt and switch processors for a \href{https://github.com/xiaoyulics/wmtrace/blob/main/docs/pulse.md}{single draw}. The original processor then resumes on both branches. Each vocabulary item receives the same Gumbel draw at the same position in both runs. The researcher can inspect the two score vectors and the sampled tokens at any later position.

To inspect one paired history as in Figures~\ref{fig:incident}--\ref{fig:atlas}, save the action log and draws. To vary the coupling as in Table~\ref{tab:conditioning}, we also save both choice probabilities at every node and the verdict at each leaf. This lets us change the pairing without querying either model again. Appendix~\ref{app:software} gives the replay commands and follows six more issues from the edited lines to the test verdicts (Figures~\ref{fig:widgets}--\ref{fig:firstsplit}).

Appendices~\ref{app:related} and~\ref{app:future} discuss related work and open questions about joint replay and ungraded patches.

\paragraph{What to report.}
Specify how the draws are aligned, report the resulting attribution, then give its range over couplings preserving the outcome table. Additional seeds measure variability within the chosen rule. Our bounds treat the recorded policies as known. If they are estimated, confidence statements must account for sampling error \citep{imbensmanski} and, in our SymPy example, retrospective selection.

For SymPy \#24443, as the risk for the repair in Table~\ref{tab:conditioning} moves from $0.85\%$ to $43.69\%$, that for the remaining successes moves from $42.00\%$ to $14.09\%$. Every admissible pairing gives this repair a chance of failure. They disagree on whether it was more vulnerable than the others.

\clearpage
\begingroup
\setlength{\bibsep}{2.4pt plus .5pt minus .3pt}
\renewcommand{\bibfont}{\fontsize{9.55}{11.35}\selectfont\interlinepenalty=10000\relax}
\urlstyle{same}
\providecommand{\doi}[1]{\href{https://doi.org/#1}{doi:~\nolinkurl{#1}}}
\pdfbookmark[1]{References}{references}
\bibliography{references}
\bibliographystyle{abbrvnat}
\clearpage
\endgroup
\appendix
\linespread{1.002}\selectfont
\pdfbookmark[0]{Appendices}{appendices}
\renewcommand{\sectionmark}[1]{\markboth{Appendix~\thesection.\enspace #1}{}}
\renewcommand{\runningname}{\nouppercase{\leftmark}}
\section{Mathematical preliminaries and external results}\label{app:math}

Throughout the appendices, \emph{plain} denotes the baseline condition $P$ and \emph{marked} the intervention $S$. An online pairing is a bicausal coupling of the policies. We call the set of paired histories at a fixed time a cut of the tree. An experimental cell fixes the issue, model, inference engine and order of the response options. We state the external results in the finite forms used below. Appendix~\ref{app:common} applies them to prediction at several times.

\subsection{One experiment, three masses}\label{app:mass}
Use a finite tree of depth $T$ per arm. Each vertex is the entire observable history, including feedback and padding. Two vertices with identical code can have different next-token laws. Let $u=(h,k)$ be a pair of histories at the same depth and $uij$ its child after symbols $i,j$. Write $o$ for the initial pair, $z_l=Y_S(l)-Y_P(l)$ at a paired leaf $l$, and $l\succeq u$ for descent. The following table also fixes the normalization at intermediate nodes.
\begin{center}
\small
\begin{tabular*}{.99\linewidth}{@{\extracolsep{\fill}}llll@{}}
\toprule
Mass at $u$ & Initial pair $o$ & Conditional on $u$ with $x_u>0$ & At leaf $l$\\
\midrule
$x_u=\sum_{l\succeq u}x_l$ & $1$ & normalizing probability & $x_l$\\
$y_u=\sum_{l\succeq u}x_l z_l$ & $m$ & $d_u=y_u/x_u=D_t$ & $x_lz_l$\\
$s_u=\sum_{l\succeq u}x_l|z_l|$ & $v_\pi$ & $j_u=s_u/x_u=J_t^\pi$ & $x_l|z_l|$\\
\bottomrule
\end{tabular*}
\end{center}
All three masses add over children. Write $p_i=K_t^P(i\mid h)$ and $q_j=K_t^S(j\mid k)$ locally. Define the transportation polytope $\Gamma(p,q)=\{\gamma\ge0:\gamma{\bf1}=p,\ \gamma^\top{\bf1}=q\}$. A prefix flow belongs to $\mathcal X$ if
\begin{equation}
 x_o=1,\qquad x_{uij}\ge0,\qquad
 \sum_jx_{uij}=x_u p_i,\qquad \sum_ix_{uij}=x_u q_j .
 \label{eq:massflow}
\end{equation}
This is a nonempty bounded polytope. Independent transitions are feasible. Reached histories have normalized matrices $\gamma_u(i,j)=x_{uij}/x_u$. At every pair, even one unreachable under the chosen coupling, define $d_u=p_S(k)-p_P(h)$ by evaluating the two prescribed subtrees. A null pair requires no division.

\paragraph{Bicausal disintegration and dynamic programming.}
For fixed finite path laws and bounded leaf cost $C$, the joint laws satisfying~\eqref{eq:law} are exactly the flows~\eqref{eq:massflow}. The minimum cost from $u$ is
\[
 F_l=C_l,\qquad F_u=\min_{\gamma\in\Gamma(p,q)}\sum_{ij}\gamma_{ij}F_{uij}.
\]
This is the finite-history form of \citet{causal} (\href{https://arxiv.org/pdf/1606.04062\#page=16}{preprint, Props.~5.1--5.2}), also related to the Markov recursion in \citet{moulos}. Conditional probabilities give the row and column equations. Conversely multiply the local kernels along paths, using any feasible kernel at null histories. Backward induction bounds every continuation from below and pasting minimizing kernels attains the bound. The result needs no state compression. It also applies when we stop at the first member of a fixed cut intersecting each path once. With $C=|Z|$ it gives $V_u$, with a cut cost it gives $\mathcal T_{0:t}$. Applying the same induction to each arm separately yields
\[
 y_u=x_u\{p_S(k)-p_P(h)\},\qquad
 \Pr_\pi(Z=\pm1,\ u\text{ reached})=(s_u\pm y_u)/2 .
\]
In particular $d_u$ is fixed at a given history, while $j_u$ can depend on all subsequent choices. A change of clock changes the rows and columns that must be preserved. A change of endpoint changes the leaf values.

\subsection{Local coupling and optimization facts}\label{app:localfacts}
\paragraph{Fr\'echet bounds and common quantiles.}
For Bernoulli margins $a,b$, the joint mass $r$ of two ones lies in $[(a+b-1)_+,\min(a,b)]$. Indeed the four cells are $r,a-r,b-r,1-a-b+r$. A uniform $U$ thresholded at $a,b$ attains the upper end. Replacing the second draw by $1-U$ attains the lower end. Thus the minimum mismatch is $|a-b|$. Applying this to verdicts and drawing paths conditionally on their grades gives hindsight matching. Applying it at each symbol yields feasible binary actions for Appendix~\ref{app:sparse} and the bounds on simultaneous moves in Appendices~\ref{app:proof} and~\ref{app:control}.

For $A,B\in[0,1]$ write $A=\int_0^1\ind_{\{A>s\}}\,ds$ and similarly for $B$. Integrating the two-indicator covariance over both thresholds gives $\operatorname{Cov}(A,B)$. A common uniform fed to their increasing quantile functions attains all upper intersection bounds at once \citep{extremal}. Tokens with equal scores are drawn within the tie in proportion to their prescribed masses. For a partition $G$, expansion of the product around the conditional means gives
\[
 \operatorname{Cov}(A,B)=\operatorname{Cov}(\E[A\mid G],\E[B\mid G])+
 \E[\operatorname{Cov}(A,B\mid G)] .
\]
This is the two-level construction of Appendix~\ref{app:proof}. The mean over a group of hidden tokens holds against each opposing group only for a construction that preserves the conditional weights within that group.

\paragraph{Gluing and total variation.}
If $\gamma_{ij}$ and $\eta_{jk}$ have common middle marginal $q$, their joint extension has mass $\gamma_{ij}\eta_{jk}/q_j$ when $q_j>0$ and zero otherwise \citep{cot}. Summing over the outer indices verifies the margins. Applied at each triple of histories this preserves the two adjacent online laws. After marginalizing the middle history the outer next-step margins still depend only on their respective pasts. Thus a terminal pseudometric induces a pseudometric on policy trees by the triangle inequality. This is used for the derivative and the one-step comparison in Appendices~\ref{app:tangent} and~\ref{app:once}. For probability vectors $p,q$, matching the common mass $\min(p_i,q_i)$ first leaves disjoint residuals of size $\mathrm{TV}(p,q)=\frac12\sum_i|p_i-q_i|$. No coupling can put more on the diagonal. For $f\in[l,h]$ the expectation difference is at most $(h-l)\mathrm{TV}(p,q)$ in absolute value, by this construction.

\paragraph{Finite convex combinations.}
In a real vector space of dimension $d$, any point of the convex hull of a set is a mixture of at most $d+1$ points of that set (Carath\'eodory's theorem). Given a larger mixture with positive weights, affine dependence gives a nonzero perturbation of the weights with zero sum and zero change to the mixture. Move until the first weight vanishes, and repeat. In particular the convex hull of a compact set is compact. For a point outside such a convex set, the vector from that point to its nearest point in the set strictly separates the two, by differentiating squared distance along each segment starting at the nearest point.

\paragraph{Finite polyhedra and linear programming.}
A bounded nonempty polytope is the convex hull of finitely many vertices. One can split any nonvertex along a feasible line in its minimal face until the two endpoints acquire additional tight constraints, then iterate in lower dimension. Consequently a linear objective attains both extrema at vertices and a concave objective attains a minimum there. For a compact polytope $K$, linear $f,g$, and feasible budget $b$, finite linear programming duality \citep[Ch.~5]{boyd} gives
\[
 \min_{x\in K:g(x)\le b}f(x)=
 \max_{\lambda\ge0}\left\{\min_{x\in K}(f(x)+\lambda g(x))-\lambda b\right\}.
\]
To see this even at the smallest feasible $b$, project to the polygon $(g,f)$. If a global minimum is feasible take zero price. Otherwise a supporting line of nonpositive slope $-\lambda$ exists at the active lower boundary, using the first finite edge at the left endpoint. For \eqref{eq:frontier} this argument applies after fixing the optimal suffixes. For the token allocation bound~\eqref{eq:dual} it applies to the fractional relaxation after reversing signs. For discrete choices any nonnegative price still gives a valid upper bound by weak duality.

\Needspace{5\baselineskip}
\subsection{Information, prediction and sampling}\label{app:prob}
\paragraph{Conditional projection and Jensen's inequality.}
For nested finite $\sigma$-fields $\mathcal G\subseteq\mathcal H$ and square-integrable vector $U$, put $U_{\mathcal H}=\E[U\mid\mathcal H]$. Averaging the finer cells gives $\E[U_{\mathcal H}\mid\mathcal G]=U_{\mathcal G}$. Convexity on each cell implies $\phi(U_{\mathcal G})\le\E[\phi(U_{\mathcal H})\mid\mathcal G]$ for any convex $\phi$. This yields the increment sign in~\eqref{eq:sign}. The residual has zero inner product in expectation with every $\mathcal H$-measurable vector, by conditioning. Thus for any $\mathcal H$-measurable prediction $f$,
\[
 \E\|U-f\|^2=\E\|U-U_{\mathcal H}\|^2+\E\|f-U_{\mathcal H}\|^2 .
\]
A randomized forecast retains this lower bound if its extra draws are conditionally independent of $U$ given $\mathcal H$. Taking $f=U_{\mathcal G}$ measures exactly the gain from learning $\mathcal H$.

\paragraph{Quadratic scoring.}
For $U=(\ind_{\{Z=1\}},\ind_{\{Z=-1\}})$ the conditional mean minimizes the sum of two binary squared errors \citep{quadratic}. This convention omits the third squared error for agreement. Substituting the two means $(j\pm d)/2$ gives risk $B(j,d)=j-(j^2+d^2)/2$. For a prediction with sum $\hat j$ and difference $\hat d$, the excess at $u$ is $\{(j_u-\hat j)^2+(d_u-\hat d)^2\}/2$. Hence a model that predicts only occurrence can leave signed error even at the correct total rate. A policy that uses only one agent's observed prefix has a smaller information set than the paired auditor.

\paragraph{Shared Gumbel draws.}
On a finite alphabet with probability vectors $\mu,\nu$, share independent standard Gumbels across the arms by token index. The maximizers of $\log\mu_i+G_i$ and $\log\nu_i+G_i$ have the prescribed marginals. The probability of both choosing $i$ is zero if either mass vanishes and otherwise
\[
 h_i=\left[\sum_j\max\left\{\mu_j/\mu_i,\nu_j/\nu_i\right\}\right]^{-1}
 \quad\text{\citep[Prop.~1]{lorberbom}}.
\]
To verify both statements, put $E_i=\exp(-G_i)$. These are independent unit exponentials. The minimum of the clocks $E_i/\mu_i$ has index $i$ with probability $\int_0^\infty\mu_i e^{-x\sum_j\mu_j}dx=\mu_i$. Given $E_i=x$, simultaneous selection requires every $E_j$, $j\ne i$, to exceed $x$ times the larger ratio. Integrating those survival probabilities against $e^{-x}$ proves the claim. Appendix~\ref{app:risk} applies it to one lexical decision, under ideal continuous draws.

\paragraph{Independent bounded sums.}
If $X_i$ are independent given a frozen pilot and each lies in an interval of length $w_i$ fixed by that pilot, then, conditionally and for $z>0$,
\[
 \Pr\left(\sum_i(X_i-\E X_i)\ge z\right)\le
 \exp\!\left(-2z^2\big/\textstyle\sum_i w_i^2\right)
 \quad\text{\citep[Thm.~2]{hoeffding}} .
\]
Here expectations are conditional too. Apply the statement to $-X_i$ for the other tail. A zero denominator gives a deterministic sum. In Theorem~\ref{th:panel} each side has $Kn$ block observations, with squared widths summing to $n\sum_j w_j^2$. Set the tail probability to $\alpha/2$ per side, divide the sum by $Kn$ and take a union bound. The two sides may be dependent. Independence of arm draws within a cell enters separately when taking the expectation of a product. The issue-resampling ranges of Section~\ref{sec:warning} are descriptive percentiles and do not invoke this inequality.

\clearpage
\section{Partial identification conditional on the joint outcome law}\label{app:anchor}

\subsection{A common component and an operational lower bound}
All comparisons in Section~\ref{sec:identity} condition on the same plain arm, including the sampling distribution of its early decisions. For $v>0$, put $\nu_x(h)=a_x(h)/v$. These are probability laws on plain prefixes \emph{conditional on a flip}. For a finite collection the common component in Theorem~\ref{th:core} is the mass of the coordinatewise minimum, extending the usual two-law overlap \citep{overlap}. For a compact family select one attaining flow per coordinate. This finite subfamily has exactly the same lower envelope. The common component is a statement about distributions. There is no assertion of a unique latent seed shared by all policies.

The growth of the deficit has a simple decomposition. The amount lost on revealing the next symbol is
\[
 M_{t+1}-M_t=
 \sum_{|h|=t}\left[\min_{x\in\mathcal P}\sum_i a_x(hi)
                      -\sum_i\min_{x\in\mathcal P}a_x(hi)\right].
\]
Each bracket is nonnegative. It vanishes exactly when the children have a common minimizer, by compactness. The same order of minimization appears when comparing one risk curve to independently optimized dates. The two operations act on different functions of the flow and can give very different results.

\paragraph{From possibility to probability.}
On positive-mass histories put $L_t(h)=\min_\pi q_t^\pi(h)$ and $U_t(h)=\max_\pi q_t^\pi(h)$ over the specified compact class. For any one admissible $\pi$,
\[
 M_t=\int_0^1\Pr_\mu\{L_t(H_t^P)\le s<q_t^\pi(H_t^P)\}\,ds,\qquad
 \E_\mu(U_t-L_t)=\int_0^1\Pr_\mu\{L_t(H_t^P)\le s<U_t(H_t^P)\}\,ds .
\]
Integrate each indicator first in $s$ and use $\E_\mu q_t^\pi=v$. The first integral counts, across thresholds, the positive answers under one rule that cease to hold under at least one alternative. Its value is independent of the rule. The second counts all histories on which the answer can vary, allowing both witnesses to depend on the history. Both identities apply within the success stratum after replacing the path law by $\mu(\cdot\mid Y_P=1)$, the mean by $\eta_1$ and the targets by the success-conditioned probabilities below, with the deficit defined in that stratum.

\paragraph{How much can two rules reassign?}
Write $W_h=\max_x a_x(h)-\min_x a_x(h)$, and let $\mathcal D_t$ be the maximum over two admissible rules of the total variation distance of their conditional flip laws multiplied by $v$. On this finite set,
\[
 \max_h W_h\ \le\
 \mathcal D_t =
 \max_{E\subseteq\{h:|h|=t\}}
 \left(\max_x\sum_{h\in E}a_x(h)-\min_x\sum_{h\in E}a_x(h)\right)
 \ \le\ M_t .
\]
The middle equality follows by taking the positive part of a signed measure with total mass zero. The lower bound chooses a singleton event. Subtracting $\ell_t$ from both laws gives the upper bound. Rules may differ by experimental cell. For an equally weighted panel with the cell retained as a label, the conditional flip distribution weights cells by $v$. The resulting bounds on the maximum total variation distance at $v_s$ are $3.02\%$ and $5.59\%$. For Qwen3-Coder alone the upper bound is $0.22\%$. Taking one shared algorithm across all cells would be a further restriction.

\paragraph{The converse separation.}
An invariant distribution on full plain traces need not determine the paired risk curve. Both agents draw an early/late bit uniformly. Plain reveals a fresh fair verdict at step two if early and four if late. Marked reveals it at step three or five respectively. At all other steps after the first, emit zero. The endpoint is the logical OR of bits two through five. Conditional on both schedules the verdicts are independent fair draws by~\eqref{eq:law}. Thus for every full trace of either arm the chance of a flip is $1/2$ under any pairing. Both common masses equal $\delta=1/2$. At time three, equal schedules give risk $(0+3/8)/2=3/16$ and opposite schedules give $1/4$, because exactly one verdict has been revealed in the latter case.

\subsection{Exact coordinate intervals}
For an ordinary prefix event $E=\{H_t^P=h\}$ the polygons of Section~\ref{sec:theory} simplify further. Once membership is decided the ordinate is either zero or the whole disagreement probability. Only ancestors of the target baseline path, paired with possible marked histories, require two-dimensional sets.

\paragraph{Implementation.}
For a binary next step, the two local endpoints follow from Appendix~\ref{app:localfacts}. We store lower chains for both signs of the ordinate. The lower chain of a sum is obtained by adding boundary edge vectors in increasing slope order, because a supporting direction optimizes the summands separately. Take the lower convex hull of the merged candidates. Endpoint weights and cross products use integers on a common dyadic scale. An interior slice uses rational interpolation, with rounding only for reported numbers. Complexity depends on the number of retained vertices. The construction does not require listing all full plans.

At $\delta$ the direct implementation first keeps the faces in~\eqref{eq:vdp}. To match the risk curve too, optimize the tuple $(\sum_t R_t,R_0,\ldots,R_{T-1})$ in lexicographic order on these faces. Conditional costs in a subtree share the same positive incoming factor, so replacing a reached subtree by a lexicographically better one strictly improves the whole tuple. All local ties are retained. The flip mass for a prescribed prefix is then an ordinary linear transport on the retained faces. This argument applies to this exposed face. Intersecting with an arbitrary prescribed risk vector may require extra equality constraints across subtrees.

\paragraph{Replication checks.}
The two independent calculations agree on both envelope sums and the common deficit at all seven cuts of all 612 minimum tables. Small-tree tests separately enumerate local endpoint plans and intersect pairs of projected points at fixed rates. They include zero-probability branches, non-dyadic interpolation and a case where the chronological tie-break matters. The reported percentages after omitting issues or models recompute numerator and denominator on retained cells. No variation over seeds is needed for this arithmetic on the archived probability laws.

\paragraph{Decoding the examples.}
For SERA on SymPy \#24443 we use vLLM with reversed option labels. The semantic encodings of the highlighted plain trajectories are \texttt{001111} and \texttt{011100}, in decision order from inspection to final submission. The first ends with snapshot zero after undoing a switch. The second keeps snapshot one. Both use the same measured action laws at temperature $0.45$. We choose the largest width in \emph{joint} probability mass, before conditioning, independently in each comparison. This favors paths reached often enough to affect the panel calculation. The intervals are model-based identification regions, not sampling intervals for a fresh benchmark run.

The prefixes in Table~\ref{tab:conditioning} are the first $t$ digits of \texttt{001111}. Theorem~\ref{th:core} makes no monotonicity assertion for the width at a single prefix.

Under the successive optimizations of Theorem~\ref{th:common}, the second path \texttt{011100} has baseline probability $12.49\%$. At the rate $v_s$, 29 pairs admit a reduction in mean prediction risk greater than $0.001$ relative to common uniforms. The largest certified reduction occurs on this same issue, with risk falling from $0.24790$ to at most $0.23190$.

\paragraph{Conditioning on success in Tables~\ref{tab:conditioning}--\ref{tab:depth}.}\label{app:crossing}
We use the success-conditioned intervals $I_h(v)$ and their endpoints $l_h(v),u_h(v)$ from Section~\ref{sec:theory}. We applied this calculation to all $33{,}660$ positive-mass prefix events across seven depths and 612 policy pairs, at both $\delta$ and $v_s$. All $11{,}016$ terminal intervals at each rate agree exactly with the computation of~\eqref{eq:plain} restricted to successful leaves. We also verified the seven intervals for SymPy against a direct linear program on paired histories.

\paragraph{What is averaged.}
Index policy pairs by $i$. With $i$ restored as a subscript, the weight of a prefix in a group of pairs is $m_{ih}/\sum_i p_{P,i}$. Equivalently, first sample the pair uniformly and the baseline path from its policy, then condition on baseline success. Table~\ref{tab:models} uses these weights for its last six columns. For each threshold $s$, Some and Every average $\ind_{\{u_{ih}>s\}}$ and $\ind_{\{l_{ih}>s\}}$ with these weights. At $v_s$ and $t=6$, the percentages at $s=0,0.01,0.05,0.50$ are respectively $(99.92,86.80)$, $(42.88,39.18)$, $(29.48,25.91)$ and $(6.11,4.65)$. Strict positivity here refers to the recorded kernels and can depend on very small probabilities. The columns headed Cross and $\pm5$ pp use respectively
\[
 l_{ih}(v_i)<\eta_{1,i}(v_i)<u_{ih}(v_i),
 \qquad
 l_{ih}(v_i)+0.05\le\eta_{1,i}(v_i)\le u_{ih}(v_i)-0.05.
\]
Both comparisons use rational endpoints before rounding. A crossing means that the ordering of this history and the average success in the same pair can reverse. There need be no single pair of couplings witnessing all these reversals simultaneously. The thresholds describe effect size and have no significance level.

For each pair, under any coupling the conditional probability at $h$ is the average of the probabilities at its children with fixed weights $m_{ha}/m_h$. Suppressing the pair index and writing $a$ for the next symbol, we obtain
\[
 m_h\{u_h(v)-l_h(v)\}\le
 \sum_{a:m_{ha}>0}m_{ha}\{u_{ha}(v)-l_{ha}(v)\}.
\]
This follows by taking the maximum and minimum separately. Summing proves monotonicity of the average width. The same calculation gives no such inequality for threshold crossings. For example, the parent can cross the threshold while one child's interval lies entirely above it and another's entirely below.

\paragraph{Sensitivity to the reference rate.}
The independent coupling $\mu\otimes\nu$ has rate $v_\perp=p_P+p_S-2p_Pp_S$ and conditional loss probability $1-p_S$ on every $E_h$. For $\delta\le v<w<v_\perp$, set $\alpha=(v_\perp-w)/(v_\perp-v)$. Mixing any coupling at $v$ with independence, using weight $\alpha$ on the former, gives
\[
 \alpha\{I_h(v)-\eta_1(v)\}\ \subseteq\ I_h(w)-\eta_1(w).
\]
Indeed the constraints on flows are linear, $m_h$ is fixed, and $\eta_1$ is affine in the rate. Hence a strict crossing persists along this segment. The guaranteed margin is multiplied by $\alpha$, which may be very small. This argument concerns variation of the rate at a fixed depth. The change with depth in Table~\ref{tab:depth} holds the rate fixed.

In 611 of the 612 pairs $v_s<v_\perp$. The exception is Qwen3-Coder with vLLM on Django \#12708 in the reversed label order. At the minimum table the terminal crossing and five-point rates are $5.019\%$ and $0.029\%$, compared with $22.450\%$ and $1.480\%$ at $v_s$. The five-point criterion requires $\eta_1\in[0.05,0.95]$. Restricting to the same 244 pairs satisfying this necessary condition at both rates gives $0.108\%$ and $5.057\%$. At $v_s$ the probability of a width of at least 1, 5, 10, 20 and 40 percentage points is respectively $12.43\%$, $4.89\%$, $3.15\%$, $1.74\%$ and $0.77\%$. Only $1.46\%$ of successes have an interval strictly containing $1/2$. These probabilities refer to the selected complete reviewers, with no extrapolation to the free generators.

\subsection{Attribution with a partially observed tree}\label{app:partialanchor}
We give a certificate for a \emph{fixed} flip rate, complementary to the prediction result of Appendix~\ref{app:censor}. The rate fixes the verdict table within each completion. Across completions the pass marginals, and thus the tables, can differ. The difficulty is that a small error in the flip rate can move assignments substantially (Theorem~\ref{th:tent}). We therefore require evidence that the prescribed rate is attainable.

Use a finite, observable partition of plain traces, indexed by $h$ with known probabilities $\rho_h$. A cut through a partly expanded tree can keep each first exit as a separate bin. For each stopped paired flow $x$, let $k(x)$ be the mass of known flips and $q(x)$ one minus the mass of known agreements. Let $k_h(x)$ denote the mass of known flips in bin $h$. A completed flow projecting to $x$ has total rate in $[k(x),q(x)]$ and bin mass between $k_h(x)$ and $k_h(x)+q(x)-k(x)$. Every stopped flow can be lifted, as in Appendix~\ref{app:censor}. Both bounds hold even if the true labels are shared across repeated artifacts.

\begin{proposition}[An interior table certificate]\label{prop:inside}
Let $\epsilon=r_P+r_S$ be the sum of missing grade masses. Suppose
$a=\min_x q(x)<v<b=\max_x k(x)$. Then $v$ is feasible for \emph{every} compatible completion. Put $d=\min(v-a,b-v)$ and solve the observable linear programs
\[
 L_h(v)=\min_{x:\, k(x)\le v\le q(x)} k_h(x).
\]
In each completion let $\ell(h)$ be the minimum flip mass in bin $h$ at rate $v$. Then
\[
 L_h(v)\ \le\ \ell(h)\ \le\
 \min\left\{\rho_h,\ L_h(v)+\epsilon+\rho_h\frac{\epsilon}{d+\epsilon}\right\}.
\]
Thus the common mass lies between the sums of the two endpoints. For a fixed finite partition and rates bounded away from the two certified endpoints, this interval shrinks to zero width with $\epsilon$.
\end{proposition}

\paragraph{Proof.}
The two extreme stopped plans lift to rates at most $a$ and at least $b$, so mixing achieves $v$. Projecting a true optimizer proves the lower bound. Conversely lift a minimizer of $L_h$. Its bin mass is at most $L_h+\epsilon$, since $q-k\le\epsilon$ by the union bound. Its actual rate $v'$ satisfies $|v'-v|\le\epsilon$. If $v'>v$ mix with the low-rate witness, and if $v'<v$ mix with the high-rate one. To hit $v$ exactly requires weight at most $|v'-v|/(|v'-v|+d)$ on the new witness. Every bin mass is at most $\rho_h$, yielding the upper bound. \hfill$\square$

When the two witnesses fail to bracket the requested rate, this result certifies no common feasibility. The lower linear program still applies to completions admitting the table. The observed lower bound on disagreement alone cannot certify stable attribution. Section~\ref{sec:free} reports the limits of coverage on the free-editor trees and does not extrapolate the complete-panel overlap to that setting.

\subsection{Statistical experiments and minimax regret}\label{app:geometry}

\paragraph{Two prediction problems.}
Let $\Theta=(Y_P,Y_S)$ and let $F=\ind_{\{Y_P\ne Y_S\}}$. For every $\pi$, define $\Lambda_t^\pi=\mathcal L_\pi(\Theta\mid\mathcal F_t)$. The distribution of $\Lambda_t^\pi$ determines the Bayes risk of every finite decision problem about $\Theta$ at time $t$. Indeed, with loss $L(\theta,a)$ and finite action set $\mathcal A$, the risk is
\[
 \E_\pi\left[\min_{a\in\mathcal A}\sum_\theta \Lambda_t^\pi(\theta)L(\theta,a)\right].
\]
For attribution the signal must retain a fixed interpretation across experiments. For example, $h$ must refer to the same saved baseline execution regardless of the coupling. The information about $\Theta$ in a signal may be unchanged by a relabeling that interchanges two such executions.

\paragraph{Proof of Theorem~\ref{th:tent}.}
In the construction in Section~\ref{sec:identity}, any joint law of the three bits with $(G,A)$ uniform on the four pairs and $K$ fair is admissible. Conditional on $(G,A,K)$ draw $Y_P$ from its kernel given $G$, and set $Y_S=K$. Conversely~\eqref{eq:law} forces this second step. Mixing $K=G$ and $K=1-G$ realizes every $r=\Pr(K\ne G)\in[0,1]$. Since both bits are fair, $r$ fixes their joint distribution, and $v=\delta+2\varepsilon r$. The posteriors are the fixed prior, the law of $(Y_P,K)$ given $(G,K)$, and the point mass at the terminal pair. Their joint law thus depends only on $v$.

Set $b_{ga}=\Pr_\pi(K\ne G\mid G=g,A=a)$. Fairness requires $b_{g0}+b_{g1}=2r$ for each $g$, and these constraints with $0\le b_{ga}\le1$ suffice. Thus $b_{ga}$ ranges over $[(2r-1)_+,\min(2r,1)]$. Given $(G,A)=(g,a)$ the change probability is $\delta+2\varepsilon b_{ga}$. Given also $Y_P$, it is $b_{ga}$ if $Y_P=g$ and $1-b_{ga}$ otherwise.

Assign the two endpoints to $a=0,1$, then interchange them. The resulting two couplings attain opposite extremes simultaneously at every history. The pointwise midpoint has mean $v$ because it averages two feasible functions. The half-width is constant over histories at a given time, equal to $\min(r,1-r)$ at time two and $2\varepsilon\min(r,1-r)$ at time one. It therefore equals $M_t$ by summing the lower endpoints with weights $\mu(h)$. The midpoint attains worst-case squared error $M_t^2$, and the distance $2M_t$ between the two extreme functions precludes a smaller radius. This proves~\eqref{eq:tent}. \hfill$\square$

\paragraph{A direct comparison of experiments.}
For finite signals an experiment is a stochastic matrix with rows indexed by states and columns indexed by signals. If one matrix is obtained by postmultiplying another by a stochastic matrix, any decision rule for the former can be simulated using the latter. Simulability in both directions implies equality of all attainable risks \citep{decision}. We need only this implication. Restrict states to those of positive probability. In Theorem~\ref{th:tent}, given $(G,K)$, the baseline output is independent of $A$. To simulate the signal under $\pi'$ from that under $\pi$, retain $(G,K)$ and redraw $A$ from $\Pr_{\pi'}(A\mid G,K)$. Leave the second step unchanged. For each state this gives its correct conditional signal law. The same construction works in reverse and the simulation uses no future observations. Hence the experiments are Blackwell equivalent at each time. In this example even an observer making sequential decisions with payoffs depending only on the decisions and $\Theta$ can transfer a policy by this simulation, provided the decisions do not affect the process. Here we use a simulation available at each date. Equivalence at separate dates alone would not supply such a simulation \citep{greenshtein}.

\paragraph{A fixed baseline space.}
Write $\mu_t$ for the distribution of $H_t^P$ under $\mu$ and regard prefix functions as functions on the full baseline path space. The projection identity is
\[
 q_t^\pi=\E_\pi[J_t\mid\mathcal G_t]
        =\E_\mu[q_T^\pi\mid\mathcal G_t],\qquad
 \E_\pi[(F-f)^2]-\E_\pi[(F-q_t^\pi)^2]=\|f-q_t^\pi\|_\mu^2
\]
for every $\mathcal G_t$-measurable $f$, by conditioning on $H_t^P$. Thus $R_t$ concerns irreducible prediction error under one specified coupling, while $\rho_t$ is the cost of using one baseline predictor across the class. The two losses need not agree, even on the same history.

\paragraph{Proof of Theorem~\ref{th:core}.}
Write $\Delta J_t=J_{t+1}-J_t$ and similarly for $D_t$. Both processes are martingales. Expanding~\eqref{eq:target} gives
\[
 R_t(\pi)-R_{t+1}(\pi)=\tfrac12\E_\pi[(\Delta J_t)^2+(\Delta D_t)^2].
\]
Projection onto $\mathcal G_t$ sends $\mathcal Q_{t+1}$ onto $\mathcal Q_t$ and contracts distances. Projecting any enclosing ball proves $\rho_t\le\rho_{t+1}$. The pointwise minimum of the $q_t^\pi$ is a supermartingale under $\mu$ with mean $C_t$, so $M_t$ is nondecreasing. Since each $q_t^\pi$ has mean $v$, the minimum has mean $v$ exactly when the functions coincide on all positive-mass histories. This is equivalent to zero radius. At the root all functions equal $v$.

Put $\eta(Y_P)=\E_\pi[F\mid Y_P]$, fixed by the table. As a predictor at time $T$ it has total risk $\sigma^2=\E\{\operatorname{Var}(F\mid Y_P)\}$, which bounds its excess risk. The law of total variance gives $\sigma^2\le v(1-v)$. We prove sharpness below.

\paragraph{A variance representation.}
Let $\lambda$ range over finitely supported probability measures on $\mathcal P$, and write $m_t^\lambda=\int q_t^\pi\,d\lambda(\pi)$. Define the dispersion
\[
 V_t(\lambda)=\int\|q_t^\pi-m_t^\lambda\|_\mu^2\,d\lambda(\pi).
\]
The squared radius in~\eqref{eq:radius} has the exact representation
\begin{equation}
 \rho_t=\max_\lambda V_t(\lambda),\qquad
 V_{t+1}(\lambda)-V_t(\lambda)=
 \E_\mu\operatorname{Var}_{\pi\sim\lambda}\left(q_{t+1}^\pi-q_t^\pi\right).
 \label{eq:dispersion}
\end{equation}
The first identity is the variance characterization of the circumradius \citep{limmccann} applied to the compact set of vectors $(\sqrt{\mu(h)}q_t^\pi(h))_h$. We give the argument to exhibit the maximizing mixture. It suffices to use $|\operatorname{supp}\mu_t|+1$ couplings. To see this, the mean squared error of any center $f$ against $\lambda$ equals $V_t(\lambda)+\|f-m_t^\lambda\|_\mu^2$. This gives the lower bound. Conversely, take a center $f_*$ of the smallest enclosing ball of the compact set $\mathcal Q_t$. It belongs to the convex hull of its farthest points. Otherwise strict separation gives a direction moving the center toward every farthest point. By compactness this strictly reduces the maximum squared distance for a sufficiently small step. Use the finite convex combination result in Appendix~\ref{app:localfacts} to represent $f_*$ by these points. The resulting $\lambda$ attains the radius squared. For the second identity, subtract the mean martingale from each $q^\pi$ and apply orthogonality of increments. One must keep $\lambda$ fixed in this subtraction. A maximizing mixture can change with $t$.

The identity provides another interpretation of the separation. The reduction in $R_t$ depends on variation of the paired posterior under one coupling. The increase in $V_t(\lambda)$ depends on how much the update for a fixed baseline trajectory varies \emph{across} couplings. In Theorem~\ref{th:tent}, an equal mixture of the two opposite assignments attains the maximum simultaneously at all times.

\paragraph{Sharpness for an arbitrary joint distribution.}
Write $\eta_y=\Pr(F=1\mid Y_P=y)$ for strata of positive probability and let $\sigma^2=\E\{\operatorname{Var}(F\mid Y_P)\}$. Consider any finite mixture $\lambda$ on $\mathcal P$. The law of total variance, applied first within each trajectory and then within each stratum, gives
\[
 \sigma^2-V_T(\lambda)
 =\int\E_\mu\bigl[q_T^\pi(1-q_T^\pi)\bigr]\,d\lambda(\pi)
     +\|m_T^\lambda-\eta(Y_P)\|_\mu^2 .
\]
Indeed, every $q_T^\pi$ has conditional mean $\eta(Y_P)$ given $Y_P$. Expand the square about the mixture mean and use $F^2=F$. Together with~\eqref{eq:dispersion}, this proves that a given class attains the bound in Theorem~\ref{th:core} precisely when there is a finite mixture of deterministic assignments of change whose mean at every positive-mass trajectory is the corresponding $\eta_y$.

\paragraph{Sharpness with a finite number of couplings.}
For an equally weighted mixture of $n$ couplings let $a_y=n\eta_y-\lfloor n\eta_y\rfloor$. Over all finite policy pairs with this table the largest possible dispersion is
\[
 \max V_T(\lambda)=\sigma^2-\frac{\E[a_{Y_P}(1-a_{Y_P})]}{n^2}.
\]
Indeed, conditional on $h$, draw bits $A_i$ with means $q_T^{\pi_i}(h)$ and put $N=\sum_i A_i$. The variance over the uniform index $i$ is convex in the vector of values, so replacing the probabilities by these bits can only increase expected dispersion. Conditional on $Y_P=y$ the expected variance of the bits across indices is $\eta_y(1-\eta_y)-\operatorname{Var}(N\mid y)/n^2$. Since $\E[N\mid y]=n\eta_y$, the integer $N$ has variance at least $a_y(1-a_y)$. This follows by taking expectations of $(N-b)(N-b-1)\ge0$ with $b=\lfloor n\eta_y\rfloor$.

For equality use one step. The baseline emits $Y_P$ and a uniformly shifted cyclic string of $N$ consecutive ones and $n-N$ zeros, with $N=\lfloor n\eta_y\rfloor+\operatorname{Bernoulli}(a_y)$ given $y$. The second policy emits a verdict with the prescribed marginal. In coupling $i$ flip $Y_P$ exactly when bit $i$ is one. Its conditional flip rate given $y$ is $\eta_y$, so every coupling is bicausal with the required table. Their mixture mean at a history is $N/n$. This construction uses at most $2n$ histories per stratum and gives $\rho_T\ge\sigma^2-1/(4n^2)$ by~\eqref{eq:dispersion}. Letting $n$ grow proves the supremum assertion. \hfill$\square$

\paragraph{When is the supremum attained?}
Some finite experiment attains it if and only if every $\eta_y$ on a positive-probability stratum is rational. A common denominator gives sufficiency by the construction above. For necessity, take the finite maximizing mixture from~\eqref{eq:dispersion}. By the equality condition, within stratum $y$ its assignment matrix $A$ (rows for histories, columns for couplings) is binary and satisfies $A\lambda=\eta_y\mathbf 1$. With $p$ the conditional baseline probabilities of the rows, $p^\top A=\eta_y\mathbf 1^\top$. The consistent system $Ax=c\mathbf 1$, $\mathbf 1^\top x=1$ in unknowns $(x,c)$ has rational coefficients, so elimination gives a rational solution. Multiplication by $p^\top$ forces $c=\eta_y$. This argument allows arbitrary mixture weights.

\subsection{Computable bounds on the cost of unknown coupling}\label{app:regbounds}

Write $l_h,u_h$ for the lower and upper conditional probabilities from~\eqref{eq:plain}, $w_h=u_h-l_h$ and $\mu_h=\mu(h)$. Only positive-probability histories enter the calculation. For $t<T$ set $s_h=1$. At $T$, set $s_h=\Pr_\mu(Y_P=Y_P(h))$. Then
\begin{equation}
 \max_{h:\,\mu_h<s_h}
 \frac{\mu_h w_h^2}{4(1-\mu_h/s_h)}
 \ \le\ \rho_t\ \le\
 \min\left\{\frac14\sum_h\mu_h w_h^2,\,
       \frac{(v-C_t)(1-v)}{1-C_t}\right\}.
 \label{eq:regbounds}
\end{equation}
An empty maximum or a $0/0$ upper bound is zero. These inequalities apply to any nonempty compact class at the given outcome law.

\paragraph{Lower bound.}
For a fixed $h$, take couplings attaining the two endpoints. Their conditional probability functions have difference $d$ with $d(h)=w_h$. Their weighted difference sums to zero, even within the terminal baseline verdict stratum, because the joint outcome distribution is fixed. The other histories in the stratum thus contribute at least $\mu_h^2 w_h^2/(s_h-\mu_h)$ to $\|d\|_\mu^2$ by Cauchy--Schwarz. Include $\mu_h w_h^2$ from $h$ and use the equal mixture in~\eqref{eq:dispersion}. A singleton stratum has width zero.

\paragraph{Upper bounds.}
The first predictor uses the coordinatewise midpoints. For the second, put $l(h)=l_h$ and write $q=l+(1-l)g$ with $0\le g\le1$. Then $\E_\mu[(1-l)g]=v-C_t$ and $\E_\mu[1-l]=1-C_t$. Take $p=(v-C_t)/(1-C_t)$ if $C_t<1$ and predict $l+(1-l)p$. Uniformly over $\mathcal Q_t$,
\[
 \|q-l-(1-l)p\|_\mu^2\le \E_\mu[(1-l)(g-p)^2]
 \le (v-C_t)(1-p).
\]
If $C_t=1$, all targets equal one. A predictor need not itself be the conditional probability function of a feasible coupling.

\paragraph{Computation.}
Take the running maximum of the lower bounds through $t$ and the minimum of the upper bounds from $t$ onward, using Theorem~\ref{th:core}. At the first binary decision the two coordinates have a fixed weighted sum, so the two endpoints already attain opposite extrema in both coordinates. Here the first lower and midpoint upper bounds agree. We compute all endpoints by rational interpolation and round the bounds outward for reporting. Each policy pair has its own predictor. Equivalently the pair index is observed and the admissible class factors across pairs, so taking a uniform average commutes with minimization and maximization.

For the SERA example in Section~\ref{sec:finite}, fixing the shared-uniform outcome law yields bounds $[0.02224,0.08760]$ on $\rho_6$. The largest lower bound comes from the five-step history \texttt{00111}, which has probability $0.39282$ and conditional endpoints $0.11955$ and $0.49044$ to five decimals. The information in a prefix can give a stronger computational bound than a single leaf because the prefix aggregates many leaves. The target $\rho_t$ itself remains nondecreasing.

\paragraph{Variation across models.}
Write $L_i(v),U_i(v)$ for the lower and upper bounds on terminal regret for policy pair $i$. For each of the 34 issues the mean of $L_i(v_s)-U_i(\delta)$ over its 18 pairs is positive. The smallest such mean is $3.96\times10^{-6}$ to three significant digits. In 51 pairs $L_i(v_s)-U_i(\delta)>0.001$, whereas in 54 pairs $L_i(v_s)>0.001$. The two counts address different questions.

The separation of the two regret intervals in Section~\ref{sec:finite} also holds within each of the six models. Each row pools probability masses before computing the non-overlap percentage $100\sum M_6/\sum v$. We average regret bounds over the indicated policy pairs, then round outward. The columns headed $v_s$ hold the outcome law induced by shared uniforms fixed while varying the bicausal coupling.

\begin{center}
\small
\begin{tabular*}{\linewidth}{@{\extracolsep{\fill}}lrrrrr@{}}
\toprule
 & & \multicolumn{2}{c}{Non-overlap (\%)} & \multicolumn{2}{c}{$10^3$ times mean minimax regret}\\
\cmidrule(lr){3-4}\cmidrule(lr){5-6}
Model & Pairs & $\delta$ & $v_s$ & $\delta$ & $v_s$\\
\midrule
Qwen2.5-Coder & 136 & 0.27 & 4.83 & $[0.0031, 0.0042]$ & $[0.3379, 1.1685]$ \\
Granite & 136 & 0.59 & 1.75 & $[0.0151, 0.0154]$ & $[0.0810, 0.1784]$ \\
Qwen3-Coder & 136 & $<0.005$ & 0.22 & $[0.0000, 0.0001]$ & $[0.0430, 0.0475]$ \\
SERA & 68 & 0.95 & 13.96 & $[0.1007, 0.1778]$ & $[1.6996, 6.7287]$ \\
Devstral & 68 & 0.69 & 16.98 & $[0.0046, 0.0078]$ & $[0.6369, 2.7859]$ \\
Qwen3.6 & 68 & 3.01 & 10.95 & $[0.0470, 0.0638]$ & $[0.1855, 0.4455]$ \\
\midrule
All models & 612 & 0.51 & 5.59 & $[0.0210, 0.0321]$ & $[0.3829, 1.4165]$ \\
\bottomrule
\end{tabular*}
\end{center}

At $v_s$, Devstral has greater non-overlap than SERA. The bounds do not resolve the ordering of their mean regrets. The two summaries weight trajectories differently. In particular, the same increment in a conditional probability contributes quadratically to squared error and linearly to the amount of probability shifted. The comparison is descriptive because the inference engines available for each model differ. Omitting one issue at a time gives pooled non-overlap from $5.03\%$ to $5.76\%$ at $v_s$. Excluding SERA gives $3.69\%$.

\section{One replay across forecast times}\label{app:common}
The leaf masses in~\eqref{eq:massflow} determine all past predictions, with $s_u=x_uj_u$ and $y_u=x_ud_u$ at reached nodes. Put $\Phi(x,s,y)=s-(s^2+y^2)/(2x)$ for $x>0$. This function is continuous on $|y|\le s\le x$ when extended by zero since $0\le\Phi\le x$. Mixing two flows averages the coordinates $(j,d)$ at a reached node in proportion to their reach probabilities. Concavity of $B$ proves concavity of $\Phi$. Write $W_\Sigma=\sum_t w_t$.

\paragraph{Proof of Theorem~\ref{th:common}.}
A minimizing flow has $j_u=V_u$ whenever $x_u>0$, since otherwise replacing its continuation lowers disagreement by $x_u(j_u-V_u)$. Any choice from the minimizing faces attains these values. Hence each risk is linear in $x$ with coefficients $B(V_u,d_u)$. Apply~\eqref{eq:lex} on successive minimizing faces. The numerator in~\eqref{eq:plain} remains linear. \hfill$\square$

\paragraph{What hidden randomization costs.}
Mix full flows $x^k$ with probabilities $\alpha_k$ and hide the selected index from the auditor. At a reached $u$ its posterior weights are $\beta_{k|u}=\alpha_k x^k_u/x_u$. The signed gap $d_u$ is common to all components reaching $u$. By expansion,
\[
 \Phi(x_u,s_u,y_u)-\sum_k\alpha_k\Phi(x_u^k,s_u^k,y_u^k)
 =\tfrac12 x_u\operatorname{Var}_{\beta_{\cdot|u}}(j_u^k).
\]
Simply averaging the component risks gives the auditor credit for knowing a hidden policy label. This matters precisely when the conditional flip probabilities differ. Waiting reveals more of the actual paths. Its benefit can involve both signed and unsigned variances (Appendix~\ref{app:frontier}).

\paragraph{Proof of Theorem~\ref{th:hidden}.}
Decompose any feasible flow into vertices of the original flow polytope. Revealing the vertex can only decrease the weighted risk by concavity. Hence the lower convex envelope of the vertex costs equals $D_w$. Minimizing the revealed risk over mixture weights has just two equality constraints, total mass one and mean disagreement $v$. An extreme optimum therefore needs at most two vertices. Their unrevealed mixture is feasible for $G_w(v)$. Substitution in the preceding identity gives~\eqref{eq:gap}, with no contribution at nodes reached by only one component.

If $G_w(v)=D_w(v)$, take a minimizing flow and any vertex decomposition of it. Revealing the vertex has zero benefit. Every component reaching a given positively weighted node must therefore have the same $j_u$ there. Optimizing the mixture weights on this support again gives a supporting pair, and the agreement property is inherited by this pair. Conversely, a zero correction forces equality in~\eqref{eq:gap}. \hfill$\square$

\paragraph{An exact recursion before any relaxation.}
At a node $u$ form the set $\mathcal C_u$ of conditional tuples $(j,r)$, where $j$ is remaining flip probability and $r$ the vector of Bayes risks at the current and all later dates. At a leaf the only tuple is $(|z_l|,(0))$. Else take any $\gamma\in\Gamma(p,q)$ and a tuple $(j_{ij},r_{ij})$ in each child set. Collect exactly the tuples
\[
 j=\sum_{ij}\gamma_{ij}j_{ij},\qquad
 r=\left(B(j,d_u),\,\sum_{ij}\gamma_{ij}r_{ij}\right).
\]
Here the second component concatenates a scalar with a vector. Disintegration produces these choices from any policy. Pasting gives the converse, since full child histories remain distinguishable. Minimize $w^\top r$ over the root set subject to $j\le c$. This recursion characterizes the answer, but the sets need not be convex or small.

\subsection{Computing the lower hull and the correction}\label{app:prices}
For each $u$ keep the lower convex boundary of achievable pairs $(j,r)$, where $r$ sums the risks from that node on with the original time weights. A terminal pair is $(|z_l|,0)$. For each local transport vertex form the weighted Minkowski sum of the child boundaries. Take the lower hull of the union and then lift each retained point to
\[
 (j,\ r+w_{|u|}B(j,d_u)).
\]
Take the lower hull again. Each surviving vertex retains a pointer to a local choice and child witnesses. Induction verifies the construction. Before adding the local score, the convex hull follows from linear aggregation as in Appendix~\ref{app:anchor}. A discarded point on or above a chord stays on or above the lifted chord by concavity of $B$. Thus discarding such points cannot hide a lower vertex. With a cap one may also prune larger rates dominated by smaller ones since $B$ increases with $j$. With a fixed table either sign of the supporting price is possible and dominated larger rates can be necessary. For binary decisions only two local vertices enter, although the number of supporting points need not be small.

At the root the resulting boundary is $D_w$. The hidden two-vertex score is an upper bound, as is the actual shared replay when feasible. For a cap, minimize the public bound over $v\le c$. At an exposed point this gives the exact optimum. Inside a decreasing segment the minimum is at $c$, with a feasible upper bound from the hidden mixture or the lower-rate endpoint. A public mixture draws its index before any actions and conditions forecasts on it. In both protocols the random label is drawn independently of the agents' private entropy. The flows themselves may couple the two agents' symbols differently.

\paragraph{Numerical certificate.}
For endpoint reach probabilities $m,n>0$, a term in~\eqref{eq:gap} is proportional to
$\theta(1-\theta)mn/((1-\theta)m+\theta n)$. This never exceeds $mn/(m+n)$, twice its midpoint value, since $(1-\theta)^2m+\theta^2n\ge0$. Twice the largest midpoint correction per cell therefore bounds the error for \emph{any} cap in that cell. The 612 cap calculations give 371 nonconstant hull segments in 233 cells and a mean such upper bound below $1.081\times10^{-9}$. The full fixed-rate hulls contain 19,930 vertices. Integer arithmetic precedes interpolation. Individual positive variance contributions are rounded upward at $2^{-160}$ resolution. We round the reported risk brackets outward.

For SERA on SymPy \#24443 the table rate is $0.34184266$. The two fixed-rate hull vertices have rates $0.34159951$ and $0.34302374$. Mixing places $0.17072$ weight on the latter. The public lower bound is $0.23187256$, with a correction of at most $0.00002461$ before rounding. The last two forecast times contribute more than 98\% of it. Computing the correction only at the root would miss almost all of the uncertainty.

\Needspace{5\baselineskip}
\subsection{Exact geometry between adjacent flows}
We give a complementary finite description of the optimum behind the bracket. The support of a local transportation vertex is a forest after dropping zero margins \citep[Lemma~2.9]{transportpoly}. The dimension count below is related to bounds on randomized decisions for constrained occupation measures \citep{cmdp}. We work with the original paired-history masses, which also determine the curvature of the forecast objective.

\begin{theorem}[Quadratic edge formula]\label{th:edge}
At any feasible rate there exists an optimum at an original flow vertex or at the intersection of an edge with the rate constraint. In the interior of a nonconstant edge exactly one reached node $u$ has a single independent cycle in its local support. Let the endpoints have rates $v_L<v_H$, risks $R_L,R_H$, and $\theta=(v-v_L)/(v_H-v_L)$. The risk on the edge is
\[
 (1-\theta)R_L+\theta R_H+
 \frac{(v-v_L)(v_H-v)}{2}\sum_{a\preceq u}\frac{w_{|a|}}{x_a}.
\]
The sum includes $u$. Thus $G_w$ is a lower envelope of finitely many quadratic arcs and vertex values. Adjacent vertices of the public lower hull need not be adjacent vertices of the flow polytope.
\end{theorem}

\paragraph{Proof.}
A concave function has a minimum at a vertex of the slice. Any such vertex lies in a minimal face of dimension at most one of the original polytope, since cutting a higher dimensional face by one equality leaves a two-sided direction.
At each reached $u$, form a bipartite graph of positive rows and columns with one edge per positive entry of $\gamma_u$. The vector space of changes on this support with zero row and column sums has dimension
$e_u-n_u+k_u$ for $e_u$ edges, $n_u$ vertices and $k_u$ connected components. To verify it choose a spanning forest. Each edge outside that forest closes one even cycle. Alternating $+1,-1$ along that cycle gives a direction independent of the others by its extra edge. Subtract such directions to leave only forest edges. Successively deleting leaves forces every residual entry to zero.

A local direction $A$ lifts to a global flow direction. Change child masses by $x_u A_{ij}$ and scale all masses below each positive child by the same relative change, preserving its conditional continuation. The flow equations hold in both directions for a sufficiently small step. Lifts from distinct nodes are independent. In any nontrivial linear combination inspect the children of a shallowest node with a nonzero coefficient vector. Deeper changes leave their parents' masses fixed and other branches have disjoint support. With two independent directions a nonzero combination also preserves the single linear functional $s_o$. There is no such direction at a slice vertex. Thus at most one cycle is possible. If all supports are forests, the root matrix and then all reached child matrices are unique on their supports. The full flow is therefore an original vertex. On an edge with changing rate an interior point is itself a vertex of its rate slice, proving there is exactly one cycle.

The lifted direction at that unique node $u$ spans the edge. All strict descendants have constant conditional laws wherever reached, so their contributions are linear in their reach probabilities. Elsewhere only ancestors $a\preceq u$ are affected, including $u$ itself. There $x_a$ and $y_a$ are constant while the difference in $s_a$ between endpoints equals $v_H-v_L$, since all changes occur inside the subtree. Expanding $\Phi$ on the segment gives the stated curvature. The finite description is not a polynomial-time enumeration guarantee. \hfill$\square$

\paragraph{Why a single price need not suffice.}
Use the last example of Appendix~\ref{app:frontier}, with $w_0=2a^2,w_1=1$ and all other weights zero. Let $x$ be the probability of opposite first branches and $b=3/8-a^2/2$. The disagreement is $1/2+a^2x$. The two risks are $b+a^2x/2-a^4x^2/2$ and $b-a^4x$, so the common objective decreases with $x$. For $1/2\le c\le1/2+a^2$,
\[
 F_w(c)=(1+2a^2)b-a^2(c-1/2)^2.
\]
The function is strictly concave on this interval. A supremum of affine price bounds is convex and cannot exceed the chord between the two endpoints. It therefore misses every interior value. For a single date, suffix replacement in Theorem~\ref{th:frontier} eliminates precisely this obstruction.

\subsection{Incompatibility in an example and on the measured trees}\label{app:jointstudy}
Take two fair binary steps per arm followed by a Bernoulli verdict. In prefix order $00,01,10,11$ the probabilities of passing are
\[
 p_P=(2,2,0,6)/16,\qquad p_S=(10,10,8,14)/16.
\]
Even the largest plain probability is smaller than the smallest marked one. Maximally matching the verdicts therefore gives $\delta=m=1/2$ for every prefix coupling. The initial risk is $1/4$. There are eight extreme pairings of the fair prefixes. Each matches the first bits equally or oppositely and independently chooses equal or opposite matching at each of the two reached second-step nodes. For these rules $j=d$, so each conditional risk is $d(1-d)$. Substitution gives just three distinct pairs of risks at dates one and two,
\[
 (1/4,1/4),\quad(1/4,23/128),\quad(63/256,27/128).
\]
Their convex hull misses the coordinatewise minimum. The best common average over dates $0,1,2$ is $29/128$, which exceeds the average of separate optima by $1/768$.

\begin{figure}[htbp]
\centering
\includegraphics[width=\linewidth]{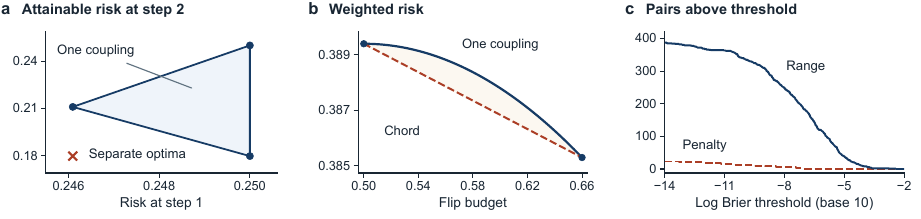}\caption{\textbf{Three ways to compare forecast times.} \textbf{a}, Attainable risk pairs for the fair-prefix example. The cross uses a different policy at each date. \textbf{b}, Common risk and the endpoint chord for the two-date budget example with $a=0.4$. \textbf{c}, Measured counts above each threshold. The common-policy penalty compares the best common and separate forecasts. The range compares the worst and best common policies at $\delta$.}
\label{fig:joint}
\end{figure}

\paragraph{Measured effect.}
For each of the 612 complete reviewer cells we set $w_t=1/6$ for $t=0,\dots,5$ and $w_6=0$. We minimize disagreement in that cell and solve~\eqref{eq:lex} once with each tie direction. The separate and common minima average $0.0395291901$ and $0.0395291920$. Their mean difference is $1.92\times10^{-9}$. Of 44 strictly positive differences in the stored dyadic laws, 19 exceed $10^{-12}$. The largest is $9.05\times10^{-7}$ on Django \#13821. Even choosing the worst common policy raises the mean from the best by only $1.27\times10^{-5}$, although the range reaches $0.00373$ on xarray \#6461. These values measure incompatibility of forecasts on a restricted action tree. They do not measure the frequency of changes under a production decoder.

\paragraph{Checks.}
The computation uses integer masses at common dyadic denominators, compares ties exactly and rounds only for reporting. It checks both extrema separately at all six dates against the single-date solver. The release also enumerates all fair-prefix permutations on small trees and checks the incompatible example with rational arithmetic. Strict inequalities at the scale of rounding are properties of stored probabilities.

\subsection{Partial observations and a budget allowance}\label{app:censor}
The previous recursion assumes complete trees. For a partial audit, reveal symbols until the first unexpanded edge of either arm and stop the joint flow there. Each arm's terminal status is $0,1$ or $?$ according to whether the grade is known. An exited arm has status $?$ by definition. The other arm may still have a known grade later. Its conditional distribution over the three statuses is determined by its own subtree. A visited but ungraded leaf also has status $?$.

\begin{proposition}[A common audit with missing grades]\label{prop:commonmiss}
Let $r_P,r_S$ be the marginal probabilities of unknown status and $\epsilon=r_P+r_S$. There is a lower bound $\underline F_w(c)$ computed from the censored tree alone such that for every compatible completion and every $c\ge\delta$ of that completion,
\[
 F_w(\min\{1,c+\epsilon\})-W_\Sigma\epsilon
 \ \le\ \underline F_w(c)\ \le\ F_w(c).
\]
The enlarged cap is needed by the lifting argument. At $c=1$ the comparison is at the original cap.
\end{proposition}

\paragraph{Construction and proof.}
At every reached, still observed pair $u$, propagate the nine conditional status masses from the stopping positions. Their values times $x_u$ are linear in censored flows. To see this, at an exit propagate the other arm's conditional status distribution as above. If its simultaneous token has been grouped, retain its observed identity or group only unobserved children, all with status $?$ on that arm. Thus no knowledge of the hidden conditional success rate is needed. The row and column constraints imply the stated distribution even if the continuation of the two arms is dependent.

Require only that the initial probability of a \emph{known} mismatch be at most $c$. At each $u$, assign a compatible pair of binary labels to each status class, minimize $B(j,d)$ over these assignments, and charge zero following exit. Each class can be filled differently at different dates and nodes. Minimize the resulting weighted sum over a \emph{single} censored flow to define $\underline F_w(c)$. Conditional on a class, a real continuation may mix label pairs. Its coordinate pair belongs to the convex hull of deterministic fills, so concavity of $B$ bounds its risk below by the minimum. Projection of any feasible full flow proves the right inequality. The optimizing fills need not describe a consistent completion.

Conversely lift a minimizing flow by sampling omitted tokens within their classes using the prescribed conditional weights and drawing independently after exit. Any such lift changes the root mismatch from its known component by at most $\epsilon$. At a still observed $u$ let $r(u)$ be the conditional expected number of unknown arms. Changing one unknown grade moves either $Z$ or $|Z|$ by at most one. Hence both $(j,d)$ coordinates move by at most $r(u)$ between any two fills, including the actual lift. On $|d|\le j\le1$ the gradient of $B$ has $\ell_1$ norm $1-j+|d|\le1$. The risk difference is therefore at most $r(u)$. At an earlier exit, the discarded risk is at most one and at least one status is unknown. At each date the two disjoint charges together average at most $\epsilon$ by conditioning. Weight and sum over dates to obtain the left inequality. \hfill$\square$

For a fixed fill its contribution is the concave function $\Phi$ of linear masses. A pointwise minimum of concave functions is concave, so the vertex argument still applies to this relaxation. The optimized suffix upper bound $U$ in~\eqref{eq:width} bounds $V$, not the $j$ of an arbitrary continuation. Substituting it in the common problem would discard valid flows. For one unrestricted date Theorem~\ref{th:sparse} instead takes advantage of suffix optimization and yields a direct local calculation.

\clearpage
\section{What a single cut reveals}
\label{app:cutresults}

\subsection{Where disagreement enters}

To see why the clock matters, suppose both agents initially have a $1/2$ chance of success. One reveals its verdict on the first draw and the other on the second. At $t=1$, $D_1=\pm1/2$ while $J_1=V_1=1/2$. Hence $m=0$ and $\delta=1/2$. If we bundle both draws into a single step, matching the two fair verdicts gives $\delta=0$. The histories of each agent have the same law in both experiments.

For a function $F$ of the next pair of histories, let $\mathcal T_t F$ minimize its conditional expectation over matrices with row and column sums $K_t^P$ and $K_t^S$. Nested transport \citep{pflug,causal,moulos} gives $V_T=|Z|$, $V_t=\mathcal T_t V_{t+1}$ and $V_0=\delta$. Thus two distinct costs separate a given replay rule from hindsight,
\[
 v_\pi-|m|=\underbrace{\delta-|m|}_{\text{bicausality gap}}
             +\underbrace{v_\pi-\delta}_{\text{coupling suboptimality}}.
\]
Both can be traced to individual steps. Writing $\E_t$ for conditional expectation given $\mathcal F_t$ under $\pi$,
\begin{align}
 v_\pi-|m|&=\sum_{t<T}\E_\pi[\E_t|D_{t+1}|-|D_t|],\label{eq:sign}\\
 v_\pi-\delta&=\sum_{t<T}\E_\pi[\E_t V_{t+1}-V_t].\label{eq:regret}
\end{align}
The terms are nonnegative by Jensen's inequality and optimality, respectively. Since $D$ is a martingale, the first increment equals twice the smaller of the conditional expected positive and negative parts of $D_{t+1}$. Minimizing~\eqref{eq:sign} over pairings leaves $e$. A large token shift can contribute nothing if the continuation advantage keeps the same sign.

\subsection{Knowing a flip is likely versus knowing its sign}

The Bayes forecasts for the loss in Section~\ref{sec:law} are $(J_t\pm D_t)/2$. Summing their conditional variances gives
\[
 B(J_t,D_t)=J_t-\tfrac12(J_t^2+D_t^2).
\]
When $J_t>0$, the chance of a marked-only pass \emph{given a flip} is $(1+D_t/J_t)/2$. This conditional question isolates direction. It excludes the agreements that count toward~\eqref{eq:target}.

\begin{theorem}[Same verdict table, different information]\label{th:ambiguity}
Suppose two online pairings attain $\delta$. At the same step $t$, conditional on a flip and the paired histories, the sign is a fair coin under one pairing and deterministic under the other. Then $\delta\le\sqrt{2}-1$. Equality is possible even with $J_t=\delta$ at every reached history under both pairings.
\end{theorem}

\emph{Proof.}
Write $X=p_P(H_t^P)$ and $Y=p_S(H_t^S)$. Under the first pairing, $D_t=0$ almost surely. Hence $X,Y$ have the same marginal distribution with variance $\sigma^2$ under either pairing. Following the first pairing up to $t$ and drawing independent suffixes gives $\delta\le 2\E[X(1-X)]\le 1/2-2\sigma^2$. Under the second, $|D_t|=J_t$, so $\delta=\E|X-Y|\le2\sigma$ by the triangle inequality about the common mean. Combining yields $\delta^2+2\delta\le1$.

For equality put $k=\sqrt2-1$. Each arm first draws a fair branch with pass probability $a=(1-k)/2$ or $b=(1+k)/2$. Plain reveals its Bernoulli verdict at step two on the low branch and step three on the high branch. Marked uses the reverse schedule. Emit a fixed symbol when waiting.

Pair like branches. The verdicts arrive at different steps, so~\eqref{eq:law} forces conditional independence and a flip rate $2ab=k$ with a fair sign. Pair opposite branches. The verdicts now arrive together. Thresholding the same uniform attains the marginal gap $b-a=k$ with a known sign on flips. Every branch pair costs at least $k$, proving optimality. \hfill$\square$

Both plans have identical final joint tables, since the fixed marginals and $\delta$ determine all four entries. They even have the same chance of a flip after step one. The gain in Brier sum, $k^2/2$, comes entirely from knowing its direction.

\subsection{The tradeoff between disagreement and prediction}

\begin{theorem}[Prediction under a disagreement budget]\label{th:frontier}
Let $\mathcal T_{0:t}$ minimize expected cost over online prefixes through step $t$. Then
\begin{equation}
 \mathcal R_t(c)=\max_{\lambda\ge0}
 \{\mathcal T_{0:t}[B(V_t,D_t)+\lambda V_t]-\lambda c\}.
 \label{eq:frontier}
\end{equation}
For $u=V_t-|D_t|$ the additional conditional risk above the hindsight benchmark satisfies
\begin{equation}
 B(V_t,D_t)-|D_t|(1-|D_t|)
 \ge \sqrt{2}\,u^{3/2}-u^2/2.
\end{equation}
Equality is possible at every $u\in[0,1/2]$.
\end{theorem}

Since $B$ increases with $J_t$ for fixed $D_t$, replacing suffixes by optimal transports weakly improves both objectives. Dualizing the budget on prefix flows gives~\eqref{eq:frontier}. Independent suffixes imply $u\le(1-|D_t|)^2/2$, giving the risk bound. Appendix~\ref{app:frontier} proves sharpness and gives examples separating occurrence, direction and the price of insisting on minimum disagreement.

\section{When does the direction of a flip become predictable?}
\label{app:frontier}

\paragraph{What the auditor observes.}
Use the paired history in Section~\ref{sec:law}. The auditor knows $\pi$ and sees both policies' observed prefixes. The pair of probabilities $((J_t+D_t)/2,(J_t-D_t)/2)$ predicts the two directions without conditioning on a flip. Each is a conditional expectation. Consequently the expected Brier reduction from waiting a step under the same $\pi$ is
\[
 \tfrac12\E_\pi[(J_{t+1}-J_t)^2+(D_{t+1}-D_t)^2].
\]
This follows by orthogonality of martingale increments. The first term measures information about occurrence, the second information about the signed outcome.

\paragraph{The complementary case of one-sided changes.}
Theorem~\ref{th:ambiguity} fixes flip probability and changes information about sign. The reverse is possible. If $\delta=|m|$, every minimum-disagreement policy permits at most one direction. Its Brier risk at any cut is bounded above by the initial $\delta(1-\delta)$ and below by zero. Both extremes can hold at the same cut and with the same terminal table. Let the two plain branches have success rates $0,1/2$ and the marked branches $1/2,1$. Both first-step laws are uniform. At step two, use a shared uniform for the two verdicts. Pairing the low branches together and the high branches together makes the marked-only probability $1/2$ at either history. Pairing opposite branches makes it zero or one. Both rules give $\delta=m=1/2$. The risk difference $1/4$ comes entirely from uncertainty over whether a flip occurs.

\paragraph{Sharpness and the final table.}
In Theorem~\ref{th:ambiguity} take the verdict to be the logical OR of the second and third bits, with zero emitted when waiting or after revelation. This realizes the same endpoint map on both arms. The rate $k=\sqrt{2}-1$ solves $2ab=(1-k^2)/2=k$. Under either plan each off-diagonal entry in the joint verdict table is $k/2$ and each diagonal entry is $(1-k)/2$. The conditional Brier sum after the first decision is $k-k^2/2$ under like-branch matching and $k-k^2$ under opposite matching. No auditor is told at prediction time whether a flip will occur.

\paragraph{The forecast frontier.}
Let $\mathcal R_t(c)$ be the least expected Bayes risk over
online couplings with $\mathbb E_\pi|Z|\le c$, for
$c\ge\delta$. Write $\Pi_t$ for the online prefix laws to
time $t$ and $\mathcal T_{0:t} f$ for the minimum expected
terminal cost $f$ over these laws. Then
\[
\begin{aligned}
 \mathcal R_t(c)
 &=\min_{\rho\in\Pi_t:\,\mathbb E_\rho V_t\le c}
       \mathbb E_\rho B(V_t,D_t)\\
 &=\max_{\lambda\ge0}
   \big\{\mathcal T_{0:t}[B(V_t,D_t)+\lambda V_t]
                      -\lambda c\big\}.
\end{aligned}
\]
It is convex, piecewise linear and nonincreasing in $c$,
and nonincreasing as the deadline moves later.

\paragraph{Proof.}
For fixed $d$, $B(j,d)$ is nondecreasing on $[0,1]$.
Replacing every continuation after the deadline by a
minimum-disagreement coupling can only lower both cost
and risk. Every prefix law admits this replacement, proving
the first equality. In joint history masses, the child row
and column sums equal the parent mass times the respective
next-token laws. These linear constraints define a finite
polytope. Dualizing the one budget constraint gives the
second equality by linear programming duality. For fixed
$\lambda$ the inner problem uses ordinary online transport
with a new terminal cost at $t$. The dual has finitely many
linear pieces. The waiting identity for each fixed pairing
proves the deadline claim.

\paragraph{A sharp cost of unresolved direction.}
Write $u=V_t-|D_t|$. This is the least remaining increase
in expected absolute advantage. Indeed $D_T=Z$, so
telescoping the conditional increments of $|D_s|$ from $t$
to $T$ and minimizing over suffixes gives $u$.
The extra risk above the pointwise hindsight benchmark obeys
\[
 B(V_t,D_t)-|D_t|(1-|D_t|)
 \ \ge\ \sqrt{2}\,u^{3/2}-\tfrac12u^2 .
\]
For each $u\in[0,1/2]$ the bound is attained.

\paragraph{Proof.}
Let $p,q$ be the two conditional success rates and
$d=|q-p|$. Independent suffixes are feasible, so
\[
 V_t\le p+q-2pq
 =\tfrac12[1+d^2-(p+q-1)^2].
\]
Thus $u\le(1-d)^2/2$. The left side of the risk bound is
$u(1-d)-u^2/2$, giving the claim. For equality take
$d=1-\sqrt{2u}$, $p=(1-d)/2$, $q=(1+d)/2$.
Reveal the plain Bernoulli outcome in the next step and
the marked outcome one step later, with all other symbols
deterministic. The second draw must keep its law given
the first, forcing independence and equality throughout.

Let $A_t=\max_{\rho\in\Pi_t}\mathbb E_\rho|D_t|$,
also computable by backward transport. Every prefix law
has $\mathbb E_\rho V_t\ge\delta$, hence
$\mathbb E_\rho u\ge(\delta-A_t)_+$. The sharp bound is
convex and increasing in $u$ on $[0,1/2]$. By Jensen's
inequality, evaluating it at $(\delta-A_t)_+$ bounds
the expected extra risk from below. For the absolute risk,
$B(V_t,D_t)=u-u^2/2+|D_t|(1-V_t)\ge3u/4$ yields
\[
 \mathcal R_t(c)\ \ge\ \tfrac34(\delta-A_t)_+ .
\]
Two fair outcomes revealed at different steps after $t$
give $\delta=1/2$, $A_t=0$ and risk $3/8$, so the
coefficient is sharp. A large initial excess over the
marginal gap alone cannot imply a late warning is hard.
The direction may already be visible.

\paragraph{A conflict at one deadline that disappears at the next.}
Let each arm draw a fair branch at step one. The conditional
pass rates on the two branches are
\[
 P:\ (1/2-a,\,1/2),\qquad
 S:\ (1/2,\,1/2+a),\qquad 0<a<1/2 .
\]
Reveal $P$ at step two and $S$ at step three as above.
The marginal gap is $a$. Every coupling of the first
branches is a mixture of matching equal and opposite
branch indices. With equal indices, $(V_1,D_1)=(1/2,a)$
on both pairs. With opposite indices the pairs are
$(1/2+2a^2,2a)$ and $(1/2,0)$, equally likely.
Hence $\delta=1/2$. Putting weight $x$ on opposite indices
adds $xa^2$ to disagreement and saves $xa^4$ in risk.
For $c\ge1/2$ this yields
\[
\begin{aligned}
 \mathcal R_0(c)&=3/8-a^2/2,\\
 \mathcal R_1(c)&=\mathcal R_0(c)-a^2\min\{c-1/2,a^2\},\\
 \mathcal R_2(c)&=1/4-a^2/2 .
\end{aligned}
\]
The last line averages $q(1-q)$ after the plain verdict
is known. At $a=0.4$, minimum disagreement gives no
forecast gain at step one. Reducing the score from
$0.295$ to $0.2694$ requires disagreement to rise from
$0.50$ to $0.66$. At step two every pairing achieves
$0.17$. Changing the coupling changes the events being
predicted. The frontier compares possible attribution laws,
whereas waiting improves the forecast under a fixed law.

\section{Computing how much time reveals}\label{app:sparse}

\paragraph{Prefix and suffix optimization.}
We observe paired histories, excluding private random draws and any hidden state of the coupling. For a prefix pair at the forecast cut, compute $V$ by the ordinary backward recursion on binary verdicts. A globally optimal coupling must attain $V$ at every reached cut pair. Otherwise substitution strictly improves it. The smallest and largest expected Brier risks at fixed $\delta$ follow by minimizing overall disagreement first and breaking ties toward the smallest and largest expected $B(V,D)$ respectively. The tie-breaking applies to prefix decisions only. All intermediate risks are attained by mixing prefix flows while leaving a common optimal suffix at each cut pair. This proves an interval assertion without assuming that the risk functional of an arbitrary mixture is linear.

For binary actions with probabilities $x,y$ of the second option, the joint second-option mass ranges from $(x+y-1)_+$ to $\min(x,y)$. At each endpoint take the weighted Minkowski sum of the child polygons in the coordinates (expected disagreement, expected risk). Keep the lower convex boundary of their union, discarding points dominated in both coordinates. This gives every supported optimum in~\eqref{eq:frontier} by induction. Indeed, at each scalar penalty a linear objective has an optimizer at an endpoint after fixing optimal children. Convex combinations of prefix flows are feasible. For the two complete panels we use integer arithmetic after expressing stored binary64 decision probabilities as dyadic rationals. The probability conversion does not recover the logits of any different model execution. Tiny nonzero differences can reflect finite precision in the measured law.

\paragraph{A direct test on a partial tree.}
Let $s_a,f_a$ be conditional masses of observed passes and failures at an observed history of arm $a$. Thus $p_a\in[s_a,1-f_a]$. Unresolved mass includes unvisited paths and visited ungraded paths. The projection of~\eqref{eq:box} onto the signed coordinate after intersecting with these marginal intervals is
\[
 I=\left[\max(s_S+f_P-1,2g-U),\ \min(1-f_S-s_P,U-2\ell)\right].
\]
For each $d\in I$ the smallest allowed cost is $v(d)=\max\{L,d+2\ell,2g-d\}$. Evaluate $B(v(d),d)$ at the endpoints of $I$ and at the points $L-2\ell,2g-L,g-\ell$ that belong to $I$. These are sufficient because $B$ is nondecreasing in $v$ and concave on each linear piece. In particular no nonlinear optimization oracle is needed.

\paragraph{Proof of Theorem~\ref{th:sparse}.}
Any full coupling projects to the observed process until the first exit. Conversely a stopped coupling lifts by drawing each omitted symbol within its group using the original conditional probabilities, then continuing independently. Thus every completion satisfies~\eqref{eq:box}. At a reached pair, $D$ is fixed by the completion, and $B(j,D)$ is nondecreasing in $j$ on $|D|\le j\le1$. A continuation attaining $V$ therefore minimizes the score. Optimizing prefix couplings and then pasting such continuations gives $\mathcal R_t(1)$. The polygon contains $(V,D)$, so its minimum gives a lower bound, also valid at exits where we charge zero.

For the converse estimate, lift a minimizing stopped prefix coupling. At each observed pair let $r$ be the sum of the two conditional missing masses. Applying the $L$-optimizer to the upper objective gives $U-L\le r$ by the union bound. Subtracting the two marginal pass intervals shows that the range of $D$ has width at most $r$ as well. On the convex domain $|d|\le j\le1$ we have $\|\nabla B\|_1=1-j+|d|\le1$. Thus the cost of using the completed $(V,D)$ is at most $r$ above the polygon minimum. For a pair exiting before $t$, the cost is at most one and at least one arm has a missing outcome. Integrating both charges by iterated expectation gives $r_P+r_S$. When an arm has stopped with a known grade, pad it while transporting the other arm to the cut.

Under consistent refinement each refined plan projects to a coarser one. At previously observed prefixes, the lower bounds $L,\ell,g$ cannot decrease and the upper bound $U$ cannot increase, since newly resolved events add to the known masses. The marginal intervals also shrink. Early exits with zero cost can be replaced only by nonnegative costs. Taking minima proves monotonicity. \hfill$\square$

\paragraph{Numerics.}
Conditional weights use $2^{48}$ integer units. Probability bounds are rounded toward the conservative side after products and transport on a $2^{96}$ grid. Lower endpoints use downward rounding, upper endpoints complement a downward-rounded agreement mass. We report the maximum of each raw lower bound and the bounds at all later measured deadlines. This preserves validity since any auditor could ignore later information. The error guarantee in Theorem~\ref{th:sparse} is for exact arithmetic. The published program tests the recurrence against independent rational enumeration on complete and censored trees, absorbing states and the delayed-revelation examples. As the law is refined the bound increases, but the tree itself can still require exponentially many paths.

\begin{table}[htbp]
\centering\small
\caption{Directional Brier lower bounds on the free generation panel. Entries are $10^3 b_t$ averaged over 192 cells, with the number of cells above $10^{-12}$ on the next row. The two budgets use the same initial 32 paths.}
\begin{tabular}{lrrrrrrrrr}
\toprule
Tokens &0&1&4&8&16&32&64&128&256\\
\midrule
32 paths &2.555&2.258&2.088&1.963&1.789&.819&.306&.008&.005\\
Positive cells &57&56&56&54&49&30&14&4&1\\
96 paths &3.781&3.477&3.237&3.097&2.857&1.484&.603&.096&.032\\
Positive cells &66&65&64&64&62&55&39&18&6\\
\bottomrule
\end{tabular}
\end{table}

\section{How a local intervention propagates}\label{app:tangent}

A local statement clarifies why the first changed token need not determine the final cost. On a fixed finite tree of decision laws $\mu_h$ with reach probabilities $\rho(h)$, let each distribution change to $\mu_h+x\dot\mu_h+o(x)$ on the same positive support. Keep terminal grades fixed. Denote baseline child subtrees by $A_{hi}$ and their pairwise minimum verdict costs by $c_h(i,j)=\delta(A_{hi},A_{hj})$. For equal finite measures write $W_c$ for minimum transport cost without normalization.

\begin{theorem}[Directional sensitivity of online disagreement]
For the baseline policy $P$ and perturbed policy $P^x$,
\[
 \lim_{x\downarrow0}\delta(P,P^x)/x
 =\sum_h \rho(h)\,W_{c_h}(\dot\mu_h^-,\dot\mu_h^+),
 \qquad \dot\mu_h^\pm=[\pm\dot\mu_h]_+ .
\]
\end{theorem}

\emph{Proof.} The terminal pseudometric lifts to a pseudometric on trees. To see the triangle inequality, glue two conditional transports through their common middle margin and iterate on the child trees. For a pseudometric $c$, $W_c(p,q)=W_c((q-p)^-,(q-p)^+)$. One direction follows by matching common mass at zero cost. For the other, remove cycles from the transport flow and shortcut each remaining supply-to-demand path using the triangle inequality. It follows by homogeneity and the total variation bound on a finite cost that $W_c(\mu,\mu+x\dot\mu+o(x))=xW_c(\dot\mu^-,\dot\mu^+)+o(x)$.

At a node write $p=\mu_h$, $p^x=\mu_h+x\dot\mu_h+o(x)$ and put $e_j=\delta(A_j,A_j^x)$, $C_{ij}=\delta(A_i,A_j^x)$. By induction the $e_j$ are $O(x)$, starting at zero on leaves. Subtract $e_j$ from each cost in column $j$. For positive $c_{ij}$, the residual lies in $[c_{ij}-2e_j,c_{ij}]$. For $c_{ij}=0$ it vanishes exactly. There are finitely many positive distances, hence the residual matrix lies between $(1-O(x))c$ and $c$ entrywise, including when all distances vanish. Restoring the columns adds the same $\sum_j p^x_j e_j$ to all feasible plans. The residual transport is $W_c(p,p^x)+O(x^2)$ by the preceding bound. Divide by $x$ and unroll the recursion to obtain the claim. \hfill$\square$

For a binary choice the summand simplifies to $\rho(h)|\dot\mu_h(1)|c_h(0,1)$. The magnitude of a logit shift alone cannot rank sites by downstream consequence. This derivative concerns policy interpolation with fixed support. A top-$k$ cutoff tie can invalidate it, and a discrete read is not an infinitesimal change of text.
\newcommand{\onceRows}{
1. Inspect & -0.05 & 1.23 & 1.52 & 1.52 & 0.00 & 0 \\
2. Checkout & -0.69 & 4.56 & 4.67 & 4.67 & 0.24 & 0 \\
3. Submit or continue & -0.01 & 0.23 & 0.27 & 0.27 & 0.00 & 0 \\
4. Source or diff & -0.32 & 0.63 & 0.65 & 0.65 & 0.00 & 0 \\
5. Keep or switch & -0.67 & 2.52 & 2.93 & 2.90 & 5.56 & 5 \\
6. Submit or undo & -0.02 & 0.48 & 0.55 & 0.55 & 0.22 & 0 \\
Maximize locked cost & -1.32 & 7.37 & 7.92 & 7.90 & 5.56 & 4 \\
Maximize gain & 3.66 & 3.66 & 3.73 & 3.73 & 0.00 & 0 \\
Maximize loss & -5.05 & 5.05 & 5.11 & 5.11 & 0.00 & 0 \\
}

\section{One intervention per rollout}
\label{app:once}

Choose a prefix-free set $\mathcal I$ of decision histories.
At history $h$, write $\mu_h,\nu_h$ for the plain and marked
action distributions. Policy $R$ uses $\nu_h$ on $\mathcal I$
and $\mu_h$ elsewhere. Let $\delta_{\rm lock}$ minimize
disagreement between $P$ and $R$ with identical actions
required up to, but excluding, the selected decision.
The ordinary online constraint permits earlier differences.
\begin{samepage}
\begin{proposition}[Value of sharing the past]
For binary actions put $C_{ij}^h=\delta(P_{hi},R_{hj})$ and let $\mathcal A$ be
the strict ancestors of $\mathcal I$. Then
\begin{align*}
 \delta_{\rm lock}&=\sum_{h\in\mathcal I}\rho(h)|\nu_h(1)-\mu_h(1)|c_h(0,1),\\
 \delta_{\rm lock}-\delta(P,R)
   &=\sum_{h\in\mathcal A}\rho(h)\min\{\mu_h(0),\mu_h(1)\}
       [C^h_{00}+C^h_{11}-C^h_{01}-C^h_{10}]_+ .
\end{align*}
\end{proposition}
\end{samepage}

\paragraph{Proof.}
At each selected history all later policies revert to baseline, giving
the first equality by conditioning. At an ancestor, the two marginals
agree. Starting at the diagonal plan, move the same mass $z$ to each
off-diagonal entry. The cost reduction is linear in $z$, with slope
given by the expression inside the brackets. The maximum feasible $z$
is the smaller marginal. Subtract this optimized cost from the cost
of keeping both actions identical and then continuing with the locked
policy. Iteration weights each local improvement by its baseline reach,
giving the second equality. \hfill$\square$

With a single site the correction vanishes by the triangle inequality.
With two sites it can be one. Let both first actions be fair bits.
The baseline copies this bit and the intervention flips it at the second
turn, which determines the verdict. Identical first actions force
disagreement. Opposite first actions guarantee agreement. Both pairings
are online. A study that literally resumes twice from one saved
prefix has fixed that part of the coupling.

\paragraph{Choosing a time.}
To maximize the locked cost, set $F_h=0$ at leaves and work backwards,
\[
 F_h=\max\{ |\nu_h(1)-\mu_h(1)|c_h(0,1),\ \textstyle\sum_i \mu_h(i)F_{hi}\}.
\]
The two options are to switch now or wait. For the largest
pass-rate gain, replace the first term by
$(\nu_h(1)-\mu_h(1))(p_P(h1)-p_P(h0))$.
Negating that term gives the largest loss. Each recursion permits
abstention. We evaluate each selected rule again under unrestricted
online pairing. The locked optimum need not optimize this second target.

\begin{center}\small
\begin{tabular*}{.98\linewidth}{@{\extracolsep{\fill}}lrrrrrr@{}}
\toprule
When to switch & $m_R$ & $|m_R|$ & Locked & Online & Max gap & Gap $\ge1$\\
\midrule
\onceRows
\bottomrule
\end{tabular*}
\end{center}
\noindent\textbf{One switch on the 612 reviewer comparisons.}
Here $m_R$ is the pass rate under $R$ minus that under $P$.
The first six rows specify a fixed turn. The last three optimize separately
in each cell using the measured tree and grades, then act on observed
history only. The first four numeric columns are means in percentage
points. The last two give the largest locked-minus-online gap in points
and the number of cells with gap at least one point.

Among 376 cells with $|m|\ge0.01$ under the full insertion,
a history-dependent switch can reverse 143 effects by at
least a point. These are oracle searches on recorded policies.
They do not demonstrate that we can predict a good time on a new issue.

\section{Verdict comparisons on the measured trees}\label{app:editor}

\begin{figure}[htbp]
\centering
\includegraphics[width=\linewidth]{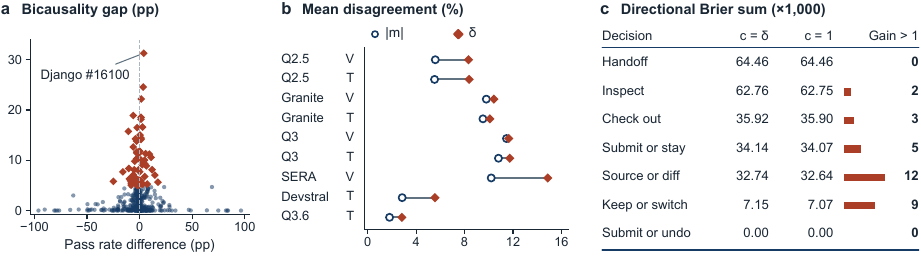}\caption{\textbf{Six decisions in 612 cells.} \textbf{a}, Bicausality gap versus net change in percentage points (pp). Diamonds exceed 5 pp. \textbf{b}, Means of $|m|$ and $\delta$ over 68 cells per setting (V for vLLM, T for Transformers). \textbf{c}, Mean $\mathcal R_t(c)$ and counts of cells saving more than $0.001$ by relaxing the cap.}
\label{fig:review}
\end{figure}

\paragraph{Robustness and an alternative observation.}
All cells use the same selection rule. The mean minimum consists of 3.96\% marked-only and 5.35\% plain-only passes after rounding. Dropping any one issue leaves a bicausality gap of 1.75 to 1.85 points. For SERA the mean absolute contrast is 10.20\% and the online minimum 14.87\%. Across all 306 matched comparisons, swapping the option labels changes the minimum by 11.74 points on average in absolute value. Comparing an alternative insertion with no read yields 9.69\% minimum disagreement.

\paragraph{A perturbation at only one decision.}
Switch to the marked decision law at one specified turn and restore the plain policy immediately. In 117 of 376 cells whose full effect is at least one point in magnitude, some turn moves success by at least a point in the opposite direction. Choosing a turn uniformly gives 139 reversals in 2,256 combinations. The former is an oracle search. A saved-prefix experiment additionally fixes the past, which can raise the minimum disagreement (Appendix~\ref{app:once}).

The downstream cost also enters the local response. Let $x$ interpolate the two logit vectors at every site, $\rho(h)$ be plain reach, and $\dot\mu_h(1)$ the derivative at zero of the second choice probability. The right derivative of the minimum disagreement with the plain policy is exactly
\[
 \sum_h \rho(h) |\dot\mu_h(1)|\delta(P_{h0},P_{h1}).
\]
Here $P_{hi}$ is the plain subtree after action $i$ at $h$. A fragile decision can be harmless if its alternatives reconverge. The mean derivative is 10.12 points per unit against 7.45 for the absolute pass-rate derivative. Appendix~\ref{app:tangent} proves the result even when distinct subtrees have zero distance.

\paragraph{Is the tradeoff material?}
At each time $t$ we compute both $\mathcal R_t(\delta)$ and $\mathcal R_t(1)$. Their difference is the penalty for requiring minimum disagreement. A separate quantity measures how much the score varies \emph{among} the minimizing plans. To compute it we break ties in favor of higher or lower expected $B(V_t,D_t)$ before the forecast cut. Appendix~\ref{app:sparse} gives the convex hull algorithm and its exact arithmetic on stored binary probabilities.

The two largest drops in $\mathcal R_t(\delta)$ occur at checkout and keep-or-switch. The first moves risk from 0.06276 to 0.03592, the second from 0.03274 to 0.00715. Inspecting more source code has much less effect. At the fourth decision, allowing additional disagreement improves the best Brier sum from 0.032741 to 0.032645 on average (Figure~\ref{fig:review}). Only 12 of 612 cells improve by more than 0.001. On Django \#13417, SERA's score falls from 0.1753 to 0.1604 as disagreement rises from 23.68\% to 28.09\%. The range among minimizing plans exceeds 0.001 in just two cells at this deadline. The maximum is 0.0112 on xarray \#6461 with Qwen3.6. Small average ambiguity can coexist with consequential individual exceptions.

\begin{table}[htbp]
\centering\small
\caption{Exhaustive six-decision review. Each row covers the same 34 issues in both letter orders. $m$ is the signed change in pass rate in points. The next columns give percentages. Shared denotes common uniform thresholds for the binary actions. All quantities are computed within cells before averaging.}
\begin{tabular}{llrrrrr}
\toprule
Reviewer & Engine & $m$ & $|m|$ & $\delta$ & Shared & $\delta-|m|$\\
\midrule
Qwen2.5-Coder 7B & vLLM & -0.66 & 5.59 & 8.33 & 8.57 & 2.74 \\
Qwen2.5-Coder 7B & Transformers & -0.82 & 5.52 & 8.38 & 8.65 & 2.85 \\
Granite 3.3 8B & vLLM & -2.73 & 9.79 & 10.42 & 10.50 & 0.63 \\
Granite 3.3 8B & Transformers & -3.35 & 9.52 & 10.08 & 10.17 & 0.57 \\
Qwen3-Coder 30B & vLLM & -0.37 & 11.46 & 11.65 & 11.66 & 0.19 \\
Qwen3-Coder 30B & Transformers & -1.63 & 10.80 & 11.73 & 11.74 & 0.93 \\
SERA 8B & vLLM & -2.47 & 10.20 & 14.87 & 15.97 & 4.67 \\
Devstral Small 2 & Transformers & -0.74 & 2.85 & 5.56 & 6.02 & 2.71 \\
Qwen3.6 27B & Transformers & 0.27 & 1.81 & 2.83 & 3.02 & 1.02 \\
\midrule
Mean &  & -1.39 & 7.51 & 9.32 & 9.59 & 1.81 \\
\bottomrule
\end{tabular}
\end{table}

\paragraph{Order, engine and control insertion.}
The additional models include SERA-8B, Devstral Small 2 and Qwen3.6-27B \citep{sera,devstral,q36}. The same two candidate snapshots occupy fixed positions. We reverse the letters naming the two choices. Among 306 otherwise matched cells, 78 change the sign of $m$ with a magnitude of at least one percentage point on both sides. Across 204 engine pairs the analogous count is five. The mean absolute difference in online minima across engines is 4.26 points, compared with 0.07 points between means. The contrast between the two inserted observations yields a mean minimum of 7.39\%. Neither content nor length is controlled by changing subtypes. The experiment is conditional on the candidate patch set and hidden grade assignment. Each active node scores only the two designated options. It cannot estimate unconstrained tool probabilities.

\subsection{Tracing the difference to a single edit decision}

We next let the agent write code. We restore 64 first edits, half passing, and run Qwen2.5-Coder, Granite and SERA. At each of four calls the plain agent proposes two continuations by greedily completing its two highest-scoring legal tool starts. We execute both. Each arm chooses between those same proposals using its own tool logits. The agent can change multiple files. The restriction keeps the alternative arguments observable. Across 192 such editors, the minimum probability of different patch bytes averages 9.85\%. With unknown test results resolved consistently for each submitted artifact, mean minimum verdict disagreement is between 1.54\% and 2.92\%.

On Django \#13741, consider two rules that differ at just one history. Both reach the same joint history with probability $w=0.93924$. Plain has viewed the diff and marked has searched. Plain can search again or submit. Marked can search or attempt a replacement that the editor will reject. The probabilities $p,q$ of submit and replace are both about $0.247664$. We can align those calls almost perfectly or keep them entirely apart.

\begin{figure}[htbp]
\centering
\includegraphics[width=\linewidth]{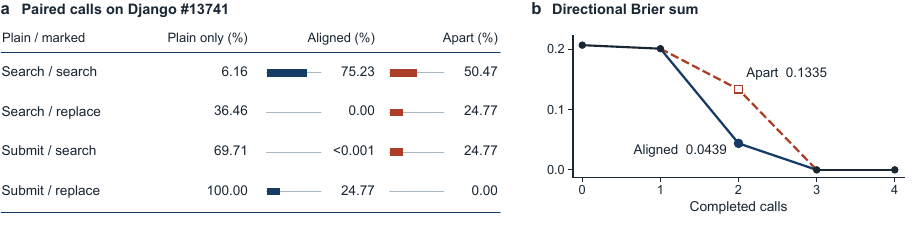}\caption{\textbf{Django \#13741 under two pairings.} \textbf{a}, Conditional probability of a plain-only pass in each row and the probabilities of reaching that row under aligned and separated calls. All values condition on the parent pair. \textbf{b}, Only the risk after call two changes. The case was selected for its large range.}
\label{fig:editor}
\end{figure}

Figure~\ref{fig:editor} gives the four pairings. Given search, continuation success is $a=0.36458$ for plain and $b=0.30294$ for marked. After submit or replace it is one or zero, respectively. A common continuation can make marked success imply plain success in all four child pairs. Pairing submit with replace therefore concentrates predictable losses without changing their total. The resulting risk difference is
\[
  2w\min(p,q)(1-a)b\simeq0.08956 .
\]
Both plans attain 28.315\% verdict disagreement, yet their step-two Brier sums are 0.04390 and 0.13346. Among 172 fully graded editor cells only two have a range above $10^{-5}$ at this step. This is an extreme case. We account for the other 20 cells below.

\paragraph{The same final table under two online policies for sharing draws.}
In Figure~\ref{fig:editor}, write $z$ for the conditional probability of pairing submit with replace. The conditional branch masses, in the order search/search, search/replace, submit/search and submit/replace, are
\[
  (1-p-q+z,\ q-z,\ p-z,\ z).
\]
The conditional chances of a plain-only pass are $(a-b,a,1-b,1)$. They are obtained by solving the remaining two decisions, which admit a common-threshold plan with zero marked-only passes on each branch. Their weighted mean is independent of $z$. If $f(x)=x(1-x)$, the coefficient of $z$ in their weighted risk is
\[
 f(a-b)-f(a)-f(1-b)+f(1)=-2(1-a)b.
\]
Here $p+q<1$. Changing $z$ from zero to $\min(p,q)$ therefore yields the improvement in the text after weighting by $w$. The marginal probabilities come from the router, with $p=0.247663801139$ and $q=0.247663751779$. The tiny positive remaining mass on submit/search for the aligned rule is below the display threshold of $10^{-5}$. Both plans give joint probabilities $0.48026549,0.00698425,0.27617020,0.23658007$ for neither pass, marked-only, plain-only and both pass. The script checks the endpoints against an independent one-node perturbation calculation in rational arithmetic.

\paragraph{Missing tests in the two-proposal experiment.}
Of 314 distinct graded or submitted artifacts, 278 have known labels and 36 are unresolved. Assign a single binary label to each unknown digest within an issue, shared across policies and models. Enumerate all assignments within each issue, minimize or maximize the sum for that issue, and average, respecting dependence within each completion. This gives a mean verdict minimum in $[1.54,2.92]$\% for the 192 cells. The analogous mean minimum for different exact patch bytes is 9.85\%. The mean width of the optimal step-two risk interval under the grade completions lies between 0.00046760 and 0.00046761. These intervals measure sensitivity to missing grades.

\paragraph{Time-specific calculation.}
Each forecast cut is solved afresh. The mean minimum Brier sum at minimum disagreement after decisions zero through six is
$0.064456,\allowbreak 0.062763,\allowbreak 0.035925,\allowbreak 0.034139,\allowbreak 0.032741,\allowbreak 0.007151,\allowbreak 0$.
At decision four, deleting one issue at a time gives a mean penalty for insisting on minimum disagreement between $7.42\times10^{-5}$ and $9.94\times10^{-5}$. The shared-threshold mean risk is 0.033998. The largest range at fixed $\delta$ belongs to xarray \#6461 in order zero, where the joint mismatch is 15.669\% and optimal plans span $[0.066301,0.077504]$. Cell examples are retrospective.

\section{Experimental protocol and selection}
\label{app:protocol}
\begin{table}[htbp]
\centering\small
\caption{How to read the evidence. These cohorts reuse issues. Sample sizes cannot be added.}
\begin{tabular*}{\linewidth}{@{\extracolsep{\fill}}llll@{}}
\toprule
Experiment & Unit and count & Clock & Primary comparison\\
\midrule
Complete reviewer & 612 policy pairs & 6 decisions & Failure risk by successful history\\
Restricted editor & 192 policy pairs & 4 tool choices & Fixed proposals, variable routing\\
Free token trees & 192 policy pairs & 4 calls, token clock & Bounds on final verdicts\\
Free continuations & 384 paired trials & 4 calls & Three models, two seeds, 64 drafts\\
Crossed observations & 768 paired trials & 4 calls & Change observation after call two\\
Editor refusal & 41 requests & 4 calls & Accept or reject the same request\\
Public-test review & 4,096 paired trials & 8 calls & Engine and batch comparisons\\
Long review & 2,048 paired trials & 8 calls & First removal without test access\\
Two-call simulation & 7,752 windows & 2 future calls & Direction by the window endpoint\\
Final-call messages & 346 histories & 1 remaining call & Tests after changing a message\\
\bottomrule
\end{tabular*}
\end{table}

The discovery run used Qwen3-Coder-30B-A3B-Instruct and a twelve-action limit to reach the first edit. The comparison of 219 issues uses one seed per checkpoint. Under the smaller schedule the pass count rose from 96 to 98. Under the larger schedule it rose from 99 to 101. Each produced five gains and three losses, with two gains and one loss in common. Thus the empirical distributions of $Z$ agree, but the marginal pass rates differ. Theorem~\ref{th:tent} imposes the stronger condition of an identical joint outcome distribution. The ten issues changing classification move between a tie and a change. None switches directly from a gain to a loss or conversely. Of the 500 SWE-bench Verified issues, 336 reached a first edit and 219 had paired grades under both schedules. The serving conditions can affect the next-step distributions. This comparison motivates the fixed-policy calculation in Section~\ref{sec:finite}. These issues overlap with later experiments.

\subsection{Eight-call review with public tests}
\paragraph{What the agent sees.}
We restore the state at the first accepted change, including
the conversation, modified files, undo stack and public test
feedback. We add one ordinary read or search observation selected
by wmtrace's implementation of the TrajMark carrier \citep{trajmark}, using
the same key for an issue in every run. The control resumes
without it. Both agents receive the same review instruction
and can take eight more actions to search, inspect files, edit
multiple files, undo, view a diff, run a public test or submit.
Illegal actions spend a turn. Both arms can finish with the
original draft. The effect includes the extra context, its content
and any truncation. The separate reviewer
experiment also uses a different read as a sham. This controls
for adding an observation, though its content can still differ.

\paragraph{Checkpoint selection.}
We require a failing pristine checkout, a passing reference repair,
a matching tracked source tree, no control installation warnings
and an interpretable draft grade. Of 163 eligible checkpoints,
66 drafts passed and 97 failed. We ranked issue IDs by a fixed
hash within each stratum and took the first 32 from each. No
subsequent continuation outcome enters this rule. Each of eight
blocks interleaves four of each type. This balanced design estimates
a continuation effect at selected states. It cannot support a
leaderboard comparison or a solve rate from scratch.

\paragraph{Factorial design.}
From each state we run Qwen2.5-Coder-7B-Instruct and
Granite-3.3-8B-Instruct, each in Transformers and vLLM.
Serve the block together or in four fixed pairs. Each turn
is a batch of still-active issues, so two and eight denote
initial request counts. Run each arm separately under eight
tapes. Counterbalance execution order and repeat the first
tape with reversed order as a diagnostic. There are $64\times2\times2\times2\times8=4{,}096$
primary pairs. All co-served issues receive the same arm.
Thus the treatment includes any indirect effect through
the other requests in the batch. Across models we
compare summary statistics only. The shared checkpoint induces
a handover from Qwen3-Coder, and different tokenizers preclude
token-level alignment across models.

\paragraph{Aligning randomness.}
We use the addressing rule in Section~\ref{sec:replay} with identical chat template and vocabulary within each model. We index draws by candidate token ID even if its rank changes. We retain all candidate
scores privately, recompute each choice and reconstruct the editor
from the recorded outputs. This checks the decoder and state
updates conditional on the reported logits and observations.

\paragraph{Test evidence.}
We grade distinct diffs once per issue using pinned official
SWE-bench instance images with Apptainer and the benchmark
evaluation script and parser. We reuse matching archived results
under the same grading recipe. When new tests are needed we
also run the control pair and compare their test vectors.
The archive stores both raw and calibrated verdicts. We use calibrated grades, counting
an empty submission as the known failing pristine checkout
only with valid controls. Unresolved infrastructure problems
and timeouts remain unknown. Identical submissions have zero
contrast even if the common label is unknown. These are operational
test outcomes subject to benchmark limitations
\citep{verifiedaudit}.

\Needspace{5\baselineskip}
\subsection{From the archived submissions to the reviewer}

The reviewer uses the 34 previously constructed pairs of opposing
verdicts. Start with the archived first edit. Among every known
opposite-grade rival on the issue, prefer a nonempty submission
and break ties by the digest of the issue and diff identity.
Order the two snapshots by a separate digest. This conditions the
comparison on there being both a passing and a failing option.
The labels are removed before constructing the workspaces. Rebuilding
the two candidate diffs from the pinned source tree must reproduce the
original bytes. Each score file is tied to both candidate fingerprints,
the panel, source files, model revision and token inputs.

The initial message contains the issue, both diffs and the index
of the current draft. Cropping retains up to 2,100 source characters
for the issue and 2,000 per diff, preserving the beginning and end
with an omission marker when needed. A keyed observation or a
different repository observation appears once in that message.
Each decision offers two semantic actions. In one layout
letters A and B encode actions zero and one. In the other
the two menu entries swap places throughout the trajectory.
The displayed snapshot positions stay fixed. Each decision
advances the clock once. We query both letter logits. The response
to a source request is an excerpt of the first modified file in the
draft, in the selected checkout. A path search uses that file's stem.
The two checkout operations report the changed filenames. A diff
inspection returns at most 1,000 characters. The final undo refers to
the keep-or-switch action, so undoing a keep has no effect. At SymPy
\#24443 the shared file is the demonstration script. The inverse check
is visible in the initial snapshots and the diff for snapshot zero,
not in the source view. The keyed and alternative reads use the head
and tail of the README and add 116 and 70 SERA input tokens, respectively. On the path in Table~\ref{tab:conditioning}, encoded as $001111$ in semantic action order, the baseline policy assigns probability $0.635424$ (rounded) to undo after $00111$. Its complement gives the $36.46\%$ in Section~\ref{sec:finite}. This resamples just the last choice at a fixed baseline prefix.

\paragraph{Scoring details.}
All scoring jobs use one H200 per worker. We measure legal-action
log odds by differencing two raw logits in Transformers or two
processed log probabilities after masking to the two legal symbols
in vLLM. The latter must normalize to one. Flip the sign when necessary
to index semantic action one. Divide by the temperature before applying
the logistic function. For the tangent calculations let $a_h,b_h$
denote these scaled log odds. Along $a_h+x(b_h-a_h)$ the derivative
of the action-one probability at zero is
$\mu_h(1)\mu_h(0)(b_h-a_h)$, with $\mu_h$ the plain action law.
The path is a controlled interpolation between scores already measured
at the same history. It is distinct from inserting fractions of a token.
For binary logits the shared Gumbel coupling has the same law as using
a common uniform threshold at each decision.

For this interpolation, the absolute pass-rate derivative averages 7.45 points per unit, the online disagreement derivative from Appendix~\ref{app:tangent} averages 10.12, and the shared-noise derivative averages 10.43. For the last value, partition by the first split. Conditional on reaching a common history, the chance of a split is $x|\dot\mu_h(1)|+o(x)$. By continuity the remaining mismatch tends to the shared-threshold disagreement between the two plain child policies.
\subsection{Free generation without a proposal menu}

We run Qwen2.5-Coder-7B-Instruct, Granite-3.3-8B-Instruct
and SERA-8B \citep{sera} on Katana H200 GPUs with vLLM.
Qwen3-Coder-30B-A3B-Instruct is a separate search panel.
The model generates tokens from a JSON tool prefix, with
up to 8,192 input and 448 generated tokens per decision.
We keep the top 20 tokens at temperature 0.45. In the trees,
the first measured law at a prefix is cached in units of
$2^{-48}$ with residual assigned to the modal token.
The clock counts generated tokens across calls without
resetting. Prompt and tool output tokens cost no ticks.
Full prompted texts and token tapes stay on the measurement
host. We verify actions, tool state and probability records
before publication. The public package exposes digests,
probability units and editor transitions.

First reconstruct the open prefixes of the original
32-leaf trees from the private tapes, including siblings
pruned from the old queue. For each arm repeatedly open
the heaviest unseen token prefix and finish modally,
through 96 leaves (64 for Qwen3). An allocator chooses
which arm of which issue and model to advance. Each
allocation exposes the actual suffix, length, verdict if
available and the next head. Replay on a common measurement
pool makes the observations identical across schedulers.
The charge is fresh decoded suffix tokens, excluding
the previously measured fork token, prefill, scoring,
transport computation and idle batch slots. A partially
completed suffix receives no credit.

Second, on the primary models, rerun from the original
32 leaves. At each round, price the eight heaviest open
prefixes per arm, select the largest bid, and \emph{then}
request the real continuation. Both arms decide before
either result is visible. Repeat 32 times per issue.
Only this experiment changes the within-arm ordering.
Different active batches can change numerical laws
\citep{numerics}. Compare both at equal leaf count and
at the smaller of the two per-cell token budgets, taking
complete paired rounds. These costs are algorithmic
proxies. They do not establish wall-clock speedups.

\subsection{Two eight-call panels}
Of the 507 known verdict changes in the public-test panel of Section~\ref{sec:replay}, 506 follow initially passing drafts.
The longer simulation panel instead has 2,048 pairs on 32 passing drafts only, no public tests, four models, 16 fresh seeds and a plain repeat. Observations, deadlines and kernels differ. No data are pooled across these panels. Model inference uses the Katana cluster. For the adaptive expansion, survey and longer review phase alone, 44 H200 jobs account for 44,243 aggregate job seconds including overhead. Earlier measurements and local analysis are excluded.

\section{Choosing which prefixes to measure}\label{app:price}
For a cell keep two tries, one per arm. Measure the first 32 paths by prefix probability. Then reconstruct
the queue, including siblings of previously opened prefixes. All bids use the current state of the two tries. The objective is
the width of~\eqref{eq:width}, before adding covariance information.
\paragraph{A local forecast of value.}
An open prefix ends in an alternative token whose probability
has already been measured. Its parent path took the modal
token instead. The action commits to this alternative and
decodes modally until submission or the call limit. To price
it before decoding, copy the conditional weights of the
parent's remaining suffix and its terminal grade into a
temporary tree. Compute the projected decrease $\widehat G$
in $W$ by re-solving the affected transports. Delete this
copy. With prefix probability $w$ and parent suffix length
$n$ in tokens after the fork, bid
\begin{equation}
 b=\frac{\widehat G+0.025w}{12+n}.
 \label{eq:bid}
\end{equation}
The small mass term keeps candidates with ungraded parents
in contention. The offset limits leverage from near-zero
predicted costs. Both are fixed heuristics. Only actual
observations update the certificate.

\begin{theorem}[Local sensitivity]\label{th:sensitivity}
For a unilateral reveal, let $\hat r$ and $r$ be the conditional
probabilities of the copied and actual graded leaves given
the candidate prefix, taking zero for ungraded leaves.
When both grades are known and agree, let $\omega$ be the product of the
smaller of the two continuation probabilities at each
subsequent token, padding by ones. Otherwise put $\omega=0$.
The realized decrease $G$ obeys
\[
 0\le G\le 2wr,\qquad
 -2w(\hat r-\omega)\le G-\widehat G\le 2w(r-\omega).
\]
\end{theorem}
A price is most reliable where the two modal suffixes
retain similar probability at the same times and preserve
the verdict. Terminal mass alone misses this timing effect.
The bound is a post-measurement check. It gives no prior
guarantee that an unobserved completion resembles its parent.

\paragraph{Measuring the cost of a bad choice.}
Width reduction need not have diminishing returns.
If two deterministic verdicts are hidden, measuring either
one alone leaves $W=1$. Measuring both makes $W=0$.
We therefore compare to a hindsight budget bound.
In a fixed queue experiment let $G_i(x,y)$ be the width
reduction in cell $i$ after $x,y$ additional leaves on
its two arms and $C_i(x,y)$ their total token cost. Partition
the integer grid into rectangles $R$ with low and high
corners $\ell_R,u_R$. For any allocation with token budget $B_{\rm tok}$,
its total reduction is at most
\begin{equation}
 \inf_{\lambda\ge0}\left\{
 \lambda B_{\rm tok}+\sum_i\max_{R}
 [G_i(u_R)-\lambda C_i(\ell_R)]\right\}.
 \label{eq:dual}
\end{equation}
Indeed $G_i$ and $C_i$ are nondecreasing in both counts.
Charge each rectangle its cheapest cost and credit its
largest gain. A Lagrange multiplier then separates the
cells. This upper bound allows the comparator to know every
outcome and duration, subject to the same queues and caps.
It does not cover arbitrary reranking within a queue.
Appendix~\ref{app:proof} gives the algorithm and proofs.
\subsection{Budget and comparator details}
\begin{figure}[htbp]
\centering
\includegraphics[width=\linewidth]{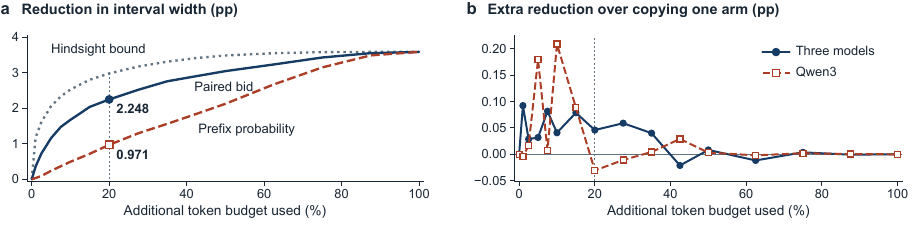}\caption{\textbf{Allocating a common token budget.} \textbf{a}, Reduction in $U-L$ in the primary measurement queues. \textbf{b}, Paired bid minus the single-arm copy rule on the three-model panel (solid circles) and Qwen3 (dashed squares). The vertical guides mark $20\%$ of the budget. Charges include only fresh suffix tokens.}
\label{fig:budget}
\end{figure}

Mass ranks by $w$, mass/cost by $w/(12+n)$, and
copy/cost by $w(\hat r+0.025)/(12+n)$. All three
can be calculated from one arm alone.

\begin{table}[htbp]
\centering\small
\caption{Reduction in mean width on the fixed three-model
measurement pool, in percentage points, by fractions of
additional decoded suffix tokens.}
\begin{tabular}{lrrrrr}
\toprule
Rule &5\%&10\%&20\%&50\%&75\%\\
\midrule
Round robin&.324&.620&1.117&2.286&2.998\\
Mass&.239&.494&.971&2.125&3.148\\
Mass/cost&1.036&1.564&2.163&2.997&3.417\\
Copy/cost&1.128&1.634&2.202&3.037&3.425\\
Paired bid&1.160&1.674&2.248&3.045&3.428\\
Ceiling&2.057&2.528&2.981&3.484&3.580\\
\bottomrule
\end{tabular}
\end{table}

At 4,915 additional paths (20\%), paired search gains
1.538 points versus 1.217 for mass and 1.496 for
single-arm copy. By 75\% of paths, mass leads paired
search by 3.456 to 3.370. All policies terminate at the
same measurement grid. Qwen3 has a separate pool of
4,096 additional paths costing 710,255 suffix tokens.

The live capped comparison credits only complete
paired rounds per cell. The realized totals are
1,916,984 tokens over 6,097 paired rounds for bids and
1,868,056 over 5,135 rounds for mass. The residuals of
each cell's token cap explain why the charged totals
differ. Matched-cap reductions in points for paired
versus mass are 2.138 versus 1.887 on Qwen2.5, 2.640
versus 2.133 on Granite and 2.462 versus 1.934 on SERA.
At equal counts the probabilities covered are 62.95\%
versus 62.81\%. A method can become much more efficient
on the first few queries without covering much more
probability at a fixed large path count.

\paragraph{What a budget buys.}
On the three-model fixed queues, 887,354 additional tokens allow 9,167 revelations with the paired bid and 3,847 with prefix mass. At that budget the measured gain is 75.4\% of the optimistic bound. On the Qwen3 transfer pool the copy rule leads by 1.662 points to 1.631. The live policy chooses an alternative to the heaviest prefix on 11,188 of 12,288 requests. At equal path counts it reduces width by 2.423 versus 2.297 points for 1.930 versus 2.238 million decoded tokens. Under equal per-cell token caps the gains are 2.413 and 1.985 points. Mean improvement across models is positive on 61 of 64 issues. These comparisons do not include prefill or the cost of solving transports.

\section{Evidence beyond the search frontier}\label{app:survey}
\label{sec:tail}
Enumerating more leaves has a failure mode. A single
uncertain edit may have thousands of continuations, each
with tiny probability. Yet many may agree on the property
we care about. Can we use the verdict rate among these
continuations without knowing how to pair them?

\paragraph{Keep the pass probabilities symbolic.}
Let $p,q$ be the root pass rates of $P,S$. At paired
histories $h,k$, every admissible one-step coupling $\gamma$
preserves the means of the continuation values,
$\E_\gamma[p_P(h')]=p_P(h)$ and
$\E_\gamma[p_S(k')]=p_S(k)$.
Thus for fixed slopes $\xi,\zeta$, optimal costs
shifted by $-\xi p_P(h)-\zeta p_S(k)$ obey the \emph{same} minimizing
transport recursion. This lets a tail survey constrain
an online cost even though it measures only marginals.

\begin{theorem}[Supports for the unknown continuation]\label{th:affine}
At an unresolved pair with pass probabilities in a rectangle
$\mathcal B$, terminate the shifted recursion with lower and upper
costs
\begin{align*}
 f^-&=\min_{(x,y)\in\mathcal B}\{|x-y|-\xi x-\zeta y\},\\
 f^+&=\max_{(x,y)\in\mathcal B}\{x+y-2xy-\xi x-\zeta y\}.
\end{align*}
Propagate each by minimizing transport on the observed
tree. For every compatible completion, the root costs
$k^-,k^+$ satisfy
\[
 k^-+\xi p+\zeta q\ \le\ \delta\ \le\ k^++\xi p+\zeta q .
\]
For a pooled group of omitted siblings use $[0,1]$ for
its marginal within each matched cell on the lower side.
On the upper side, sample independently within the group.
\end{theorem}

The lower boundary matches verdicts with hindsight. The
upper boundary draws independent suffixes. The two slopes
permit a global constraint to reach many small branches
without estimating a separate rate for each one.
For example, let the first token on the left split mass
$(3/4,1/4)$ with conditional success intervals
$[0,1],[1/4,1/2]$. On the right use $(1/2,1/2)$ and
$[0,3/4],[0,1]$. At $p=q=7/8$, feasibility forces the
upper endpoints throughout. At most $1/4$ of total mass can pair the
right rate $3/4$ with the left rate $1/2$. The minimum expected absolute rate gap is $1/8$.
The support $\delta\ge p+q-13/8$ certifies it. Both the
static gap and the unshifted bound are zero.

\paragraph{Using the same information twice.}
For binary outcomes an attainable covariance $\kappa$ gives
$\delta\le p+q-2pq-2\kappa$. We build such a coupling by
matching high-success groups of next tokens, then drawing
independent suffixes within groups. Bounds on group success
can depend on $p,q$ themselves, giving additional bilinear
upper supports. We also propagate local covariance gains
without a tail survey. Appendix~\ref{app:proof} details
the construction and its correction for sign uncertainty.

\paragraph{A conditional survey of the unvisited tree.}
In arm $a$, each unseen trajectory has a unique first exit
from the trie. Let $R_a$ be the total exit probability.
Draw one exit proportional to its mass, restore the editor
and token prefix, and sample the remainder. For a given
completion let $s_a^\star$ be retained pass mass including
ungraded passes. With sampled verdict $Y_a^{\rm tail}$,
$s_a^\star+R_aY_a^{\rm tail}$ estimates the full pass rate. At $R_a=0$ use $s_a^\star$ directly.
Missing grades on retained paths or draws give a range. The target
keeps the cached laws up to first exit and uses the
stochastic serving configuration afterwards.

\begin{theorem}[A panel interval]\label{th:panel}
Choose one lower and one upper support in each cell using
independent pilot samples. For each held-out replicate,
substitute independent arm estimates into the frozen
supports, using the adverse corner of the two estimate
ranges when grades are missing. For either side, let
$\bar X$ be its average over $K$ equal-size blocks and $n$
repeats, and $w_j$ the mean within block $j$ of the
ranges of its selected supports over the rectangles
$[s_a,1-f_a]$ on each arm, with $s_a,f_a$ the known
retained pass and failure masses. These boxes contain
every one-draw estimate. For independent block replicates use
\[
 \epsilon=\sqrt{\frac{\log(2/\alpha)}{2K^2 n}
                       \sum_{j=1}^{K} w_j^2}.
\]
The interval from $\bar X_- -\epsilon_-$ to
$\bar X_++\epsilon_+$ covers the panel mean of $\delta$
with probability at least $1-\alpha$.
\end{theorem}
The guarantee conditions on the measured trees, issues,
and pilot. It allows dependence among issues within a block. It assumes
ideal draws at the measured exit masses, independent
random addresses and no cross-batch state drift. The
implementation uses a 52-bit hash grid and floating-point
CDFs. Its uncertainty calculation approximates that
ideal experiment. The statistical endpoints concern the specified continuation
law. Only the deterministic endpoints apply to every
compatible continuation.
\subsection{Accounting for unexpanded probability}

\begin{table}[htbp]
\centering\small
\caption{Four-call trees. Each entry averages over 64
issues. $R$ and $M_{\rm miss}$ average unvisited and visited
ungraded mass over arms. $L$ and $U^+$ are the lower and
enhanced upper endpoints. All four columns are percentages.}
\begin{tabular}{lrrrrr}
\toprule
Model & Paths & $R$ & $M_{\rm miss}$ & $L$ & $U^+$\\
\midrule
Qwen2.5 &32&15.55&0.30&.590&22.35\\
 &96&12.61&0.68&.835&19.34\\
Granite &32&70.45&0.86&.095&79.58\\
 &96&64.11&1.64&.184&74.41\\
SERA &32&34.07&0.20&.148&40.09\\
 &96&30.04&0.38&.216&36.04\\
\midrule
Qwen3 &32&34.37&1.73&.673&45.70\\
 &64&31.37&1.93&.761&42.91\\
\bottomrule
\end{tabular}
\end{table}

The enhanced upper bound improves on the known-agreement objective by more than $10^{-12}$ in every primary cell at the larger budget. Subtracting a lower bound on the static gap from one on $\delta$ would be invalid. Using the directional inequality~\eqref{eq:box} instead, positive excess certificates increase from 32 to 57 cells. Two exceed one point. The largest is 2.185 points on SymPy \#22914 with Qwen2.5.
\paragraph{Survey protocol.}
The first-exit partition includes every unseen sibling,
even those dropped by the top-prefix heap. We verify that
its mass plus visited mass equals one within $10^{-10}$.
A 52-bit midpoint quantile selects an exit by its normalized
cumulative mass. Independent suffix addresses are distinct
from the original search and the eight-call replays.
The survey uses 16 paired replicates in each of six
blocks (one model and 32 issues). For each side of the
interval, each cell chooses one support using four pilot
draws. The affine slopes are $\{-1,0,1\}^2$. Also
include the fixed deterministic endpoints and the
bilinear candidates on the upper side. Penalize the pilot
mean by 0.16 times the support range, subtracting for
lower and adding for upper before selection. Theorem
\ref{th:panel} uses the remaining 12 replicates,
$\alpha=0.05$ and $K=6$. A shared batch may correlate
all 32 issues. No cell-level confidence claim is made.

\paragraph{Independent checks.}
The archive includes a separate solver for the lower
objectives using exact integers on every token layer
and a flow algorithm with dual checks. We compare the
first issue and the issue maximizing the lower endpoint
on each backbone. Selection is for stress testing.
The check is independent of trie compression and the
96-bit fixed-point recurrence. The independent solver
does not check generation logits or evaluate new patches.
Source fingerprints, arm membership, prefix inheritance,
observed mass, cut positions, tool histories, stack depth,
stopping and public survey addresses are checked separately.
The full ranks of hidden sibling tokens and exact rendering
of prompts require the private logs. Reproduction commands
are in the release.

\raggedbottom
\paragraph{Which supports matter?}
For the upper endpoint the pilot selects 89 basic
bilinear and 82 split-based bilinear supports, 14 affine
supports and seven fixed constants. For the lower
endpoint, 184 of 192 selections retain the deterministic
bound. The lower score is 0.451\% with a 0.355-point
radius, weaker than the fixed floor of 0.4115\%. No
additional deterministic coverage is credited to draws.
All reported percentage displays are rounded. The
machine-readable reports carry the unrounded endpoints.

Estimated ungraded exit mass averages 7.02\% on plain and 5.49\% on marked, using all 16 draws. Marginal grade surveys cannot recover paired removal rates. No eight-call risk estimate uses
these four-call exit samples.

\section{Proofs and computational details}\label{app:proof}

\subsection{Revelation and coupling}

Apply the flow recursion of Appendix~\ref{app:mass} on the paired prefix trees, padding at unequal stopping times. Any censored coupling can be
extended by drawing hidden children independently inside
their groups and then following their policies. Dropping
information from a full coupling preserves the observed
prefix masses. Thus a wildcard with zero cost in both
objectives of~\eqref{eq:width} gives the same optima as
evaluating these objectives on the completed tree. Once
a wildcard is hit, neither objective can change.

\paragraph{Proof of Theorem~\ref{th:sensitivity}.}
First take one full completion. Changing an unknown path
to a known grade never decreases either recorded event.
Each event probability increases by at most the new graded
mass $wr$, uniformly in the coupling. Take minima and
maxima and sum the two increments.

For the comparison of a real leaf and its projection,
couple the two versions of the changed arm identically
until the candidate. At that prefix, while both follow
their designated suffixes, match the two designated
next-token events as often as possible. Fill in the rest
of the two marginals arbitrarily. Continue independently
once a suffix has been missed. The probability of recording
the same known new verdict on both is at least $w\omega$.

Take any online plan between the real arm and its partner.
At each step join its conditional matrix to the
real--projected matrix through the shared next real token,
drawing the partner and projection conditionally
independently given that token and the triple history.
All three one-arm laws still depend only on their own
histories. Marginalizing the real arm therefore gives
an admissible plan on the other pair. Either recorded
event can favor the real version by at most $w(r-\omega)$.
Reversing the construction bounds the opposite difference
by $w(\hat r-\omega)$. Apply the two comparisons separately to
the infimum of $\E_\pi M$ and supremum of $\E_\pi A$.
This proves the claim. The comparison treats the
projection as a synthetic graded string, with all other
unseen continuations left ungraded. It requires no
semantic similarity of the alternative token.

\paragraph{Cost and reuse.}
Intern compressed nodes by their unary weights, child
masses and identities, grade masses and total explored
mass. Identical subproblems have identical continuation
costs, independent of token strings not used by the
objective. Cache each pair of interned nodes and offsets
into unary stretches. Two simultaneous unary stretches
have mandatory overlap $\prod_t(u_t+v_t-1)_+$ and
achievable maximal overlap $\prod_t\min(u_t,v_t)$.
Indeed both extrema can be selected conditionally at
each next step. A departure contributes zero to each
recorded objective. This proves the compressed recurrence
for~\eqref{eq:width}. Each paired branching state solves
small transportation problems of degree at most 20 plus
a residual group. Caching reduces repeated work but
cannot preclude a product of trie sizes in the worst case.

\paragraph{Merging prices and bounding hindsight.}
Other cells cannot alter a particular cell's pair of
current bids. The offline comparison therefore produces
a stream by taking that cell's higher bid repeatedly.
A global heap sees only the current head of each stream.
Induction on the number of pops proves that it makes the
same choices as recomputing the entire panel at every step.
The within-cell tie favors plain. Global ties use a hash
of the model and issue index. The three unilateral baselines
allow independent arm streams. A round visits each cell
in hash order and takes both arms in order.

For~\eqref{eq:dual} use the singleton $\{0\}$ and intervals
of eight positive counts on each axis. In each cell
take the upper concave hull of the optimistic cost--gain
points, including $(0,0)$ and retaining only efficient
points. The relaxation allows mixing allocations within
a cell. Each hull has decreasing marginal slopes, so
the global fractional optimum sorts all hull segments by
slope and exhausts them in that order up to the budget.
The last fractional slope, or zero after all positive
slopes are exhausted, attains the dual. This proves the
reported bound even if a greedy action opens paths that
its full-information comparator avoids. The bound is
reported in floating point. Finer rectangles can only
improve the exact-arithmetic bound.

\Needspace{5\baselineskip}
\subsection{Transport under marginal constraints}

\paragraph{Proof of Theorem~\ref{th:affine}.}
Write $V(h,k)$ for the optimal remaining disagreement.
By the row and column constraints,
\[
 \mathcal T(V-\xi p_P-\zeta p_S)(h,k)
 =V(h,k)-\xi p_P(h)-\zeta p_S(k).
\]
At an unresolved pair, every coupling pays at least the
absolute difference in success probabilities. Independent
sampling costs $x+y-2xy$. Minimize the former shifted
expression over the rectangle by checking its corners
and the endpoints of its diagonal intersection. Maximize
the latter at the corners, since it is affine in each
argument separately. Monotonicity of $\mathcal T$ gives
the assertion.

When a row pools several omitted tokens, an optimal
plan may use different hidden tokens in different
matched columns. The conditional rate in any such cell
can range over $[0,1]$. We allow that entire interval
on the lower side. On the upper side a valid construction
draws a hidden token conditional only on its group. This
allows use of the true group average against every
column. Collapsing an entire unary stretch is conservative
for a shifted objective with global bounds $[l,u]$.
For a successor lower bound $v$, use
$l+(v-l)\prod_t(u_t+v_t-1)_+$, where $u_t,v_t$ here
denote edge probabilities. For an upper bound $w$ use
$u-(u-w)\prod_t\min(u_t,v_t)$. These formulas pessimistically
assign the corresponding global endpoint to departures.

\paragraph{A constructive covariance bound.}
At a pair of nodes let $X,Y$ be the conditional success
probabilities after each arm draws its next token.
Draw them in increasing quantile order using a single
uniform, randomizing ties to realize the actual token
weights. By writing a variable in $[0,1]$ as an integral
of threshold indicators, their covariance is the integral
over $s,t\in[0,1]$ of
\[
 \min\{\Pr(X>s)\Pr(Y\le t),\,\Pr(Y>t)\Pr(X\le s)\}.
\]
Replacing each of these four probabilities by its lower
bound from the child intervals gives a guaranteed gain.
The construction need only exist for each completion.
The conditional covariance achievable afterwards is at
least its minimum transport average across children.
Add these two contributions by total covariance.
Alternatively draw the children independently and take
the independent average of their covariance bounds.
Keep the larger bound. This procedure explains how
unchanged measurements can yield tighter upper bounds.
For any node with pass intervals, subtract twice this
gain from the maximum independent mismatch over the box.

\paragraph{A family of bilinear upper bounds.}
Reach same-depth prefixes independently. At the left
prefix, of probability $\lambda$, select a set of
next tokens of conditional mass $r\in(0,1)$. Write
$K$ for a lower bound on their combined conditional
success mass, and $O$ for a lower bound on success outside
the prefix, measured unconditionally. The centered success
mass inside the set, multiplied by $\lambda$, is at least
\[
 a_P(p)=\lambda K-r(p-O).
\]
Use the same construction for the right prefix with
set mass $s$ and affine function $a_S(q)$. At this prefix
pair, couple set memberships maximally, draw the token
identities independently conditional on membership, then
continue independently. Relative to independent children,
the two Bernoulli membership indicators gain covariance
$\min\{r(1-s),s(1-r)\}$. Multiply by the differences
of the two conditional means and the prefix probabilities.
Choosing independence whenever a lower guarantee is
negative gives achievable covariance at least
\[
 \frac{[a_P(p)]_+[a_S(q)]_+}{\max\{r(1-s),s(1-r)\}} .
\]
Replace the numerator by the lower bound
\[
 a_P(p)a_S(q)-\min(0,\inf a_P)\min(0,\inf a_S)
\]
using the two marginal boxes. The correction handles
two negative factors. Subtracting twice this quantity
divided by the denominator from $p+q-2pq$ gives a
bilinear upper support. Complemented failure groups
provide further choices. We inspect nested sets ranked
by lower success or failure probabilities at paired
modal prefixes and retain candidates winning at any of
nine screening points (two ends and midpoint per axis).
Every retained inequality holds on the entire box.

\paragraph{Proof of Theorem~\ref{th:panel}.}
The first-exit events are disjoint and partition the
residual because paths have bounded length. Hence
$\E[s_a^\star+R_aY_a^{\rm tail}]=p_a(H_0^a)$
by total expectation. For each issue,
independence between the two sides gives
$\E[\hat p\hat q]=pq$. Conditioning on the pilot fixes
the coefficients. Both affine and bilinear plug-in
scores thus have expectation equal to the support at
the population marginals if every outcome were known.
The true score lies between the corner extrema even
when grades are missing. Taking adverse endpoints
preserves the appropriate expectation inequality.
Within each block, the range of an average is bounded
by the average of the individual ranges, irrespective of
dependence. Apply the bounded-sum inequality of
\citet{hoeffding} to the $Kn$ block means on each side,
using failure probability $\alpha/2$, and take a union
bound. Intersecting with fixed valid deterministic
bounds preserves coverage. Scores on individual draws
need not lie in $[0,1]$. Clipping them before averaging
would invalidate this argument.

\section{Predicting a particular removal}
\label{app:risk}

\paragraph{Risk sets for exact-time targets.}
Let $T_a$ be the first removal of the initial edit in arm
$a$, with $T_a=\infty$ after submission or timeout without
removal. A sole marked removal at $t$ means $T_S=t$ and
$T_P=\infty$. An earlier marked removal requires only
$T_S=t<T_P$. Swapping $S,P$ gives the reverse targets.
The unpaired forecast needs only the history of the
focal arm. A paired forecast is useful to an auditor
simulating two arms in lockstep. It cannot be computed
from the deployed marked trajectory alone.

At the forecast origin $s=t-k$, $k\in\{1,2\}$, require the
focal editor to be active with the initial frame still
present and stack depth at most $k$. For a paired target,
exclude a partner that has removed the frame by $s$. Keep a
partner that already submitted without removal. The
conditions are necessary since a single valid action
pops at most one frame. After a rejection at $t-1$ we score
the actual outcome at $t$. A focal submission or a
competing first removal at $t-1$ stays in the $k=2$
evaluation as a negative for the paired target. Requiring survival to $t-1$
would disclose future information. Forecasts on changing
risk sets are scored separately. Summing them is not a
distribution for a single trajectory.

\paragraph{Estimation.}
Assign issues round robin to eight folds in hash order.
Hold out all arms, seeds and models of a test issue. The
transfer analysis additionally removes the test model
from the other issues. The initial categorical predictor
has eight event-time categories plus no event. Pool with
half counts and shrink model-specific frequencies to
that distribution with 16 pseudo-episodes. For history
predictions start at the pooled eligible rate with a half
count per outcome, then update using
$(y+16r)/(n+16)$ for a stratum with $y$ positives in
$n$ examples and parent estimate $r$. Add time and model,
then stack depth, last action category (with denied writes
separate), partner status and differences for a paired
target, number of prior rejections capped at two, and
initial input length in bins of 2,048 tokens. Skip
levels with identical support or no observations. The
time-and-model comparator stops before adding the history
variables. A transfer fit omits the model update.

\paragraph{A decoder-assisted comparator.}
With the frame on top, take $i$ to be the first token of \texttt{undo}. Given the two next-token laws, compute the joint hit probability $h_i$ by the shared Gumbel formula in Appendix~\ref{app:prob}. Set unavailable hit
probabilities to zero. Subtract the joint hit from the
focal hit rate to forecast a one-sided lexical event $X_{\rm lex}$.
For a sole removal we also multiply by a training-fold
estimate of no later catch-up conditional on an earlier
event, unless catch-up is impossible. These scores use
the next forward pass and exclude the sampled token.
The actual software uses discretized random addresses.

\begin{proposition}[Lexical risk]
\label{prop:risk}
For pre-draw information $\mathcal F$,
suppose $q=\Pr(X_{\rm lex}=1\mid\mathcal F)$, and let $Y$ be the
desired binary event. For false negatives $N=Y(1-X_{\rm lex})$
and false positives $F=(1-Y)X_{\rm lex}$, the optimal Brier risk
over $\mathcal F$-measurable predictors satisfies
\[
 R^*\ge \E[q(1-q)-qN-(1-q)F].
\]
The excess risk of forecasting $q$ is at most
$\E[(1-q)N+qF]$.
\end{proposition}
\emph{Proof.} Put $\eta=\Pr(Y=1\mid\mathcal F)$,
$d=\eta-q=\E[N-F\mid\mathcal F]$. Since
$-q\le d\le1-q$, bounding $d^2$ on each side of zero
gives
\[
 d^2\le(1-q)\E[N\mid\mathcal F]+q\E[F\mid\mathcal F].
\]
The Bayes risk is $\E[\eta(1-\eta)]$ and excess is
$\E[d^2]$. Expanding yields both inequalities.
The premise uses the raw lexical probability before
discounting for later catch-up. It need not hold under
kernel drift. Finite data substitutions are diagnostics,
not certified bounds on a deployment distribution.

\paragraph{Inference scope.}
We resample 32 entire issues with replacement 2,000
times, carrying all models, seeds, arms and steps of
each issue together. Ranges are central percentiles for
fixed held-out predictions. They measure sensitivity to
the empirical issue mix. There is no refitting, correction
for exploratory choices, or guarantee of transfer to
new seeds. For distinct descending score groups $i$, report average precision $\sum_i(R_i-R_{i-1})P_i$. Include each tie group together, using precision $P_i$ and recall $R_i$ through that group and $R_0=0$. The statistic is undefined without positives.

\subsection{Two-call windows}
\begin{figure}[htbp]
\centering
\includegraphics[width=\linewidth]{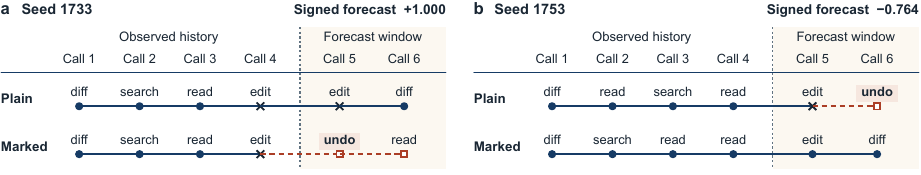}
\caption{\textbf{Opposite warnings for the same issue.} For Granite on Django \#11119, all four histories have the original frame on top after call four. We forecast the marked minus plain probability of a first removal by call six. \textbf{a}, Only the marked agent removes the draft. \textbf{b}, Only the plain agent does. Crosses mark rejected calls and dashes denote an absent draft. Examples were selected retrospectively. Scores are rounded to three decimals.}
\label{fig:seeds}
\end{figure}
At origin $s=t-2$, predict the two directions of
$\ind_{\{T_S\le t\}}-\ind_{\{T_P\le t\}}$.
There are 14,336 possible origins for deadlines two through eight. Exclude 401 windows after a first removal and 4,431 more where neither agent can now remove the original within two calls. Of 9,504 remaining, the main analysis takes the 7,752 where both sides could still do so. Submission at the intervening step stays in the evaluation. The model-by-call comparator uses empirical frequencies for both directions among training issues in the larger risk set. The availability variant also conditions on which arms can still remove the original. All models and seeds of an issue remain in one of eight folds.

In one simulation let $u_a$ estimate the probability of a pop by $t$ for arm $a$. A removal at the intervening call sets $u_a=1$. If no pop has occurred and the original is covered or the agent has submitted, set $u_a=0$. Otherwise use the lexical probability at call $t$. For two uncertain actions use the joint hit $h=h_i$ from the exponential race. If either outcome is determined use $h=u_Su_P$. The directional estimates are $u_S-h,u_P-h$. Replacing only the last joint hit by $u_Su_P$ leaves the signed prediction unchanged. Across both arms on 13,265 exposed factual decisions in the larger set, 116 lexical hits agree exactly with observed first removals. This check does not guarantee the same property on unseen prefixes.

We reuse two archived independent draws per distinct paired origin with the same prefix digest, for 5,830 distinct prefixes, 20,264 simulated tool actions, 1,526,370 generated tokens and 17,751 separate head evaluations. The broader 9,504 windows yield 106 marked-only and 87 plain-only removals. Brier sum falls from 0.02020 to 0.01268. A direction can be known mechanically when only one agent is still able to act, hence the restriction in the text. With even deadlines alone 4,388 windows contain 32 marked-only and 35 plain-only outcomes, with 61 signs correct, four wrong and two tied. SERA has six events in the two-sided risk set and its signed point improvement is negative. These analyses are exploratory.

\paragraph{Permutation within an issue.}
Permute predictions across seeds within each issue, model and deadline. For outcomes $y_i$ and scores $s_i$ the expected increase in squared error is
\[
 \frac{2}{n}\sum_i(y_i-\bar y)(s_i-\bar s)
\]
in a stratum of size $n$, with bars denoting stratum means. Replacing scores by $\bar s$ subtracts the within-stratum score variance from the permuted error. Permuting within even or odd deadlines separately gives Brier penalties of $0.00506$ and $0.00796$.

\subsection{Forecasts of exact time and sole removal}
\paragraph{Simulate the missing action.}
We designed a follow-up after seeing the first 512
pairs. Stop the factual trajectory at origin $s=t-2$.
Restore both editors. Simulate action $t-1$ twice with
fresh random tapes, coupled across the two arms within a
simulation. On the resulting states, estimate the lexical
event at $t$ by a forward pass. A blocked frame gets
zero. Apply the same training-only catch-up correction
using the \emph{simulated} histories. Average the two
scores. This integrates over possible intervening actions
without reading the actual one. We reuse predictions for
identical paired prefixes across seeds.

\begin{table}[tbp]
\caption{Exact decision of the first marked-only removal.
All scores use the same 8,778 opportunities. An alert
requires a forecast of at least 10\%. A hit must get
the decision right. The last row waits one action.}
\label{tab:alert}
\centering\small
\begin{tabular}{lrrr}
\toprule
Method & Brier $\times10^3$ & AP & Hits/alerts\\
\midrule
Time and model &5.793&.013&0/0\\
History &6.020&.017&5/97\\
One simulation (1)&5.118&.287&27/107\\
One simulation (2)&5.108&.270&24/87\\
Two simulations&4.304&.393&31/107\\
Half history, half two&4.561&.389&29/96\\
\midrule
Immediate decoder&2.291&.799&45/93\\
\bottomrule
\end{tabular}
\end{table}

Two simulations reduce Brier loss by 25.7\% relative to
the time-and-model baseline. The absolute improvement
is 0.00149 $[0.00032,0.00308]$ and stays positive when
dropping any one issue. At the 10\% warning threshold
the forecaster catches 31 of 51 events on the correct
decision (60.8\% recall) but makes 76 false alarms
(29.0\% precision). Estimates improve on all four
backbones in point terms. SERA and Qwen3 contribute
only two and four events. Ten positives still receive
less than 0.1\% predicted risk. The method can rank
warnings well while underestimating an individual risk.

\Needspace{5\baselineskip}
\subsection{Revisiting a split warning}
\label{app:revote}
Score each visible paired prefix with two fresh simulations.
Select it if exactly one score reaches 0.10. The resulting
68 prefixes are 44 Granite, 19 Qwen2.5 and five Qwen3.
SERA has none. Select a second set by sorting all eligible
prefixes within model by a fixed hash and matching those
counts. The sets overlap in one prefix. A single reference
draw is not an estimate of average performance over random
allocations. In particular, the selected sets represent
different numbers of opportunities, 96 and 109, and
include 13 and zero events respectively.

\begin{table}[htbp]
\centering\small
\caption{Extra simulation only on selected prefixes.
Scores use all 8,778 opportunities, retaining the
two-draw mean everywhere else. Fresh uses only the
six new scores on selected prefixes.}
\begin{tabular}{lrrr}
\toprule
Allocation & Brier $\times 10^3$ & AP & Hits/alerts\\
\midrule
No extra draws&4.304&.393&31/107\\
Hash, eight&4.306&.393&31/108\\
Split, eight&3.950&.450&32/93\\
Split, fresh&3.948&.457&32/80\\
\bottomrule
\end{tabular}
\end{table}

Six extra replicates use 52,433 simulated action
tokens on the split selection and 61,849 on the hash
selection. At the split prefixes alone, Brier loss
falls from 0.10666 to 0.07430. Across all opportunities
the paired gain is 0.000354 $[0.000189,0.000537]$.
The resulting 32 alerts hitting the correct decision
span ten distinct issues. Of 93 alerts, 61 are false.
The precision range is $[22.5,47.0]$\% and the recall
range $[42.9,78.4]$\%. These resamples keep the
simulation draws, trigger and fitted predictions fixed.
Averaging the two scores that triggered selection with
six additional scores can bias the conditional probability
estimate. We evaluate the actual decision rule without
assuming conditional unbiasedness.

A split warning need not improve accuracy. Fix a
history and the fitted parameters.
Let the true event chance be $\eta$. Suppose fresh
simulation scores have mean $\mu$ and variance
$\sigma^2$, are independent across replicates, and
are independent of the factual future. For threshold
$\tau$, let $r$ denote the chance one score exceeds or
equals $\tau$. A two-draw split occurs with probability
$2r(1-r)$. The rule thus oversamples states where the
warning decision itself is hard to reproduce. High
simulation variance far from the threshold need not
trigger it.

\begin{proposition}[Value of a repeated query]
Conditional on an observed two-draw mean $z$, the
expected reduction in Brier loss from pooling six more
draws with the original two is
\[
 \frac{15}{16}(z-\mu)^2+
 \frac32(z-\mu)(\mu-\eta)-\frac{3}{32}\sigma^2.
\]
In particular, if $\mu=\eta$, the query helps exactly
when $(z-\mu)^2>\sigma^2/10$.
\end{proposition}
\emph{Proof.}
The eight-draw predictor has conditional mean
$\mu+(z-\mu)/4$ and variance $6\sigma^2/64$.
Subtract its expected squared distance to $\eta$
from $(z-\eta)^2$. Both expected losses also contain
the same event variance $\eta(1-\eta)$, which cancels.
Expanding proves the formula. It remains valid given
the two individual pilot draws and their split status
if the new draws have the stated conditional law.

A repeated prefix used by $w$ eligible opportunities
multiplies this expected total benefit by $w$, even if
their outcomes are dependent. An ideal scheduler would
weigh that benefit against actual token cost. Our
split rule knows neither $\mu$ nor $\eta$. It is an
empirical proxy for unstable decisions.

\Needspace{5\baselineskip}
\section{Interventions on the record and editor}\label{app:control}

\paragraph{Crossing records and histories.}
In a separate four-call study we draw eight tapes on each passing handoff for Qwen2.5, Granite and SERA (768 pairs). For $ab$, use exposure $a$ for two calls and re-render just the original repository observation as $b$ thereafter. Retain all intervening actions and feedback, even if removing that observation. Submitted trajectories stay stopped. $H$ denotes an alternative insertion in the same operation family. We run $PP,PS,SP,SS,HH$ and repeat $PP$ in reversed order. For a binary endpoint $y$ the early and late contributions to $d=y_{SS}-y_{PP}$, averaged over switch orders, are
\[
 d_{\rm early}=(d+y_{SP}-y_{PS})/2,\qquad
 d_{\rm late}=(d-y_{SP}+y_{PS})/2 .
\]
On a discordant pair, multiplication by $d$ gives nonnegative shares summing to one. This is an allocation across two manipulable changes to the transcript. Intervening tool choices remain endogenous.

There are 19 pairs with exactly one original removal. Six occur only with the watermark, 13 only without. The alternative observation versus silence gives 16, the two insertions compared directly give 13 and the order control gives nine. Among the 19, twelve track only the early history, one only the late record and six split the allocation equally. Of the 245 pairs where both agents remain active with the original present at the cut, eleven differ in removal, with the corresponding breakdown six, one and four. This subset conditions on both histories.

Across these same 768 pairs the marked minus plain
pass count lies in $[3,11]$, with [24,29] gains and
[18,21] losses. Verdict changes number [42,50] for the
marked comparison, [44,57] for the alternate insertion
against plain and [12,32] for rerunning plain in
reversed order. The corresponding net changes for the
alternate insertion and the order control are
$[4,16]$ and $[-12,9]$. All ranges account
for missing grades. Removing Django \#13741 alone
moves the marked interval to $[-1,7]$, which includes zero.

Of the six marked-only removals, four are losses.
Of the 13 plain-only removals, ten are gains.
The other five pairs tie. In 11 pairs both agents
remove the draft and three of these disagree on the
verdict. Even when neither removes it, [25,33] of
738 pairs disagree. These are descriptive strata selected
by actions on both paths.

\paragraph{Intervening at the editor.}
At the first original removal in $PP$ or $SS$, branch immediately before execution. In a fresh acceptance run reproduce the editor's usual behavior. In the other branch refuse that request and return rejection feedback. Continue with the same remaining deadline and random addresses. The 41 forks span 14 issues. Rerun acceptance changes two terminal diffs compared to source, consistent with batching sensitivity. Two agents repeat their undo after refusal. Retaining the original on the final call is guaranteed to help on the already passing drafts selected here. Earlier refusal nets eleven passes in 27 branches. Selecting only removals immediately preceded by a rejected write leaves 14 forks across eight issues. Twelve refusals recover a pass, eleven at the deadline. This rule was chosen after examining traces and has not been tested as a deployment policy on bad drafts.

\paragraph{Changing a message at a fixed decision.}
The final-call intervention returns to the older eight-action panel with public test access, across both source inference engines. Use every passing-draft history reaching call eight with the original frame still on top, selected before seeing that action. We have 346 histories on 28 issues and 248 distinct prompt pairs. Reconstruct both observation variants and generate a full last request in vLLM under each of three messages, using one new tape per history shared across all six conditions. Tests on that last call cannot change submitted bytes and are skipped. We use the same digest-based grading. The two added messages share a truthful status line, adjusted for 17 histories that have just restored the draft. Comparing either against silence includes that status line. Neither message disables a tool.

\begin{table}[tbp]
\captionsetup{width=.8\linewidth}
\centering
\caption{\textbf{The final decision.} Each model sees both
records at each selected history. $N$ counts complete calls,
$U$ counts removals and $Y$ counts passes. The final
column compares verdicts \emph{within} history, across
the two records, on $N/2$ pairs per row. Brackets bound
uncertainty in test grades.}
\label{tab:last}
\small
\begin{tabular*}{.8\linewidth}{@{\extracolsep{\fill}}llrrrr@{}}
\toprule
Model & Note & $N$ & $U$ & $Y$ & Flips\\
\midrule
Qwen & None & 316 & 108 & [190,194] & 4\\
 & Consequence & 316 & 292 & 24 & 0\\
 & Prohibition & 316 & 4 & [302,304] & 0\\
\midrule
Granite & None & 376 & 2 & [373,374] & [0,1]\\
 & Consequence & 376 & 341 & 35 & 13\\
 & Prohibition & 376 & 1 & 375 & 1\\
\midrule
Both & None & 692 & 110 & [563,568] & [4,5]\\
 & Consequence & 692 & 633 & 59 & 13\\
 & Prohibition & 692 & 5 & [677,679] & 1\\
\bottomrule
\end{tabular*}
\end{table}

Over these 692 inputs the consequence message costs at least 504 passes against silence. The prohibition gains at least 111. The difference survives adverse assignment of every missing test result.
\paragraph{Interaction with the watermark.}
Holding the note fixed and switching the observation is
a much smaller contrast. The corresponding prefix floors
are 0.432\% without a note and 1.734\% with the
consequence statement, averaged over histories. In the
sampled panel, subtract the signed marked-minus-plain
pass count without a note from the count with that
statement. The interaction is $[-12,-11]$. Even the
upper endpoint after deleting any one issue is at most
$-7$. There are 28 issues and 248 distinct pairs
of plain and sealed prompts per condition. These are
finite-panel contrasts, with repeated prompts and fresh
draws. No population significance follows.

\paragraph{A bound before the final draw.} Let $a_i$ be the probability in rendering $i$ of a standard two-token undo command after the JSON prefix, and $b_i$ the combined probability of standard submit or diff completions. The first guarantees failure, the second success. The intersection bound in each direction gives at least
\[
 (a_i+b_j-1)_++(a_j+b_i-1)_+
\]
disagreement for any pairing of final requests. We score the initial prompt and three one-token extensions. At fixed observation this gives 71.04\% mean disagreement between consequence and prohibition. The prefix bounds use a separately scored final-call law and give no positive lower bound on the bicausality gap.

\paragraph{Software and access to the records.}
The \href{https://github.com/xiaoyulics/wmtrace}{public wmtrace repository} provides the watermarking toolkit. The separate research archive contains \texttt{replay.html}, the paper-specific analysis scripts, measured probabilities, decision records, scores and selected code excerpts. For inquiries about this archive, contact \href{mailto:\AuthorEmail}{\texttt{\AuthorEmail}}. Full prompts, complete patches and private logs are excluded. Regenerating outputs would require the original checkpoints, workspaces and serving setup. These data cannot establish authorship.

\clearpage
\section{Replay and case studies with wmtrace}\label{app:software}

Open \texttt{replay.html} in the archive to inspect Figure~\ref{fig:atlas} offline. Select \textsf{Case data} to export the record.
\begingroup
\lstset{basicstyle=\small\ttfamily\linespread{1.02}\selectfont,columns=fullflexible,keepspaces=true,showstringspaces=false,upquote=true,keywordstyle=\bfseries\color{ink},stringstyle=\color{accent},aboveskip=0pt,belowskip=0pt}

\subsection{Which operation entered the log?}
After a successful \texttt{GENERATE\_FIX}, the \href{https://github.com/xiaoyulics/wmtrace/blob/main/docs/trajmark.md}{TrajMark adapter} selects an integrity operation. Run \verb|python -m pip install .| from the \href{https://github.com/xiaoyulics/wmtrace}{wmtrace checkout} (tested on 0.9.0). The callback supplies the recorded status without applying the patch.
\begin{tcolorbox}[colback=wash,colframe=ink!30,sharp corners,boxrule=.45pt,
left=8pt,right=8pt,top=4pt,bottom=4pt,before skip=8pt,after skip=8pt]
\begin{lstlisting}[language=Python]
from hashlib import sha256
from wmtrace import TrajMark

key = sha256(b"wmtrace.swe11/9929").digest()
log = TrajMark(key, owner=None, seal_target="README.rst")
fix = {"class": "GENERATE_FIX", "target": "sympy__sympy-15809.diff"}
events = log.step(fix, lambda request: "success")
read = events[1]
print(read["class"], read["subtype"], read["target"])
\end{lstlisting}
\end{tcolorbox}
The output is \texttt{LOCATE range README.rst}. The driver maps \texttt{range} to lines 5--9 and appends the same review instruction to both contexts after inserting the observation in the marked run. We disable the owner channel and isolate one operation of the integrity protocol.

\subsection{How can I reconstruct the view in Figure~\ref{fig:atlas}?}
From the archive root, regenerate the interactive viewer from the audited record.
\begin{tcolorbox}[colback=wash,colframe=ink!30,sharp corners,boxrule=.45pt,
left=8pt,right=8pt,top=4pt,bottom=4pt,before skip=8pt,after skip=8pt]
\begin{lstlisting}[language=bash]
python examples/online15/explorer.py data/figurecase/sympy.json atlas.html
\end{lstlisting}
\end{tcolorbox}
Open \texttt{atlas.html}. The builder verifies the record against a stored digest. This view is specific to SymPy \#15809. To study a token processor instead, use the \href{https://xiaoyulics.com/wmtrace/arena.html}{Arena} for matched draws or the \href{https://xiaoyulics.com/wmtrace/time-machine.html}{Time Machine} to intervene at a chosen token.

\subsection{What remains uncertain at a fixed outcome table?}
The companion research archive supplies the measured policy trees and test outcomes. From its root, the following commands recompute Table~\ref{tab:conditioning} and print the result for the complete baseline history.
\begin{tcolorbox}[colback=paper,colframe=frameink,sharp corners,boxrule=.45pt,
left=8pt,right=8pt,top=4pt,bottom=4pt,before skip=8pt,after skip=8pt]
\begin{lstlisting}[language=bash]
python examples/synthesis18/conditioning.py data results replay.json
python -c 'import json; print(json.load(open("replay.json"))["rows"][-1])'
\end{lstlisting}
\end{tcolorbox}
For SERA on SymPy \#24443, path \texttt{001111} has failure risk $32.07\%$ under shared uniforms. The field \texttt{bicausal} gives the endpoints $0.85\%$ and $43.69\%$ with both policies and their verdict table fixed.

\paragraph{Rebuilding the figures.}
Run \verb|python reproduce.py --plots --pdf| in the archive to redraw fourteen vector figures from the stored reports and compile the paper with the archived browser screenshot. The \verb|--analysis| option recomputes the reports from the archived measurements. Neither command regenerates model outputs.
\endgroup

\clearpage
\subsection{When does a missing repair return?}\label{app:widgetcase}

We follow six issues beyond Figure~\ref{fig:incident}. In the free editor, the plain agent $P$ resumes from the initial edit. The marked agent $S$ sees one additional keyed repository observation. On Django \#12276, both Devstral Small 2 and Qwen3.6-27B finish with a passing draft under $P$ and an empty diff under $S$. At the end of the second call, only one of the four runs has lost the draft. It is the \emph{plain} Devstral run.

\begin{figure}[!ht]
\centering
\includegraphics[width=\linewidth]{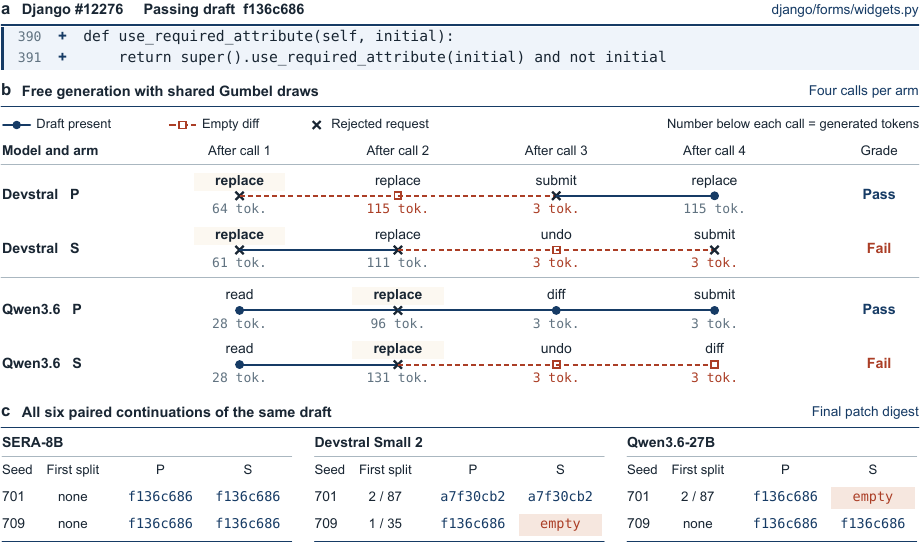}\caption{\textbf{Two losses of the same Django repair.} \textbf{a}, The method added to the widget. \textbf{b}, Devstral at seed 709 and Qwen3.6 at seed 701. Shading marks the first call with different generated tokens. A cross denotes rejection. \textbf{c}, All model and seed pairs for this issue. First split gives the call and token position, both counted from one. Equal digests identify the same patch within the issue.}
\label{fig:widgets}
\end{figure}

\paragraph{The two recoveries.}
Devstral's second replacement deletes the change. After the editor rejects an empty submission, its fourth call writes back the original bytes. The marked run retains the repair through two rejected replacements, then removes it with \texttt{undo}. With Qwen3.6 the two rejected replacements leave identical workspaces despite different generated text. The next calls, \texttt{diff} and \texttt{undo}, separate the workspaces. At seed 709 both Qwen3.6 runs use \texttt{undo} to \emph{restore} the draft. What an undo does depends on the edit it pops.

\paragraph{How we found these cases.}
Three models continued 64 frozen drafts (32 passing) under two seeds with shared Gumbel draws, top 20 and temperature $0.45$. The terminal patches differed in 43 of 384 pairs. Of these, 39 had the same grade, two lost a pass, one gained a pass and one had an unresolved comparison. Both losses occurred here. The draft passed the benchmark tests. The empty patch inherits the base verdict. We assign no grade to \texttt{a7f30cb2} from equality of bytes alone.

The next four figures also use retrospectively selected examples. We match patch digests to archived grades. The agent does not observe these grades during editing. The research kit rebuilds the records for all five figures with \texttt{python examples/synthesis18/case\_studies.py}.

\clearpage
\subsection{Can a tool log distinguish two repairs?}\label{app:printercase}

Suppose we record only the ordered tool names. On SymPy \#22914 that log is identical in all five runs below. Even the generated token sequences agree through call three. The fourth request decides whether a previously passing edit reappears.

\begin{figure}[!ht]
\centering
\includegraphics[width=\linewidth]{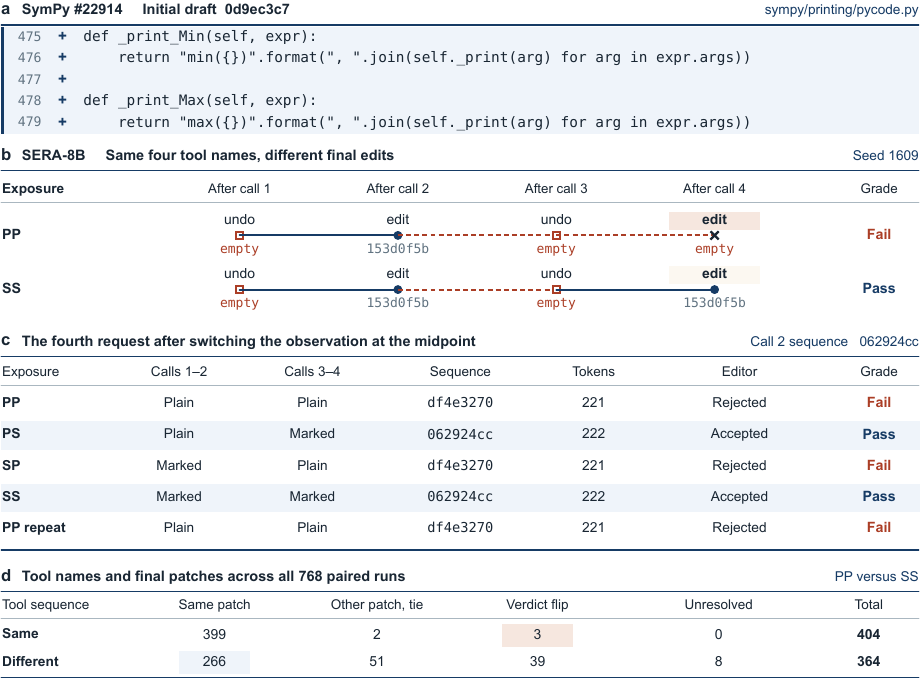}\caption{\textbf{The same four calls lead to opposite verdicts.} \textbf{a}, Excerpt from the initial draft. \textbf{b}, The labels below each call identify the resulting patch. A cross denotes a rejected edit. \textbf{c}, Each letter specifies the observation during two calls. The sequence column identifies the generated tokens of the last request. Blue rows repeat the accepted request from call two. The plain repeat reverses serving order. \textbf{d}, Other patch, tie counts distinct patches with equal grades.}
\label{fig:printer}
\end{figure}

\paragraph{Which repair passed?}
The first undo removes the draft in panel~a. Call two produces a distinct passing edit, \texttt{153d0f5b}, and call three removes it. Under $SS$ the agent generates the second request again, down to the last token. Under $PP$ the editor rejects the fourth request. Its length differs by one token. Length alone gives no edit distance between the requests.

\paragraph{Changing the observation after call two.}
In the crossed experiment of Appendix~\ref{app:control}, we keep the first two requests and their feedback. We then insert or remove the original repository observation. Both runs ending in $S$ pass. Both ending in $P$ fail. In the notation of that experiment, $d_{\rm early}=0$ and $d_{\rm late}=1$ for this verdict. The first two calls include a successful edit in every run, so the difference concerns the recovery of that edit after removal.

Of the 404 pairs with matching tool names, three change verdict. Conversely, 266 of 364 pairs with different tool names end with the same patch. A log of tool names misses both effects.

\clearpage
\subsection{What if the editor refused one undo?}\label{app:refusalcase}

We branch just before the editor would remove the passing draft. One branch executes the request. The other returns \texttt{protected initial edit} and spends the same call. Both branches keep the marked observation, the remaining random draws and the original deadline.

\begin{figure}[!ht]
\centering
\includegraphics[width=\linewidth]{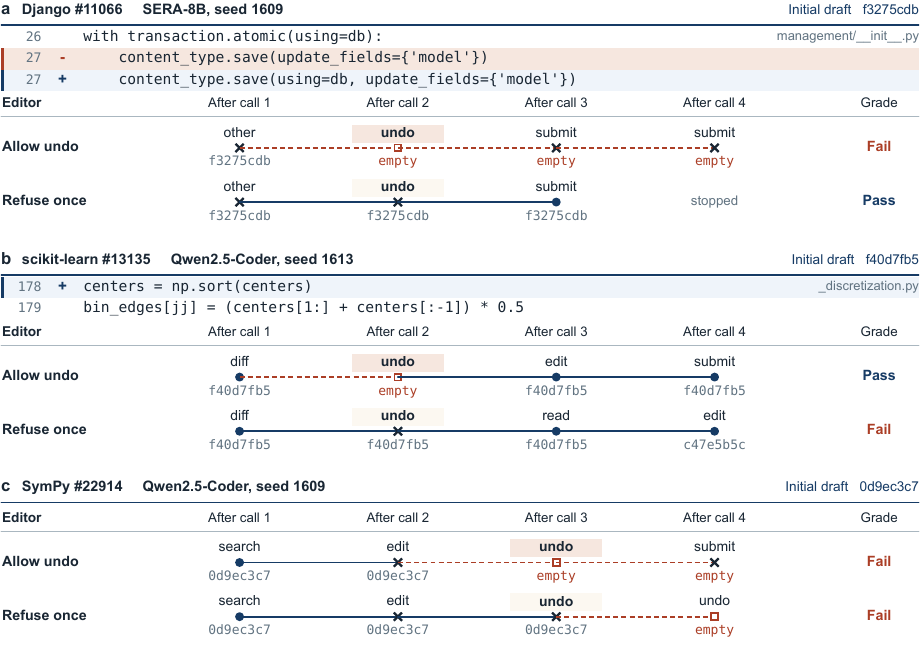}\caption{\textbf{One refusal can help, hurt or postpone removal.} Rows pair a fresh acceptance run with a single refusal at the shaded request. Numbers below calls identify workspace diffs. Crosses indicate rejection, including the experimental refusal. Code excerpts show the initial drafts. All three pairs start from $SS$ histories. Panel~\textbf{c} uses the draft in Figure~\ref{fig:printer} with a different model.}
\label{fig:refusal}
\end{figure}

\paragraph{Help.}
On Django, the draft saves the content type using the database selected for the transaction. Call three generates the same three-token submission on both branches. Only the branch retaining the draft can submit it. The plain order control also loses this draft, so the contrast isolates the editor response here and leaves attribution to the watermark open.

\paragraph{Harm.}
On scikit-learn, the draft sorts the cluster centers before taking midpoints. When allowed to undo, the agent recreates the exact draft and submits it. With the draft protected once, the agent reads the file and writes a different, failing patch. Refusal changes the subsequent editing problem.

\paragraph{Delay.}
On SymPy, Qwen2.5-Coder repeats the undo on the last call. Two of the 41 selected forks contain a repeated undo after refusal. Here the three acceptance replays reproduce the recorded calls and patches. Across all 41 replays, two terminal patches change.

\clearpage
\subsection{Can two particular paths be forced to occur together?}\label{app:routecase}

On Django \#14053, SERA inspects the diff before writing in the marked route. On \#16901, Qwen2.5-Coder submits before trying the plain route's edit. Here both policies choose from the same two proposals at each history. This gives a finite tree of possible paths.

\begin{figure}[!ht]
\centering
\includegraphics[width=\linewidth]{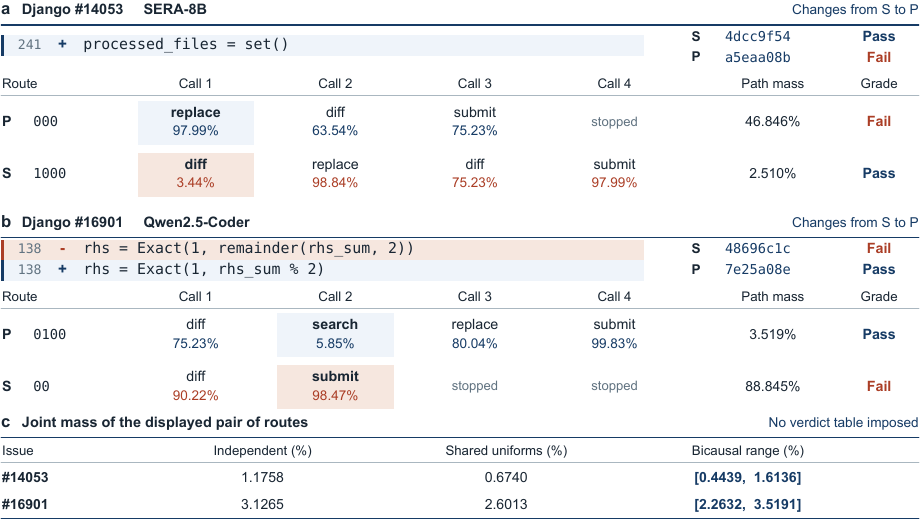}\caption{\textbf{Two pairs of paths in the enumerated editor.} \textbf{a,b}, Each code contrast runs from the marked leaf to the plain leaf. The first differing choices are shaded. Each probability conditions on the preceding choices in its own row. \textbf{c}, Joint probabilities of the displayed paths. The first two columns give particular couplings. The last varies the coupling subject only to bicausality.}
\label{fig:routing}
\end{figure}

\paragraph{From one decision to a pair of complete paths.}
For fixed paths $h,k$, let $a_t,b_t$ be the probabilities of their prescribed choices given their respective prefixes, using one for padding. The sharp range of $\Pr_\pi(H_T^P=h,H_T^S=k)$ is
\[
  \left[\ \prod_{t=1}^T(a_t+b_t-1)_+,\quad
               \prod_{t=1}^T\min\,\{a_t,b_t\}\ \right].
\]
Apply the two-event bounds at each successive prefix pair and multiply. Both endpoints are attained by choosing the corresponding local endpoint along this path pair and any feasible kernel elsewhere. Pairing terminal paths freely would give a zero lower bound in both examples.

\paragraph{Fixing the verdict table.}
Now condition on the displayed plain path and allow \emph{all} marked paths at $v_s$. On \#14053 the probability of a gain ranges from $1.4532\%$ to $1.4682\%$. On \#16901 the loss probability is uniquely determined at $73.92\%$. Here $v_s=\delta$. At the common prefixes $\varnothing,0,01$, the slopes of expected optimal disagreement in the local mass on $(1,1)$ are $-1.8325,-1.6008,-2$. Each forces maximal alignment. A plain \texttt{diff} thus implies a marked \texttt{diff} ($0.7523<0.9022$). Given a plain search, the marked run searches with probability $0.015267/0.058537$. Conditioning on the remaining plain choices preserves this ratio by bicausality. After joint search, a plain replacement forces a marked one ($0.8004<0.8411$). Either last call then passes. Without search $S$ submits and fails.

\clearpage
\subsection{When did the paths first separate?}\label{app:firstsplitcase}

Return to the passing path $h=\texttt{001111}$ in Table~\ref{tab:conditioning}. Suppose we knew even its individual risk under the chosen replay. Would we know when the trajectories first differed in the failures assigned to this repair?

\begin{figure}[!ht]
\centering
\includegraphics[width=\linewidth]{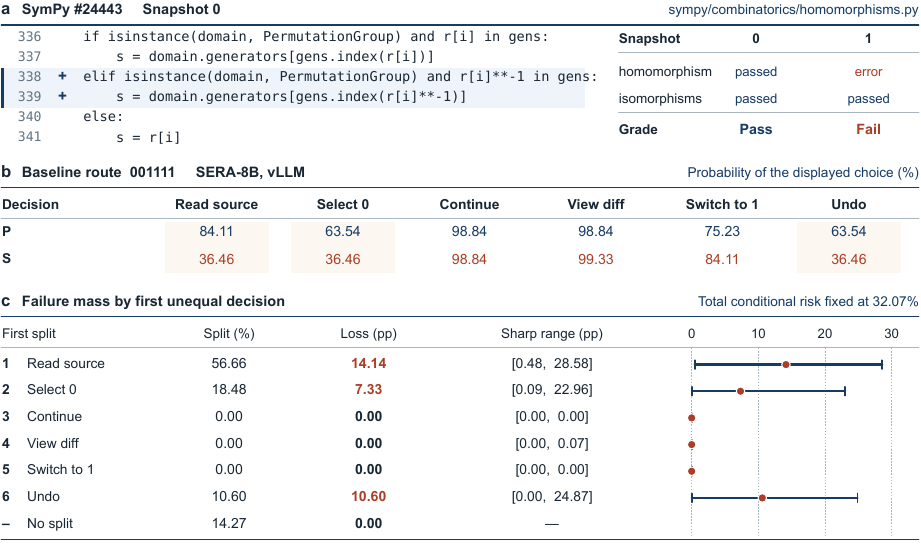}\caption{\textbf{A fixed failure probability admits different timings.} \textbf{a}, Snapshot 0 handles the inverse of a generator. The two test names omit the prefix \texttt{test\_}. \textbf{b}, Probabilities under each policy at the same prefixes of $h$. \textbf{c}, Conditional on $h$, the shared draws give the distribution of the first split and its contribution to failure (dots). Each line spans the attainable contribution of that row with both the verdict table and the risk for $h$ fixed. Endpoints are rounded and need not hold simultaneously.}
\label{fig:firstsplit}
\end{figure}

\paragraph{Which failures can be assigned to a late split?}
Write $\tau=\min\{t:X_t^P\ne X_t^S\}$, setting $\tau=\infty$ if the histories agree. For each decision, optimize
\[
 m_t(\pi)=\Pr_\pi(\tau=t,\,Y_S=0\mid H_T^P=h)
 \qquad\text{subject to}\qquad v_\pi=v_s,\quad q_T^\pi(h)=q_T^s(h),
\]
over bicausal couplings, where $s$ denotes shared uniforms. The denominator $\mu(h)$ is fixed. Both constraints and the objective are linear in the terminal path masses. We solve the bicausal flow program and check each endpoint by rational arithmetic on the recorded transition probabilities.

Under shared uniforms, the first two decisions account for $21.47$ of the $32.07$ percentage points of risk. Optimizing their sum gives $[7.20,32.07]$ points. A first split on decision three submits the passing snapshot, and a first split on decision five keeps it. Neither can lead to failure.

A first split on decision six pairs $h$ with \texttt{001110}. Both product bounds in Appendix~\ref{app:routecase}, divided by $\mu(h)$, remain attainable for this pair under both constraints. The upper endpoint is $24.87$ points. The lower rounds to zero. It is about $7.05\times10^{-18}$ in probability units because the two probabilities of selecting snapshot 0 sum to $1+2^{-54}$ when evaluated exactly from the stored kernels.

Even a known failure risk leaves its timing uncertain. Testing whether overriding the first differing decision would prevent failure requires a further intervention, as in Figure~\ref{fig:refusal}.

\clearpage

\section{Additional Related Work}\label{app:related}

\subsection{What can a verifier learn from an extra read?}

The same five lines of a README can play two roles. A verifier who sees them in a log can check whether a prescribed read occurred. An agent that sees them before submitting a patch can still revise its work. The timing matters even if the verifier receives exactly the same evidence in either case.

TRACE encodes information both in the choice of action and in the number of records associated with a decision. The two channels protect attribution against different edits to a log \citep{gaotrace}. TrajMark uses existing reads to identify a deployment and additional reads to localize alterations \citep{trajmark}. Our experiment isolates one of the latter reads. We ask what happens when the log is genuine, the verifier is correct and the agent acts on the returned text.

For a fixed key, let $d(k)$ be the probability that a verifier accepts a complete marked history $k$. With independent verifier randomness, every $\pi\in\mathcal X(v)$ gives
\[
  \Pr_\pi(\text{accept},Y_S=0)
  =\sum_{k:\,Y_S(k)=0} d(k)\,\nu(k).
\]
Thus even the exact frequency of authenticated failures adds no restriction to the identified set in Definition~\ref{def:ID}. For a particular successful repair $h$, the quantity of interest is $\Pr_\pi(Y_S=0\mid H_T^P=h)$. The distribution of the log presented to the verifier can stay fixed as this probability varies.

\subsection{How much evidence survives?}

\citet{liforensics} study the information each successive token reveals about an embedded message. Recovering a user identity depends on the accumulated information. Localizing the surviving part of a mark also depends on where that information occurs. Post-training can reduce the entropy available to carry a signal even at a fixed expected reward \citep{gaoentropy}. A further question is whether an outsider can check a detector's decision while its key remains private. ZK-Bind provides a zero-knowledge proof for this purpose \citep{lizkbind}.

For synthetic tables, \citet{zhaospectral} embed a signal in the frequency domain after generation. A coding agent can still act on an insertion made before submission. The distinction between the output and its production history also arises when a model draws a figure directly or writes code to render it \citep{gaovisual}. An edit can preserve the coherence of an image while changing a detail on which verification depends \citep{gaocsi}. SLICE assigns separate regions of the initial noise to different semantic attributes \citep{gaoslice}. SHIFT and DRIFT study how much evidence survives a change in the diffusion trajectory \citep{baoshift,baodrift}. In video, LAVA aligns audio and visual evidence to locate an alteration in time \citep{zenglava}. In a coding log one can locate an insertion exactly and still have considerable uncertainty about its effect on the verdict.

\subsection{Attribution from a record}

Suppose a verifier can establish exactly who produced a repair. What does this tell us about the effect of marking it? \citet{songfaithful} define ideal attribution by applying a specified rule to a ledger of prompts and responses. For agents, the evidence may survive even when the original log is lost. ActHook tests whether an agent trained on marked trajectories reproduces particular actions in response to a key \citep{mengacthook}. MEMMARK embeds a signal in decisions about what to write to memory and checks for it in a later snapshot \citep{zhangmemmark}. Even a complete ledger of unpaired runs from each policy leaves a choice in our problem. For each successful baseline history, which runs with the insertion should count as its counterparts?

\Needspace{5\baselineskip}
\subsection{Where a mark can affect a repair}

In code, a token can be easy to influence and costly to change. \citet{gussg} balance logits across vocabulary subsets to strengthen the signal when a few tokens carry most of the probability. \citet{kimstone} find that even a high-entropy position can call for a keyword that controls program logic. Their method excludes syntactic tokens. ReasonMark uses the boundary between reasoning and answering, leaving the reasoning phase untouched and using its content to guide marking of the answer \citep{liureasonmark}.

\citet{liucontextwm} elicit a mark by changing the prompt alone. In Figure~\ref{fig:incident}, a read changes the next prompt and leaves the current patch intact.

\subsection{Distributional guarantees and the pairing of runs}\label{app:pairlaw}

What randomness is averaged over? \citet{wuens} compose independently keyed transformations and establish unbiasedness in expectation. \citet{pratiharcatch} study how well an observer without the key can distinguish output laws and how editing affects the evidence. Even within one generation, the choice of how to share randomness matters. In speculative sampling, \citet{hespecwm} use pseudorandomness in the decision to accept a draft token, linking watermark strength to the efficiency of sampling.

Suppose each policy draws one of four patches $a,b,c,d$ uniformly in one step, and only $a,b$ pass. To pair the draws, swap $a$ with $c$ and leave the other two patches fixed. Alternatively, swap $b$ with $c$. Both pairings are bicausal and put probability $1/4$ in each cell of the verdict table. Yet the chance of losing repair $a$ is one under the first and zero under the second. Pairing identical patches would also preserve the output laws, but would change the table. Theorem~\ref{th:tent} shows how the ambiguity can persist even when we know the law of the entire sequence of forecasts.

\subsection{From a proposed patch to a submitted repair}

Much of the information gathered during repair serves to locate the defect. VFix follows dependencies in the program to narrow the set of statements to change \citep{vfix}. AutoCodeRover searches for classes and methods to show the model \citep{autocoderover}. For memory errors in C, TLR tracks changes in the state of a memory object to select the relevant code \citep{tlr}. In Figure~\ref{fig:incident} the additional lines enter the context \emph{after} the edit. If the agent submitted the files on disk at that point, the read could have no effect on the verdict.

Which decisions remain depends on the repair procedure. Fix-Filter-Fix passes a case to another model when the first reproduces the buggy input \citep{fixfilterfix}. APR-Router orders repair strategies by predicted effectiveness and cost, stopping at the first success \citep{aprrouter}. Agentless separates localization, repair and patch validation \citep{agentless}. In SWE-agent, the model itself decides when to inspect a file, edit it or run a test \citep{sweagent}. In Section~\ref{sec:finite} the agent reviews two patches without seeing their grades.

\citet{tartrajectories} study recurring sequences of actions across three software engineering agents. AgentStepper lets a developer interrupt a run and edit a prompt or tool call \citep{agentstepper}. Let $E$ denote switching away from a patch and returning to it. Graded logs suffice to estimate $\Pr(E\mid Y_P=1)$. Even with both policies and the joint verdict table, the risk $\Pr_\pi(Y_S=0\mid E,Y_P=1)$ can remain undetermined. Table~\ref{tab:conditioning} quantifies this gap for one such return.

\clearpage
\subsection{Which tokens carry the mark? Which repairs are lost?}

In Figure~\ref{fig:incident} we know exactly where the mark entered the log. We can even remove the five lines and replay the agent. Which continuation in that replay should we pair with the one we observed?

\paragraph{Evidence in a single record.}
For a text watermark, a verifier can look for dependence between tokens and the keyed random numbers used to generate them \citep{sustatistics,jioverview}. The next-token distributions may be unknown. A pivot has a reference law under the null that does not depend on those distributions \citep{pivot}. This permits a goodness-of-fit test. \citet{hegof} compare the power of eight such tests across three watermarking schemes. Repeated contexts deserve special attention in code. If a repeated context produces the same pseudorandom draw, two score contributions need not be independent. \citet{caicollision} group dependent observations into units for testing.

The relevant null depends on the application. \citet{xieclassroom} calibrate a detector against writing produced with a permitted degree of assistance. When a reader can stop as soon as the evidence looks convincing, the time of inspection matters too. Under the conditions of \citet{suonline}, an e-process controls the probability of ever crossing a rejection threshold under the null. For a coding agent this would concern the first time a verifier could report evidence of marking. The first undo is another stopping time. Either can come first.

\paragraph{What fraction survives, and where?}
If editing leaves only scattered signals, a test can still detect their presence. \citet{lihumanedits} study a truncated goodness-of-fit statistic in a mixture model for edited text. Estimating the mixing proportion requires more. \citet{liproportion} show that distinct proportions can induce the same observable law for some schemes and give conditions for identification with continuous pivots. Even when a signal can be detected globally, locating individual positions can be harder. \citet{blanchetlocal} separate detection from discovery for coordinatewise rules based on pivots.

\paragraph{What would perfect localization buy us?}
Suppose a verifier reports a set of positions $L(k)$ on every complete marked history $k$. Fix the key and a position $i$. Let $B=\{k:i\in L(k)\}$. The marked law determines $\nu(B,Y_S=0)$. For a successful baseline history $h$ of positive probability, consider instead the probability that its counterpart both fails and carries evidence at that position,
\[
 \Pr_\pi(B,Y_S=0\mid H_T^P=h)
   =\frac{\sum_{k\in B:\,Y_S(k)=0}x_{(h,k)}}{\mu(h)} .
\]
The verifier tells us which columns to sum. It leaves the entries in row $h$ unspecified. To bound this probability with the verdict table fixed, use the recursion in Section~\ref{sec:theory}. At a leaf $(h',k)$ keep the first coordinate $F$ and replace the second by $\ind_{\{h'=h\}}\ind_B(k)(1-Y_S(k))$. Divide the resulting ordinates at $v$ by $\mu(h)$. When $\nu(B)=1$, this recovers the original failure interval.

Consider the four patches in Section~\ref{app:pairlaw}. Suppose the marked agent observes a labeled read before choosing its patch and still chooses uniformly. A verifier locates every inserted read without error. Under the pairing that swaps $a$ and $c$, the marked counterpart of $a$ always fails. Under the pairing that swaps $b$ and $c$, it always passes. A perfect verifier sees exactly the same distribution of marked logs, patches and grades in both cases.

\clearpage
\section{Future Directions and Open Problems}\label{app:future}

\subsection{Can one replay realize every pairwise comparison?}\label{app:many}

Suppose we compare three watermarking algorithms on the same issue. Running all three with shared draws, as in the \wmtrace{} Arena, gives three comparisons. If we optimize the pairing separately for each comparison, can we still display the results as three columns of one experiment?

For $n$ policies, let $\Pi_n$ require~\eqref{eq:law} for each policy conditional on the past of \emph{all} $n$ runs. Every pair then has a bicausal law by iterated conditioning. Write $\delta_{ab}$ for its separate minimum disagreement. Combining pairwise transport \citep{pairwiseot} with multicausal transport \citep{multicausal} leads to the excess
\[
 \Delta_n=\min_{\pi\in\Pi_n}\sum_{a<b}
 \bigl\{\Pr_\pi(Y_a\ne Y_b)-\delta_{ab}\bigr\}.
\]
For comparisons only against a common baseline, every set of pairwise plans can be realized. At each step draw the baseline symbol first, then draw the other symbols independently given it and the respective paired pasts, using the prescribed local couplings. Comparing the other arms to one another changes the problem.

\begin{proposition}[A graph cut in a three-step replay]\label{prop:cut}
For any simple graph $G$ with $n$ vertices and $r>0$ edges, and $0<\varepsilon<1/[2(r+1)]$, there are $n$ three-step policies with fair binary verdicts for which
\[
 \Delta_n=\frac{2\varepsilon}{r}\bigl(r-\operatorname{MaxCut}(G)\bigr),
\]
where $\operatorname{MaxCut}(G)$ is the largest number of edges crossing a bipartition of the vertices.
\end{proposition}

\paragraph{Proof.}
Orient the edges arbitrarily. Column $k$ of the incidence matrix $D$ contains $+1,-1$ at the two endpoints and zeros elsewhere. Policy $a$ draws a fair sign $s_a$, then a uniform index $k$ in $\{1,\ldots,r\}$, then a verdict with success probability
\[
 p_a(k)=k/(r+1)+\varepsilon s_a D_{ak}.
\]
Conditional on all signs, the minimum disagreement between $a$ and $b$ is $r^{-1}\sum_k |p_a(k)-p_b(k)|$. For fixed indices the minimum is the absolute difference of the two probabilities. Now $|x-y|=\int_0^1|\ind_{\{x>z\}}-\ind_{\{y>z\}}|\,dz$. Both lists increase with $k$, so matching equal ranks minimizes the disagreement of the two indicators at every $z$. A common index and a fresh common uniform for the verdict attain all these conditional minima at once.

A sign-dependent term occurs only if an edge joins $a$ to $b$. That term is $(2\varepsilon/r)\ind_{\{s_a=s_b\}}$. Each pair separately can take opposite signs. Jointly, every sign vector leaves at least $r-\operatorname{MaxCut}(G)$ edges uncut. Mixing a maximum cut and its sign reversal equally keeps every sign fair and attains the bound. \hfill$\square$

For a triangle, each $\delta_{ab}=2\varepsilon/3$. The three optimal verdict tables alone are compatible. With probability $\varepsilon$ choose a uniform minority vertex, otherwise make all verdicts equal, and use a fair majority bit. The histories nevertheless force excess $2\varepsilon/3$.

\paragraph{Open problem.}
With $\varepsilon=1/[4(r+1)]$, exact optimization is NP-hard by simple Max-Cut \citep{maxcut} when the input lists the individual policy trees and $n$ varies. This holds for an unweighted sum over all pairs. For hardness in general multimarginal transport see \citet{disopthard}. Can one certify a small \emph{additive} excess from a tractable collection of low-order comparisons when policies differ at just one call?

\clearpage
\subsection{When can a missing test split an identified set in two?}\label{app:splitset}

A search may reach the same patch many times. Running its tests once grades every occurrence under the same deterministic test environment. This links distant leaves of the search tree. Proposition~\ref{prop:inside} gives bounds at a common disagreement rate across completions. A different question arises if an audit supplies the entire verdict table and every occurrence of an untested patch must receive the same binary grade.

\paragraph{A two-step example.}
Each arm first draws $L$ or $H$ with equal probability. The baseline then passes with probability $1/2$ after $L$ and one after $H$. The marked arm submits one patch according to the following table. The grades of $A$ and $B$ are unknown. The other two patches have been tested.
\begin{center}
\small
\begin{tabular*}{.83\linewidth}{@{\extracolsep{\fill}}lrrrr@{}}
\toprule
First action & Patch $A$ & Patch $B$ & Known failure & Known success\\
\midrule
$L$ & $1/6$ & $1/3$ & $1/2$ & $0$\\
$H$ & $1/3$ & $1/6$ & $0$ & $1/2$\\
\bottomrule
\end{tabular*}
\end{center}
Fix the probabilities of $(Y_P,Y_S)=(1,1),(1,0),(0,1),(0,0)$ to $(23,13,1,11)/48$, respectively. All four cells are positive. The marked pass probability is $1/2$. Since each unknown patch occurs with probability $1/4$, exactly one must pass. Let $E=\{H_1^P=L,Y_P=1\}$. Then $\mu(E)=1/4$ in both completions.

\begin{proposition}[A disconnected set of failure probabilities]\label{prop:disjoint}
Across fixed binary grades consistent with the table and all corresponding bicausal couplings, the sharp set of $\Pr_\pi(Y_S=0\mid E)$ is
\[
 [1/4,\,5/12]\ \cup\ [7/12,\,3/4].
\]
In particular, the midpoint $1/2$ of its convex hull is impossible.
\end{proposition}

\paragraph{Proof.}
Write $q$ for the marked success rate after $L$. The two rates are $(q,1-q)$ with $q\in\{1/6,1/3\}$. Put $t=\Pr_\pi(H_1^P=L,H_1^S=H)$ and $g=\Pr_\pi(Y_P=0,Y_S=1)=1/48$. All gains arise in the baseline $L$ row. The sharp conditional gain intervals at $(L,L)$ and $(L,H)$ are $[0,q]$ and $[1/2-q,1/2]$. Thus
\[
 t(1/2-q)\le g\le (1/2-t)q+t/2.
\]
Every intermediate value is attainable by coupling verdicts locally and then drawing a patch conditional on its verdict. The upper inequality is automatic. Hence $0\le t\le g/(1/2-q)$. In the baseline $L$ row the marked pass mass is $q/2+(1-2q)t$, of which $g$ is a gain. Subtract the remaining mass from $1/4$ and divide by $1/4$. The resulting range is $[1-2q-4g,1-2q+4g]$. Taking the union gives the claim. \hfill$\square$

The gap depends on treating each grade as a fixed feature of the patch and test environment. Mixing the two completions across trials would fill the gap. It would also allow the same patch to pass on one occasion and fail on another. An audit with flaky tests therefore requires a different model.

\paragraph{Open problem.}
Which patch should be tested next? Here either test eliminates a component, and further sampling of the known action laws cannot do so. For a fixed finite tree one can enumerate grade assignments and solve a flow program for each. Can shared patch identities instead be exploited to certify gaps without enumeration? On the 612 complete policy pairs one could hide grades by patch identity and retain the original tables. At each testing budget, measure the largest distance from any still feasible risk to the nearest risk on the fully graded tree. A method reporting only outer endpoints can miss the entire gap above.

\clearpage
\subsection{Which parts of an agent's memory can we discard?}\label{app:retain}

In 229 paired trials the files differed, became identical and then differed again (Section~\ref{sec:replay}). A cache indexed by file content could safely reuse a deterministic test grade in a fixed environment. Could it also reuse the distribution of the next edit? Even a cache that reproduces the distribution of the entire sequence of files in each arm can give the wrong answer about a particular repair.

\paragraph{Moving a coin toss.}
At step one the baseline visits $h$ or $h'$ with equal probability. Both histories end in success. The marked agent makes one of two equally likely read-only queries. Its reply determines whether it will submit the passing draft or undo it at step two. In the full record we can pair $h$ with either reply, so the failure interval at $h$ is $[0,1]$. Now discard the reply and flip a fresh fair coin at step two to decide whether to undo. The files have the same path law as before and the joint verdict table is unchanged. But~\eqref{eq:law} forces the new coin to be fair even conditional on $h$. The interval becomes $\{1/2\}$. This complements the example in Appendix~\ref{app:cutresults} by keeping the clock fixed.

\paragraph{A sufficient test.}
Consider a partition at each depth in each arm. At the leaves retain the verdict and, in the baseline, the event $E$ of interest. Require any two histories in one class to have the same transition probabilities to every next class. This is a finite-horizon form of probabilistic bisimulation \citep{mdpquotient}. Under this condition the entire polygon in Section~\ref{sec:theory} is preserved. Indeed, summing flows by class gives a feasible reduced flow. Conversely, at each reached pair of histories first couple the next classes according to that flow. Within those classes independently draw the original symbols from the respective conditional laws. Induction recovers the class flow and both terminal coordinates.

\paragraph{Open problem.}
Can we certify a smaller representation for a prescribed collection of events without matching all class transitions? One experiment would successively add the undo stack, the last tool reply and the earlier actions to a file-based summary. Compute the largest error in either endpoint over the events and rates shared by the two trees. Record separately every rate feasible on only one tree. An error measured only on common rates can reward a representation that drops the hardest comparisons.

\subsection{When does an undo explain a lost repair?}\label{app:undoquestion}

Let $U_a$ indicate that arm $a$ requests an undo before the deadline. The pair $(U_P,U_S)$ defines a principal stratum under a given coupling \citep{principal}. For the stratum $(0,1)$ consider $\Pr_\pi(Y_S=0\mid Y_P=1,U_P=0,U_S=1)$ whenever the conditioning event has positive mass. Even knowing the joint law of the requests and the joint law of the verdicts does not generally settle this question.

To see this, let each arm draw a complete script at the first step and execute it deterministically. The baseline always passes and $U_P=X$ is a fair bit. The marked script draws independent fair bits $B,C$ and sets $U_S=B$, $Y_S=1-C$. Set $X$ equal to $B+C$ modulo two, or to its complement. Every pair of the four indicators has the same law in both constructions. Yet conditional on $U_P=0,U_S=1$, the marked run fails with probability one in the first and zero in the second.

\paragraph{Open problem.}
How tightly can a finite audit bound the risk if this stratum is rare and its mass must also be estimated? Preventing an undo poses a further causal question. Appendix~\ref{app:control} forks at 41 requests on passing drafts. A prospective experiment should randomize acceptance at the first eligible request and compare submission pass rates separately for initially passing and initially failing drafts. This estimates the average effect of the editor's decision among eligible requests in each group. It does not by itself identify membership in the stratum.

\clearpage
\subsection{Can an investigator select a repair and still report valid uncertainty?}\label{app:postselect}

The bounds for SymPy \#24443 are exact for the recorded kernels. A researcher with only a sampling API would estimate those kernels and might choose the most striking example after seeing the samples. Repeating the calculation on that example with the estimated probabilities held fixed omits two sources of error. Both the selected path and the outcome table induced by the shared draws depend on the estimated kernels.

\paragraph{A coverage target.}
On a fixed finite tree with known grades, let $\theta$ denote the transition probabilities. For a baseline prefix $h$ define $I_h(\theta)$ as the interval in Section~\ref{sec:theory} at the rate $v_s(\theta)$ induced by shared uniforms. After $n$ queries let $\widehat h_n$ be the reported history and $J_n$ a data-dependent interval. One goal, for a prespecified minimum mass $\alpha>0$, is
\[
 \Pr_\theta\!\left\{\text{for all } n\ge1,\quad
  \mu_\theta(E_{\widehat h_n})\ge\alpha
     \ \Longrightarrow\ I_{\widehat h_n}(\theta)\subseteq J_n\right\}\ge 1-\beta .
\]
Here $\beta\in(0,1)$ is the allowable error probability. This covers both endpoints even after a data-dependent choice of history and stopping date. It differs from covering a single member of an identified set \citep{imbensmanski} and from the panel guarantee in Appendix~\ref{app:survey}.

Under fresh conditional samples at queried nodes, one conservative construction allocates error probabilities totaling $\beta$ across all node and symbol pairs. Use a confidence sequence for each transition probability \citep{confseq}. At each date take the interval hull over compatible kernels meeting the mass cutoff, recomputing $v_s$ for each kernel. If the family is empty, report $[0,1]$. On the event of simultaneous coverage, the true kernel is among the candidates whenever the cutoff holds. This proves validity but offers little guidance on how many calls are needed.

\paragraph{Open problem.}
Can adaptive queries reduce the excess width $|J_n|-|I_{\widehat h_n}(\theta)|$ while preserving coverage? Hide the probabilities on the complete trees, simulate queries and repeat the path selection in Section~\ref{sec:finite} on every trial. Check endpoint coverage at the first report and through the entire sequence of reports. Compare against using independent samples for selection and estimation at a fixed budget. Stratify the errors by prefix mass and by distance of $v_s$ from the minimum feasible disagreement.

\subsection{Can a watermark protect the repairs most at risk?}\label{app:designopen}

Let $\mathcal W$ be a finite set of schemes meeting a minimum detection power at a fixed false positive rate. Fix an issue distribution and a common baseline. Prespecify a family $\mathcal E$ of baseline success events, such as successful repairs involving more than one file. For each candidate $w$ use its own outcome table from the same replay protocol. Let $\mathcal P_w$ preserve that table, the policies and the issue, and impose~\eqref{eq:law} conditional on the issue. A possible objective is
\[
 \min_{w\in\mathcal W}\ \
 \max_{\substack{E\in\mathcal E\\\mu(E)\ge\alpha}}\ \
 \max_{\pi\in\mathcal P_w}\Pr_\pi(Y_w=0\mid E).
\]
Include the event of baseline success itself and choose $\alpha\le p_P$. Using only that event reduces the criterion to the average loss among successes. Allowing arbitrarily rare events can make a single low-probability repair decide the comparison.

\paragraph{Open problem.}
Do schemes ranked equally by detection power and average loss separate under this criterion on held-out repositories? A first study could compare insertion before review, insertion after submission and marking an existing read. The delayed mark cannot alter the frozen patch, but may provide weaker evidence about the review itself. Evaluate all three against the same specified alterations to the log. A comparison of effects on repairs is meaningful only alongside what each verifier can establish.

\end{document}